\pdfoutput=1
\documentclass{article}
\usepackage{placeins}
\usepackage{microtype}
\usepackage{graphicx}
\usepackage{booktabs}
\usepackage{array}
\PassOptionsToPackage{hyphens}{url}
\usepackage{hyperref}

\usepackage[preprint]{icml2027}
\makeatletter\renewcommand{\ICML@preprint}{\textit{Preprint.}}\makeatother
\usepackage{algorithm}
\usepackage{algorithmic}
\usepackage{amsmath}
\usepackage{amssymb}
\usepackage{mathtools}
\usepackage{amsthm}
\usepackage{xcolor}
\usepackage{colortbl}
\usepackage{multirow}
\usepackage{enumitem}
\usepackage[capitalize,noabbrev]{cleveref}
\newtheorem{theorem}{Theorem}
\crefname{assumption}{Assumption}{Assumptions}\Crefname{assumption}{Assumption}{Assumptions}
\usepackage{xspace}
\xspaceaddexceptions{\%}

\newtheorem{lemma}{Lemma}

\theoremstyle{definition}

\newtheorem{assumption}{Assumption}
\theoremstyle{remark}

\theoremstyle{plain}
\newcommand{\E}{\mathbb{E}}
\newcommand{\Prb}{\mathbb{P}}
\newcommand{\lo}{\ell}
\newcommand{\sg}{\sigma}
\DeclareMathOperator{\logit}{logit}
\newsavebox{\fitboxbox}
\newcommand{\fitbox}[1]{\sbox{\fitboxbox}{#1}\ifdim\wd\fitboxbox>\linewidth\resizebox{\linewidth}{!}{\usebox{\fitboxbox}}\else\usebox{\fitboxbox}\fi}
\makeatletter\newcommand{\allowtopfloat}{\global\@topnum\@ne\global\@botnum\@ne}\makeatother
\definecolor{zbrrow}{HTML}{FDEBDF}

\definecolor{zbr}{HTML}{C84E00}\newcommand{\zc}[1]{\textcolor{zbr}{#1}}\definecolor{refr}{HTML}{5E6B76}\newcommand{\rc}[1]{\textcolor{refr}{#1}}

\icmltitlerunning{What Verified RL Cannot See}

\AddToHook{shipout/before}{\normalfont\upshape\mdseries}
\makeatletter\renewcommand\NAT@nmfmt[1]{\mbox{\NAT@up#1}}\def\NAT@aysep{,\nobreak}\makeatother %
\pdfinfoomitdate=1 \pdftrailerid{} \pdfsuppressptexinfo=-1
\begin{document}
\binoppenalty=10000 \relpenalty=10000 %

\twocolumn[
  \icmltitle{What Verified RL Cannot See}
  \hypersetup{pdftitle={What Verified RL Cannot See},pdfauthor={Liang Yue, Lekai Chen, Eric A. Vance, Alvaro Velasquez, Ashutosh Trivedi},pdfsubject={}}

  \begin{icmlauthorlist}
    \icmlauthor{Liang Yue}{cu}
    \icmlauthor{Lekai Chen}{cu}
    \icmlauthor{Eric A. Vance}{cu}
    \icmlauthor{Alvaro Velasquez}{cu}
    \icmlauthor{Ashutosh Trivedi}{cu}
  \end{icmlauthorlist}
  \icmlaffiliation{cu}{University of Colorado Boulder, Boulder, Colorado, USA}
  \icmlcorrespondingauthor{Liang Yue}{liyu2195@colorado.edu}
  \icmlkeywords{distillation, reinforcement learning, verifiable rewards, GRPO, chain of thought}
  \vskip 0.10in
  {\centering\includegraphics[width=\textwidth]{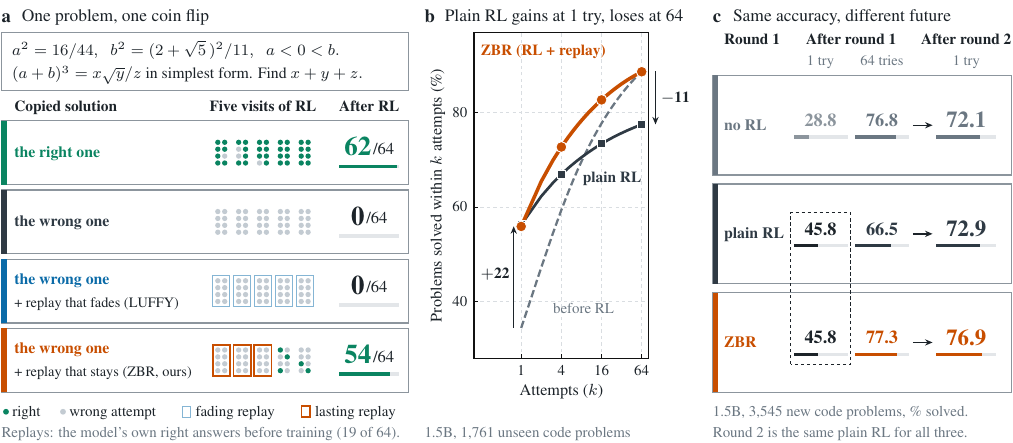}\par
  \captionof{figure}{\textbf{RL rewards only the answers that a student still samples. Where a whole group of attempts fails, Zero-Group Base Recall (ZBR, ours) replays a right answer from before imitation, and the next round of training learns from it.} (a)~Four copies of one 7B model imitate a right or a wrong solution of the same problem and then train by RL, two of them with a replay. A block of dots is a visit, eight attempts. One of 17 problems of this kind (\cref{app:case}). (b)~Pass@$k$, the share of problems solved within $k$ attempts (\cref{tab:code}). (c)~Two students with the same first attempt, and a third without a first round of RL, train on the same new problems (\cref{sec:round2}).}
  \label{fig:main}}
  \vskip 0.22in
]

\printAffiliationsAndNotice{}

\begin{abstract}
Reasoning models imitate a stronger teacher and then learn by reinforcement learning (RL) from verified rewards. Rising accuracy is taken to show that RL repairs the teacher's mistakes and readies a checkpoint for further training. We show that verified RL raises accuracy at one attempt while it spends \emph{reach}, the share of problems solved within many attempts. An answer made too rare to sample by wrong imitation or earlier RL never meets the verifier, and replays at fading weights return it only slowly. We split a teacher's wrong solutions at random between two otherwise identical students, in math, code and two model families, and follow students into a second round. The share solved within $k$ attempts before RL predicts,\vadjust{\vfill\pagebreak} with nothing fitted, how many problems RL rewards. On MATH and in code a wrong demonstration costs 8 to 16 points of reach after RL. Of two equally accurate checkpoints in code, the one that kept its reach ends the next round four points ahead. Zero-Group Base Recall (ZBR) replays a verified answer of the starting model at a fixed weight whenever all attempts fail, with no teacher and no second model in memory. On unseen math rewrites it matches plain RL at one attempt and lifts reach from 40.7\% to 49.5\%. In code it keeps more reach than plain RL trained four times as long. Preserving reach keeps RL from spending what its next round needs.
\end{abstract}
\newpage

\begin{figure}[t]
  \centering
  \includegraphics[width=\columnwidth]{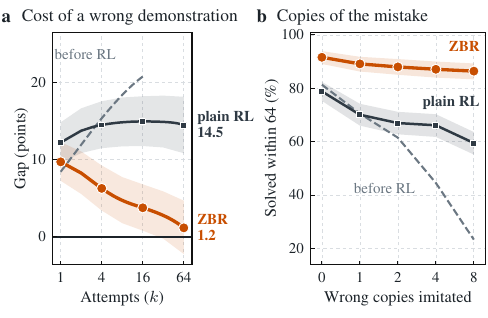}
  \caption{\textbf{A wrong instead of a right demonstration costs 12 to 15 points at every {\boldmath$k$} after plain RL, and more copies cost more.} (a)~Points by which a student shown a wrong solution, after plain RL or ZBR, trails one shown a right solution, after plain RL, on 766 problems at 7B. Before RL: up to 16 attempts. (b)~Functions solved within 64 attempts by the copies of the wrong program that a lottery gave them, two 1.5B students. 95\% bands.}
  \label{fig:design}
\end{figure}
\section{Introduction}
\label{sec:intro}

Reasoning models are trained in two stages. Kimi~k1.5 \citep{kimi2025k15}, T\"ulu~3 \citep{lambert2024tulu3}, Qwen3 \citep{yang2025qwen3} and DeepSeek-R1 \citep{guo2025deepseekr1} first imitate worked solutions and afterwards learn by reinforcement learning (RL) from verifiable rewards, and a growing line of open models applies RL to checkpoints distilled from a larger reasoner \citep{luo2025deepscaler,liu2025prorl,hu2026brorl,he2025justrl}. Imitation is thought to teach the model how to reason, and the verifier, which pays only for correct answers, to remove what the teacher got wrong. After corrupted demonstrations RL is reported to restore test accuracy \citep{misra2026restores}, and checkpoints are judged by this accuracy. Does it tell what a checkpoint can still learn?

It does not, because it misses \emph{reach}, the share of problems that a model solves within 64 attempts. On unseen code problems RL makes the first attempt right far more often, and it leaves the model with less reach than it had before (\cref{fig:main}b). The next round of training shows the price. The two checkpoints with RL in \cref{fig:main}c solve equally many of a set of new code problems at the first attempt. One had lost ten points of reach in an earlier round of RL. The other had kept it, because one term had been added to its RL, and after the same further RL it is four points ahead. The first finishes within a point of a checkpoint that had skipped the earlier round and started far behind.

\Cref{fig:main}a shows why on one MATH problem. A 32B teacher solves it correctly in one demonstration and leaves a fraction unreduced in another, and a coin flip decides which of two otherwise identical 7B students copies which. The \emph{starting model}, the 7B before imitation, finds the answer in nearly every third attempt. After the same RL the student with the right solution is right almost every time. The student with the wrong one fails in every attempt of RL and in all 64 after it. The verifier made no error. It never saw an attempt to reward.

\begin{figure*}[t]
  \centering
  \includegraphics[width=\textwidth]{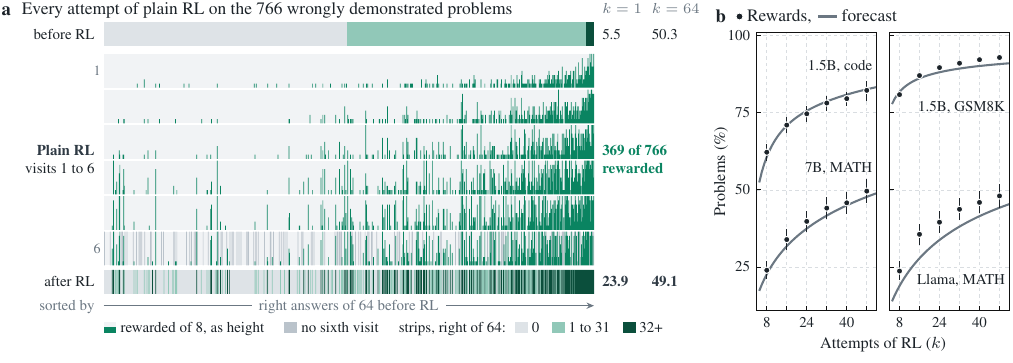}
  \caption{\textbf{RL rewards the problems that the student could still solve before it, as many as Pass@{\boldmath$k$} forecasts.} (a)~Columns are the 766 wrongly demonstrated problems at 7B, 123 of them with five visits. Strips show 64 samples, with Pass@$k$ (\%) beside them. (b)~Problems with a reward after so many attempts of RL, and Pass@$k$ before RL (GSM8K: step 450). 95\% intervals.}
  \label{fig:attempts}
\end{figure*}

Attempts are thus the clock of training. RL draws them in groups, here of eight per visit to a problem, and a group whose attempts all fail contributes zero gradient. With Pass@$k$ the share of problems solved within $k$ attempts, every fixed policy satisfies
\begin{equation*}
\Pr[\text{rewarded within $v$ visits}]\;=\;\text{Pass@}8v .
\end{equation*}
During training updates on other problems move the answer as well, and \cref{thm:coupling} bounds the difference that they make. What RL will reward is therefore largely settled before it begins (\cref{fig:attempts}b). A benchmark reads the curve at one attempt. RL reads it at the size of a group and, visit by visit, further out, and an answer that lies beyond has to wait, however good the verifier.

How long it waits depends on the push that brings it back. A push that fades with the answer's probability $p$, as that of RL itself does, takes a number of visits of order $1/p$. A push that stays takes order $\log(1/p)$ (\cref{thm:wait}). For an answer that comes once in a thousand attempts this means nearly 300 visits against 14 in simulation (\cref{fig:wait}b). The starting model still gives the answers that imitation has made rare. Our method, \emph{Zero-Group Base Recall} (ZBR), therefore samples it once before training, stores its right answers, and replays one of them at a fixed weight whenever a whole group of attempts fails. With this one added term the student with the wrong solution is right again in most attempts, whereas LUFFY \citep{yan2025luffy}, which replays the same solutions at a weight that fades, leaves it at zero. In every setting that we test ZBR ends above plain RL in reach, on training problems and on unseen ones (\cref{tab:ends}). RL without any imitation loses reach as well, and ZBR keeps most of it in math and in code (\cref{fig:alone}).

\begin{itemize}[leftmargin=*,itemsep=2.5pt,topsep=3pt,parsep=0pt]
\item \textbf{One law.} Pass@$k$ before RL tells how many problems RL will reward, and the probability of an answer tells how long it waits, $1/p$ visits under a push that fades with it and $\log(1/p)$ under one that stays (\cref{sec:loss,sec:zbr}).
\item \textbf{One added term.} ZBR returns 98\% to 100\% of the lost problems, plain RL about half. It needs no teacher and no second model in memory (\cref{sec:zbr}).
\item \textbf{One number for the next round.} A checkpoint brings to the next round what it solves within one group of attempts. Read before the round, this share picks the better of two checkpoints far more reliably than accuracy does (\cref{sec:direct}).
\end{itemize}
\section{Experimental Setup}
\label{sec:setup}

\subsection{Randomized Twins}
\label{sec:twins}
To learn how reach is lost we cause the loss ourselves, and let only chance separate the two students that we compare (\cref{fig:map}). Qwen2.5-32B-Instruct labels the MATH training problems \citep{hendrycks2021math}, and 766 of its labels are wrong. Two training files agree on all other problems, and a seeded split sends each wrong demonstration to one file and a correct one to the other. We distill one student on each file, training all weights. Each wrongly labeled problem thus has an \emph{exposed} student, which imitated the mistake, and a \emph{twin}, which imitated a correct solution. Both then run 450 steps of GRPO \citep{shao2024deepseekmath} with eight attempts per visit to a problem, a reward for correct answers only and no KL term.

The main starting model is Qwen2.5-7B-Instruct \citep{qwen2025qwen25}. We repeat the runs on MATH with \mbox{Llama-3.1-8B-Instruct} and with the raw base Qwen2.5-1.5B, and with a 0.5B teacher we train pairs of \mbox{Qwen2.5-1.5B-Instruct} students on KodCode functions \citep{xu2025kodcode} and on GSM8K \citep{cobbe2021training}. In code we also vary the copies of each wrong program, the update of RL and a second round after the first, which we run at 7B as well (\cref{app:recipes,app:round7}).

\subsection{Reach and Evaluation Sets}
\label{sec:reach}
We estimate Pass@$k$ without bias from up to 64 samples per problem and report it at $k=1$, where benchmarks read it, and at $k=64$, the reach of a model. An attempt is right if its final answer, or in code the output of its program, equals the key. The \emph{pool} of a problem holds the right ones of 16 samples that the starting model draws before training. A wrongly demonstrated problem is \emph{lost} if its pool holds a solution and the exposed student, after imitation, finds none in as many attempts.

Two kinds of problems are \emph{unseen} in every run. \emph{Rewrites} are checked versions of the wrongly demonstrated problems with new numbers, and of the functions with one detail changed. The held-out tests come from MATH, GSM8K, KodCode and the harder Omni-MATH \citep{gao2025omnimath}, without problems that resemble a training problem.
\begin{figure*}[t]
  \centering
  \includegraphics[width=\textwidth]{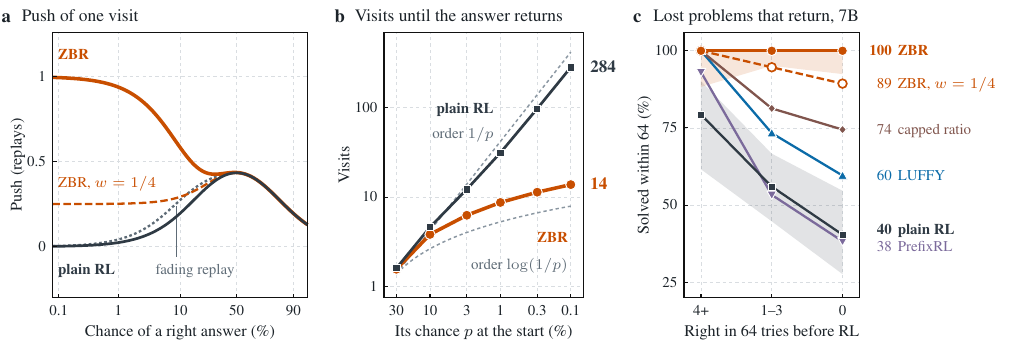}
  \caption{\textbf{A push that fades with the answer lets it wait, and a push that stays brings it back.} (a)~Expected push of one visit, in units of a replay (\cref{thm:wait}). (b)~Mean visits until the answer is right in half of all attempts, in simulation (\cref{app:wait}). (c)~Lost problems are the 151 that the starting model solves in 16 attempts and the 7B student, shown a wrong solution, does not. Share solved within 64 attempts after RL, by right answers in 64 before RL (29, 75 and 47 problems). 95\% bands. Updates: \cref{sec:updates}.}
  \label{fig:wait}
\end{figure*}
\section{Diagnosis of Reach Loss}
\label{sec:loss}

RL moves the two ends of the Pass@$k$ curve apart. We measure how far, deepen the exposure to mistakes, and ask what the problems that return have in common.

\subsection{First Attempts and Reach}
\label{sec:ends}
On the wrongly demonstrated problems RL makes the exposed student's first attempt right over four times as often as before. Its reach does not move, and the twins end 14.5 points higher. The students differ only in the solutions that chance gave them, so the demonstrations cause this gap. RL widens it at one attempt and narrows it within 16, but closes it nowhere (\cref{fig:design}a). It is about as wide in a second 7B seed, for Llama and in code, and it also opens on rewrites that no student trained on (\cref{app:seed2}). Filtering does not replace a right solution. Without the wrong ones in its file a student still ends 10.8 points below the twin at one attempt (\cref{app:filter}).

The lost problems show where the answers go. Imitation does not delete them but makes them rare. Within 64 attempts the student before RL still solves more than half of these problems, and RL does not raise this share.

\subsection{Exposure to a Wrong Demonstration}
\label{sec:exposure}
A single copy is the mildest exposure. \Cref{fig:design}b follows code students whose number of wrong copies was drawn by lot. Before RL reach falls with every doubling of the copies, from 81\% without one to 23\% with eight. RL returns most of what repetition has taken. The damage of the first copy remains, and after RL a function is still harder to reach with every further copy of its mistake.

\subsection{Blindness and the First Reward}
\label{sec:zero}
What the returning problems have in common is a reward. \Cref{fig:attempts}a shows every attempt of plain RL on the wrongly demonstrated problems. Rewards gather where 64 samples before RL held a right answer. Where they held none, four in five problems never bring one. On the problems that the run rewards, reach rises. On the others it falls by more than half, and the most common wrong answer spreads through the samples (\cref{app:lock}).

At each visit RL draws a group of eight attempts, \emph{mixed} if the verifier accepts some and rejects others. GRPO weights the score $\nabla\log\pi_\theta(o_j)$ of each attempt by its reward, standardized within the group. An unmixed group contributes zero gradient \citep{shen2026forgetting}, as on 73\% of the 7B visits here, nearly always since all attempts fail (\cref{app:empty}).

\begin{theorem}[Blindness]
\label{thm:coupling}
Let GRPO train on problem $i$, with batches drawn without regard to rewards.
\begin{enumerate}[label=(\alph*),leftmargin=*,itemsep=1pt,topsep=2pt,parsep=0pt]
\item Up to its first mixed group, the whole run is distributed as under a constant verifier on problem $i$.
\item If until its first reward the updates on other problems move its log-odds of a right answer by at most $d_i>0$, then for every $v$ the probability that it is rewarded within $v$ visits differs from its Pass@$8v$ before RL by less than $d_i/e$.
\end{enumerate}
\end{theorem}

Until its first reward a problem is thus trained as if it had no verifier. This holds for any architecture and optimizer, so what plain RL loses on problems that it never rewards, it loses through updates on other problems. Part (b) turns the curve before RL into a forecast. On average over any set of problems with mean bound $\bar d$,
\begin{equation}
\label{eq:law}
\big|\Pr[\text{rewarded within $v$ visits}]-\text{Pass@}8v\big|<\bar d/e ,
\end{equation}
with Pass@$8v$ measured before the first visit at the temperature of RL. We call the change of a problem's log-odds by updates on other problems its \emph{drift}. Over a set moves up and down offset each other, and a net drift of a tenth of a nat moves the forecast by less than four points.

\Cref{fig:attempts}b compares the two sides. With nothing fitted, the forecast misses the logged share by at most 2.4 points at 7B and on GSM8K, by 2.1 in code and by 7.7 for Llama, where the gap corresponds to a drift of about half a nat (\cref{app:law}). Most of what RL will reward is thus settled before RL begins, and it can be read from samples of the student. The law also says what longer training buys. Each further visit reads eight attempts further along the curve, so answers return in the order of their probability, the rarest ones last.
\section{Zero-Group Base Recall}
\label{sec:zbr}

What kind of push brings a lost answer back into RL? We first bound the wait under fading and lasting pushes and then build the smallest update that does not wait.

\subsection{Waiting Times of Fading and Lasting Pushes}
\label{sec:wait}
A lost answer returns only if an update raises its log-odds again. Let updates on other problems move them by at most $d$ in total. A problem is recovered once its answer is right with probability at least $\frac12$ (other levels: \cref{app:wait}).

\begin{theorem}[Waiting times]
\label{thm:wait}
Let RL start from success probability $p_0<\frac12$.
\begin{enumerate}[label=(\alph*),leftmargin=*,itemsep=1pt,topsep=2pt,parsep=0pt]
\item \emph{Fading push.} If a visit at success rate $p$ has an expected upward push of at most $Kp$, recovery takes at least  order $1/p_0$ expected visits, and its chance within $T$ visits is at most order $Tp_0$. This covers GRPO and every other reweighting of on-policy attempts with bounded steps. To first order under \cref{A-as:sep,A-as:grad} (\cref{app:open}) it also covers any replay weighted by at most a multiple of its solution's probability.
\item \emph{Lasting push.} If no visit pushes the log-odds down and every visit with a failed attempt pushes them up by at least $\delta>0$, recovery takes at most order $\frac1\delta\log\frac1{p_0}$ expected visits. With one logit per answer this covers GRPO that replays a verified solution at a fixed weight whenever all attempts fail.
\end{enumerate}
\end{theorem}

The proof follows the odds against a right answer. A fading push subtracts from them, at most $K$ per visit on average. A lasting push divides them, by at least $e^{\delta}$ at almost every visit. Odds of a thousand to one take hundreds of subtractions but only a dozen or so divisions, which is why the waits are of the order of the odds and of their logarithm. The same holds at the level of a single token, where the weights of the capped ratio and of LUFFY fade (\cref{app:open}). In \cref{fig:wait}a plain RL pushes hardest where half of the attempts are right and is silent on rare answers, a fading replay is silent with it, and a replay of weight one pushes hardest where plain RL is silent. Simulated waits follow the same two orders (\cref{fig:wait}b).

\subsection{Algorithm}
\label{sec:alg}
\Cref{thm:wait} says what a remedy needs. The missing signal has to act where the whole group fails, at a weight that does not vanish with the student's probability. ZBR adds one term to GRPO and meets both conditions (\cref{alg:zbr}). It takes two steps in practice.
\begin{enumerate}[leftmargin=*,itemsep=2pt,topsep=3pt,parsep=0pt]
\item \emph{Before RL}, sample the starting model once, 16 times per training problem, and store the answers that the verifier accepts, the pool. No second model stays in memory.
\item \emph{During RL}, when all eight attempts at a problem fail and its pool holds a solution, add one to the group. With weight $w=1$, which we use throughout, it is a ninth row with advantage 8 in a loss that averages over eight attempts. Visits with a reward do not change.
\end{enumerate}
ZBR needs no teacher and no further reward signal, and its replays are few, between one and about five solutions beside the 512 attempts of a step. A run takes at most about a fifth longer than plain RL (\cref{app:recipes}).

\begin{algorithm}[!t]
\caption{GRPO with ZBR, which adds lines 1 and 7--9}
\label{alg:zbr}
\begin{algorithmic}[1]
\REQUIRE starting model $\pi_0$, student $\pi_\theta$, verifier, $w=1$
\STATE \zc{$\mathcal P_i\leftarrow$ right answers among 16 samples of $\pi_0$, all $i$}
\FOR{each step of RL}
\FOR{each problem $i$ of the batch}
\STATE draw $o_1,\dots,o_8\sim\pi_\theta(\cdot\mid i)$, rewards $R_1,\dots,R_8$
\STATE $A_j\leftarrow$ standardized $R_j$, zero if all $R_j$ are equal
\STATE $g_i\leftarrow\frac18\sum_jA_j\nabla_\theta\log\pi_\theta(o_j\mid i)$
\STATE \zc{\textbf{if} all $R_j=0$ and $\mathcal P_i\neq\emptyset$ \textbf{then}}
\STATE \zc{\hspace*{1em}$g_i\leftarrow g_i+w\nabla_\theta\log\pi_\theta(o_i^\star\mid i)$,  $o_i^\star$ next in $\mathcal P_i$}
\STATE \zc{\textbf{end if}}
\ENDFOR
\STATE update $\theta$ with $\sum_ig_i/N$, $N$ the tokens of all attempts
\ENDFOR
\end{algorithmic}
\end{algorithm}

\begin{table}[t]
  \caption{\textbf{In all 14 rows ZBR beats plain RL in reach, and on every unseen set plain RL loses reach.} Problems solved (\%). Gain is ZBR minus plain RL, from unrounded values, $\pm$ half its 95\% interval. Base 1.5B: the raw base. Omni-MATH: one file. Code: first pair. GSM8K in training: \cref{tab:gsm}. $^\dagger$Pass@48.}
  \label{tab:ends}
  \centering\footnotesize\renewcommand{\arraystretch}{1.13}
  \setlength{\tabcolsep}{1.55pt}
  \begin{tabular}{@{}l@{\hspace{4pt}}>{\color{refr}}rr>{\columncolor{zbr!9}[\tabcolsep][2pt]}r@{\hspace{10pt}}>{\color{refr}}rr>{\columncolor{zbr!9}[\tabcolsep][2pt]}r@{\hspace{5.5pt}}r@{\hspace{3pt}}>{\scriptsize}r@{}}
  \toprule
   & \multicolumn{3}{c@{\hspace{10pt}}}{1 attempt} & \multicolumn{5}{c@{}}{64 attempts} \\
  \cmidrule(l{-8.4pt}r{12pt}){2-4}\cmidrule(l{-8.4pt}){5-9}
   & \multicolumn{1}{r}{\makebox[14pt][r]{\rc{Before}}} & \multicolumn{1}{r}{Plain} & \multicolumn{1}{r@{\hspace{10pt}}}{} & \multicolumn{1}{r}{\makebox[14pt][r]{\rc{Before}}} & \multicolumn{1}{r}{Plain} & \multicolumn{1}{r@{\hspace{5.5pt}}}{} & & \\
  Setting & \multicolumn{1}{r}{\rc{RL}} & \multicolumn{1}{r}{RL} & \multicolumn{1}{r@{\hspace{10pt}}}{\zc{\textbf{ZBR}}} & \multicolumn{1}{r}{\rc{RL}} & \multicolumn{1}{r}{RL} & \multicolumn{1}{r@{\hspace{5.5pt}}}{\zc{\textbf{ZBR}}} & \multicolumn{1}{r@{\hspace{3pt}}}{\makebox[0pt][r]{Gain}} & \multicolumn{1}{r@{}}{$\pm$} \\
  \midrule
  \multicolumn{9}{@{}l}{\textit{Wrongly demonstrated training problems} (766\,/\,766\,/\,1{,}206\,/\,766)} \\
  7B, MATH & 5.5 & 23.9 & 26.4 & 50.3 & 49.1 & 62.4 & 13.3 & 3.1 \\
  Llama 8B, MATH & 4.3 & 24.0 & 42.7 & 46.7 & 45.8 & 74.0 & 28.2 & 3.8 \\
  1.5B, code & 25.9 & 66.4 & 74.6 & 79.9 & 75.9 & 90.3 & 14.4 & 2.2 \\
  Base 1.5B, MATH & 3.7 & 7.7 & 7.1 & 42.3 & 37.6 & 48.0 & 10.4 & 3.1 \\
  \addlinespace[5pt]
  \multicolumn{9}{@{}l}{\textit{Lost after imitation} (151\,/\,249)} \\
  7B, MATH & 2.5 & 23.9 & 49.2 & 57.6 & 55.6 & 100.0 & 44.4 & 7.9 \\
  Llama 8B, MATH & 1.7 & 24.2 & 61.0 & \llap{\smash{$^\dagger$}}39.0 & 45.0 & 98.8 & 53.8 & 6.2 \\
  \addlinespace[5pt]
  \multicolumn{9}{@{}l}{\textit{Unseen, rewrites} (3{,}035\,/\,1{,}761)} \\
  7B, MATH & 10.5 & 15.6 & 15.7 & 46.5 & 40.7 & 49.5 & 8.8 & 2.4 \\
  1.5B, code & 34.6 & 54.9 & 55.2 & 88.2 & 75.9 & 87.2 & 11.4 & 2.6 \\
  \addlinespace[5pt]
  \multicolumn{9}{@{}l}{\textit{Unseen, held-out tests} (2{,}964\,/\,1{,}988\,/\,2{,}964\,/\,1{,}317\,/\,473\,/\,2{,}964)} \\
  7B, MATH & 66.0 & 70.2 & 71.6 & 94.2 & 91.0 & 94.2 & 3.2 & 0.6 \\
  7B, Omni-MATH & 24.4 & 26.9 & 28.2 & 57.5 & 50.0 & 56.6 & 6.6 & 1.5 \\
  Llama 8B, MATH & 41.4 & 43.3 & 47.7 & 88.4 & 77.4 & 85.2 & 7.8 & 1.0 \\
  1.5B, GSM8K & 56.7 & 76.7 & 78.4 & 95.5 & 94.3 & 96.2 & 2.0 & 0.5 \\
  1.5B, code & 66.6 & 81.3 & 81.5 & 94.6 & 90.3 & 93.8 & 3.5 & 1.7 \\
  Base 1.5B, MATH & 49.3 & 53.2 & 52.7 & 90.3 & 87.7 & 90.4 & 2.7 & 0.8 \\
  \bottomrule
  \end{tabular}
\end{table}
\begin{figure}[t]
  \centering
  \includegraphics[width=\columnwidth]{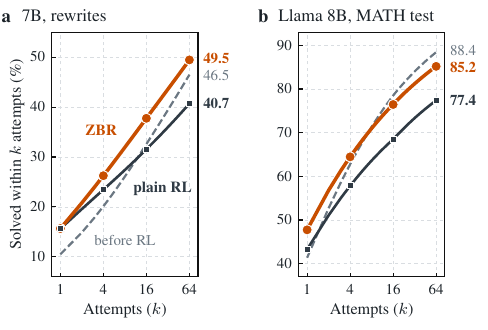}
  \caption{\textbf{On rewrites at 7B and on MATH at 8B ZBR gives up nothing at one attempt and ends 8 to 9 points above plain RL within 64.} Pass@$k$ of two students each, (a)~on 3{,}035 rewrites and (b)~on held-out MATH.}
  \label{fig:curves7}
\end{figure}

\subsection{Return of Lost Problems}
\label{sec:recovery}
\Cref{tab:ends} compares ZBR with plain RL in every setting. Within 64 attempts ZBR solves all 151 lost problems at 7B and nearly all for Llama and in code, plain RL about half. Over all wrongly demonstrated problems, many of them without a stored solution, the 7B student matches the reach of its twin under plain RL. Heavy exposure leaves little trace. Functions with eight wrong copies end higher after ZBR than functions without any after plain RL (\cref{fig:design}b). In code ZBR has more reach after 450 steps than plain RL after four times as many, on trained and on unseen functions alike (\cref{tab:long}).

Replays touch training problems only, and reach survives elsewhere too. To RL, an unseen problem is like a training problem before its first reward, since only updates on others move it. Plain RL lifts the frequent answers of such problems and lets the rare ones sink, and a benchmark at one attempt sees only the lift. On rewrites with new numbers plain RL and ZBR tie at one attempt, and within 64 ZBR ends 9 points higher (\cref{fig:curves7}a). On every held-out test plain RL raises accuracy and loses reach, and ZBR ends above it within 64 attempts. In the unit of attempts, 64 after plain RL solve as many held-out MATH problems as 21 did before it, and after ZBR as many as 62 (\cref{tab:equiv}). For Llama ZBR also leads by over 4 points at the first attempt. The fifth of held-out MATH that was solved most rarely before RL holds four fifths of the gap in reach and little more than a quarter of it at one attempt. In reach the usual pipeline can hand back less than it was given. Imitation and plain RL leave a raw 1.5B base with less reach than it had at the start, and with ZBR it keeps what it had (\cref{app:raw}).

\subsection{Comparison of Updates}
\label{sec:updates}
\begin{table}[t]
  \caption{\textbf{A fixed weight at failed groups returns the lost functions, and of the updates that keep plain RL's first attempt ZBR keeps the most reach.} Functions solved within 1 and 64 attempts (\%), second 1.5B pair. All replays draw on one pool. TAR replays at every visit, the random trigger at random problems, and SELF trains only if the greedy answer fails. Bold: highest reach. 7B: \cref{tab:one}. $^\dagger$Pass@48.}
  \label{tab:code}
  \centering\footnotesize\renewcommand{\arraystretch}{1.12}
  \setlength{\tabcolsep}{0pt}\renewcommand{\arraystretch}{1.14}
  \begin{tabular*}{\columnwidth}{@{}l@{\hspace{8pt}}r@{\extracolsep{0pt}\hspace{7pt}}r@{\extracolsep{\fill}}r@{\extracolsep{0pt}\hspace{7pt}}r@{\extracolsep{\fill}}r@{\extracolsep{0pt}\hspace{7pt}}r@{}}
  \toprule
   & \multicolumn{2}{c}{\makebox[0pt]{Lost (220)}} & \multicolumn{2}{c}{\makebox[0pt]{Rewrites (1{,}761)}} & \multicolumn{2}{c}{\makebox[0pt]{Test (473)}} \\
  \cmidrule{2-3}\cmidrule{4-5}\cmidrule{6-7}
  Update & 1 & 64 & 1 & 64 & 1 & 64 \\
  \midrule
  \rc{Before RL} & \rc{3.0} & \rc{\llap{\smash{$^\dagger$}}50.5} & \rc{34.5} & \rc{88.7} & \rc{66.6} & \rc{94.8} \\
  \addlinespace[2pt]
  \multicolumn{7}{@{}l}{\textit{No push from a stored solution}} \\
  Plain RL & 43.7 & 57.3 & 56.3 & 77.5 & 81.4 & 89.0 \\
  PrefixRL & 37.0 & 50.9 & 52.8 & 75.9 & 79.6 & 87.6 \\
  SELF & 38.9 & 82.7 & 51.7 & 92.0 & 76.0 & 95.5 \\
  \addlinespace[2pt]
  \multicolumn{7}{@{}l}{\textit{Fading weight, failed groups}} \\
  LUFFY & 52.2 & 69.5 & 56.3 & 81.0 & 81.1 & 89.2 \\
  Capped ratio & 57.2 & 75.0 & 55.4 & 83.2 & 79.7 & 91.0 \\
  \addlinespace[2pt]
  \multicolumn{7}{@{}l}{\textit{Fixed weight, other visits}} \\
  Random trigger & 48.1 & 71.4 & 56.4 & 86.0 & 80.8 & 92.4 \\
  TAR & 44.9 & 96.4 & 52.1 & \textbf{94.8} & 78.1 & \textbf{96.6} \\
  \addlinespace[2pt]
  \multicolumn{7}{@{}l}{\textit{Fixed weight, failed groups}} \\
  ZBR, $w=1/4$ & 72.4 & 90.9 & 55.8 & 82.7 & 81.8 & 92.2 \\
  \rlap{\smash{\color{zbr!9}\rule[-3.3pt]{\columnwidth}{11.2pt}}}\zc{\textbf{ZBR}} & 72.4 & \textbf{97.7} & 55.9 & 88.6 & 81.5 & 93.7 \\
  \bottomrule
  \end{tabular*}
\end{table}
A good update returns the lost problems and keeps reach elsewhere without giving up first attempts. ZBR makes two choices toward this, a weight that stays and a trigger, the failed group. \Cref{tab:code} varies both on one pool of solutions.

LUFFY \citep{yan2025luffy} and the capped ratio, a per-token importance ratio of at most one, replay the same solutions at the same failed groups, at weights that vanish with the student's probability. PrefixRL \citep{setlur2026prefixrl} lets the student continue their prefixes, which get no push. On the lost problems a weaker weight that stays beats a stronger one that fades. At 7B a quarter of ZBR's weight returns 94\% of them and the capped ratio 83\%, with more than twice the gradient per replay (\cref{tab:one}). The fading weights fall behind most where the answer was rarest (\cref{fig:wait}c), as \cref{thm:wait} predicts.

The trigger decides where the replays land. If as many go to random problems of the batch, most of the reach elsewhere is kept too, but only 71\% of the lost functions return. Targeted Adaptive Replay (TAR) \citep{li2026tar} is the other lasting push of \cref{thm:wait}. It replays at every visit, over a hundred solutions a step, returns nearly as many lost functions as ZBR and keeps the most reach on unseen ones. It also holds the student near the starting model. At one attempt it ends below plain RL on unseen functions and far below ZBR on the lost ones, and its training takes more than twice as long as ZBR's (\cref{app:tar}). SELF \citep{nguyen2026self}, which trains only where the greedy answer fails, lies on the same side. The usual KL penalty ties the student to the checkpoint that imitation has already damaged, and a replay of the run's own right attempts waits for the first of them. Both, and DPH-RL \citep{li2025divergence}, leave over a quarter of the lost functions unsolved (\cref{app:more}). Among the updates that keep plain RL's first attempt, ZBR keeps the most reach.
\section{Direct and Continual RL}
\label{sec:direct}

Unseen problems lose reach although nobody demonstrated them wrongly. Does RL need imitation to lose reach, and what does the loss cost a checkpoint that goes on training?

\subsection{RL without Imitation}
\label{sec:alone}
\begin{figure}[t]
  \centering
  \includegraphics[width=\columnwidth]{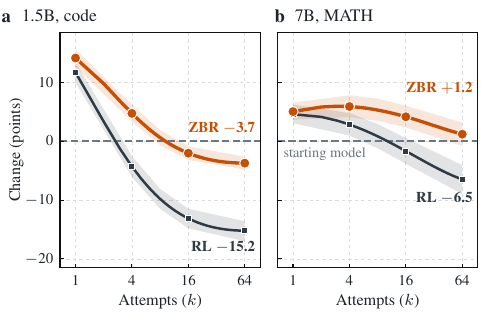}
  \caption{\textbf{RL loses reach without imitation too, and ZBR keeps most of it.} Change in Pass@$k$ on unseen rewrites since the starting model, for RL that starts from it, (a)~in code, mean of four seeds, and (b)~on MATH. 95\% bands.}
  \label{fig:alone}
\end{figure}
\Cref{thm:coupling} does not ask who made an answer rare. RL itself lets rare answers sink, so it should lose reach from the starting model as well \citep{yue2025does}, and at both scales it does (\cref{fig:alone}). In code RL gains 12 points on the rewrites at the first attempt and loses 15 within 64. At 7B it loses reach on the rewrites, on both tests and even on training problems that the starting model could solve.

ZBR now replays the model's own earlier answers, and the same term keeps most of that reach. At 7B it stays within two points of the starting model on every set. It also ends above RL at both ends of the curve, in code over the average of four seeds and at 7B alike (\cref{tab:alone}). Imitation decides how much reach is left when RL starts, and RL spends reach whether or not imitation came first.

\subsection{A Second Round of RL}
\label{sec:round2}
\begin{figure*}[t]
  \centering
  \includegraphics[width=\textwidth]{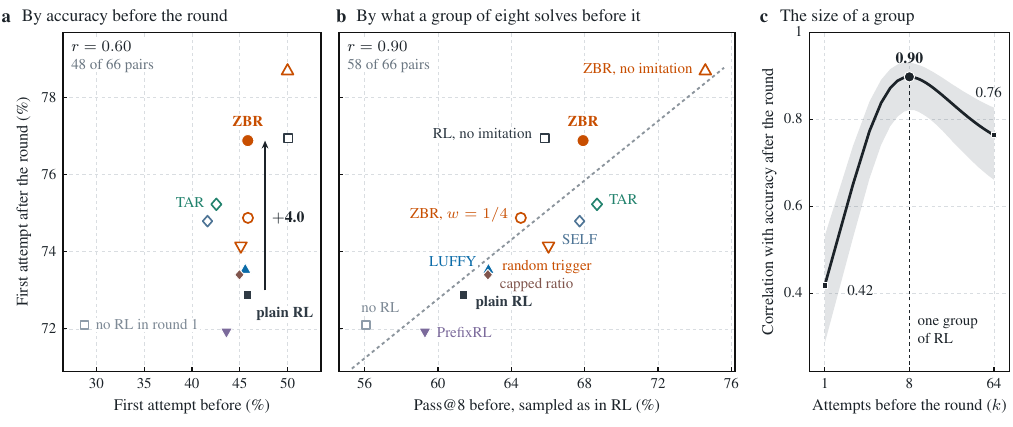}
  \caption{\textbf{Accuracy after a second round of RL follows what one group of attempts solves before it.} Each mark is one first round, followed by the same second round of plain RL on 3,545 new code problems, 1.5B (\cref{tab:round2}). First attempt after the round against (a)~the first attempt before it and (b)~Pass@8 before it, sampled as in RL, and the pairs of students in which each picks the one that ends ahead. (c)~The correlation in (b) for every Pass@$k$, 95\% band. Marks as named in (b).}
  \label{fig:continual}
\end{figure*}
Training seldom ends after one round, and the next one starts from the reach that the last one has left. We train the code students of twelve first rounds once more, with the same plain RL, on 3{,}545 rewrites and LeetCode problems that are new to them (\cref{app:round2}).

\Cref{fig:main}c shows three of them. The student with plain RL and the student with ZBR enter this round with the same first attempt, and the ZBR student leaves it 4.0 points ahead. Its lead, and the ranking of \cref{sec:choice}, hold in each training file alone (\cref{tab:r2files}). What accuracy did not show before the round has become accuracy after it. The student that went from imitation straight into the round enters 17 points below the one with a first round of plain RL and ends less than one below it. That round had paid for accuracy with ten points of reach, and the next learned from what was left.

The law of \cref{thm:coupling} says where the gain comes from. A benchmark reads the curve at one attempt, and a group of RL reads it at eight, where the two students differ. At success probability $p$ all eight attempts are right with probability $p^8$, which leaves nothing to teach, and some but not all with probability $1-(1-p)^8-p^8$, which lets GRPO push $p$ up. The two add up to $1-(1-p)^8$, and that is Pass@8. The first visits reward 70\% of the problems for the ZBR student and 62\% for the other, both within two points of the forecast of \cref{eq:law}. Over the whole round the share of rewarded problems follows the reach at its start, with a correlation of 0.93 over the twelve first rounds, and not the first attempt (\cref{fig:round2rewards}). Accuracy after the round follows Pass@8 before it, sampled as in RL, with a correlation of 0.90 (\cref{fig:continual}b), and across $k$ the correlation peaks near the size of a group (\cref{fig:continual}c).

Reach that is kept on one family of problems opens another. The first round trains and replays KodCode functions only, so LeetCode is a new benchmark. On the LeetCode problems of the round the ZBR student ends 4.3 points ahead at the first attempt and on those of neither round 2.4, while on the held-out functions the two tie. On the problems of the round it also leads the eight other updates of \cref{tab:code}, by 1.7 points over TAR, which enters with the most reach and a lower first attempt, and by up to 5.0 over the rest.

\subsection{Choice of a Checkpoint}
\label{sec:choice}
Which of two checkpoints should go on training? The law names the reading. The first visit of the next round rewards the problems that a checkpoint solves within one group of attempts, so Pass@$G$, with $G$ the size of a group, ranks checkpoints by what they can learn from on the problems that the round trains on. Over all pairs of the twelve first rounds Pass@8 before the round picks the student that ends ahead in 58 of 66, accuracy in 48. Among the nine updates of \cref{tab:code}, whose first attempts lie close together, accuracy picks little better than a coin, 20 of 36, and Pass@8 picks 33. The reading costs one group of attempts per problem and no training, and where reach has been measured the same samples give it (\cref{tab:readings}). It turns the choice of a checkpoint into a forecast, and it favors the update that kept its reach.
\section{Related Work}
\label{sec:related}

\textbf{Reach under RL.} Verified RL mostly amplifies what a model can already do \citep{yue2025does,wu2025invisible,shao2026spurious}. Pass@1 can rise even while Pass@$k$ falls \citep{zhang2026verdicts,oh2026tax,zhou2026inversion,liu2026nofreelunch}, traced to continued updates on solved problems \citep{yuan2026overtraining}, to scatter among problems that start alike \citep{yang2026crossovers} and to forgetting within a run \citep{shen2026forgetting}, and countered by a divergence penalty \citep{hou2026projection,nguyen2026self} or a many-attempt objective \citep{matrenok2026sharpening}. These works compare RL with its start. We start before imitation, randomize the cause, and follow the loss into the next round of training.

\textbf{Imitation before RL.} Pass@$k$ after fine-tuning predicts better than accuracy what RL will add \citep{kang2026quagmires}, and diverse demonstrations leave more problems within the reach of RL \citep{zhang2026diversesft,hou2026rethinking}. We show which $k$ counts, the size of a group, and forecast how many problems RL rewards, and which.

\textbf{Signals for failed groups.} Policy gradient is slower the rarer the optimal action \citep{mei2020global,huang2026coverage}, and reweighting of hard problems leaves failed groups without a gradient \citep{tajwar2026maxrl}. Such groups receive traces of a stronger model at shaped weights \citep{yan2025luffy}, supervised steps on expert solutions \citep{liu2025superrl,ma2026relift}, continuations of verified prefixes \citep{setlur2026prefixrl}, distillation \citep{han2026rstg}, relabeled failures \citep{shang2026rescue}, or replay of the run's own attempts \citep{shen2026forgetting,sheng2026replay}. Here the experts can be wrong, so ZBR recalls the model from which training began. Closest is TAR \citep{li2026tar}, which replays solutions of that model at every visit. We act where RL is blind.
\section{Conclusion}
\label{sec:conclusion}

Reports of post-training should show both ends of the Pass@$k$ curve. Accuracy does not tell a student that kept its reach from one that spent it. The next round does. One more column, Pass@8, would have told the two students of \cref{fig:main}c apart before that round was paid for, because it is what one group of RL sees. A few samples per problem before and after imitation find the answers that it has made rare, and the curve before RL tells how many problems the run will reward. If training goes on, a checkpoint should be chosen by its reach as well as by its accuracy. Our evidence covers verifiers with a binary reward, models up to 8B, and problems for which one right solution is stored when every attempt fails.

Verified RL rewards only what a student samples. Wherever a verifier pays for a model's own attempts, imitation decides what there is to reward when RL begins, and every round of RL decides it for the next. Replaying the model's own earlier solutions, where a whole group fails and at a weight that does not fade, keeps within reach what it could already solve. What stays within reach is what it can go on to learn.

\clearpage
\section*{Impact Statement}
Reasoning models are routinely distilled from larger models and then trained with verified rewards. This work shows that a teacher's wrong demonstration can remove a correct answer that later verified training does not restore, while test accuracy rises, and it gives a check that locates the affected problems and a training change that recovers them. We see no new risk of misuse; the main consequence is better auditing of training data and of distilled models.

\section*{AI Disclosure Statement}
The authors directed this research, made its design decisions, and checked every result, source and passage of the text. Generative AI tools assisted with designing experiments, writing and running analysis code, and drafting text.

\bibliography{refs}
\bibliographystyle{icml2027}

\newpage
\appendix
\onecolumn
\raggedbottom
\makeatletter\setlength{\@fptop}{0pt}\setlength{\@fpbot}{0pt plus 1fil}\setlength{\@fpsep}{16pt plus 2pt minus 2pt}\makeatother
\section{Proofs}
\label{app:theory}

\Cref{thm:coupling} combines \cref{A-thm:coupling,A-thm:drift}. The bounds of \cref{thm:wait} are those of \cref{A-thm:wait}, and \cref{A-lem:jump,A-thm:open} show which updates they cover.

\subsection{Setting}
\label{app:setting}

\textbf{Problems.} Problem $i$ has a prompt $x_i$ and a verifier that splits the finite set of outputs into the accepted set $C$ and the rejected set $W$. The policy $\pi_\theta$ is positive and differentiable in $\theta$. We write $p=\pi_\theta(C\mid x_i)$ for the chance of a right answer, $\lo=\log\frac{p}{1-p}$ for its log-odds, $\sg(\lo)=1/(1+e^{-\lo})$, and $F_k(\lo)=1-(1-\sg(\lo))^k$ for Pass@$k$ at log-odds $\lo$. A chance of a right answer belongs to a sampler, and statements about rewards refer to the sampler and the verifier of RL.

\textbf{Groups.} A visit draws $G$ attempts, eight in every run. Given the parameters, $M\sim\mathrm{Bin}(G,p)$ of them are right, and the group is mixed if $0<M<G$.

\textbf{Runs.} A run is a sequence $(\theta_t,s_t)$ of parameters and optimizer states. Step $t$ draws a batch $B_t$ of problems and a group for each of them, and
\[(\theta_{t+1},s_{t+1})=\Phi\big(\theta_t,s_t,B_t,\{o_{j,l}\},\{A_{j,l}\},U_t\big),\]
where $o_{j,l}$ and $A_{j,l}$ are the attempts at problem $j$ and their advantages, and $U_t$ is noise. The map $\Phi$ is arbitrary. It may contain any architecture, Adam, clipping, importance weights between sampler and trainer, a normalization by token counts, and penalties that do not use the rewards. The advantages are the rewards standardized within the group, and zero if all rewards are equal. Batches are drawn without regard to rewards, so $B_t$ depends only on the earlier batches and on noise of its own.

\subsection{Proof of Theorem 1}
\label{app:drift}

\begin{theorem}[Coupling]\label{A-thm:coupling}
Fix a problem $i$. Let run A use its verifier and run B a verifier that rejects every attempt at problem $i$, everything else equal, both driven by the same noise. Let $\tau$ be the first step at which run A draws a mixed group for problem $i$, with $\tau=\infty$ if there is none. Then the batches, the attempts and the pairs $(\theta_t,s_t)$ of the two runs coincide for every $t\le\tau$.
\end{theorem}

\begin{proof}
Every step, a nondeterministic sampling engine included, is a function of the state and of fresh noise, so the two runs can be built on one probability space. At $t=0$ they share their initialization. Suppose that they coincide at some $t<\tau$. Both draw the same batch, and with the same parameters and noise the same attempts. Every problem other than $i$ has the same verifier in both runs and hence the same advantages. If $i\in B_t$, its group in run A is not mixed, so all its advantages are zero, as they are in run B. With the same noise $\Phi$ returns the same $(\theta_{t+1},s_{t+1})$, and the induction runs up to $t+1=\tau$.
\end{proof}

\noindent This is \cref{thm:coupling}(a). Whatever happens to problem $i$ before its first mixed group, a rise or a fall of its success rate included, happens in the same way without a verifier. The proof does not use that a reward is binary. With partial credit a group is silent when its rewards are all equal, and the theorem holds for the first group in which they are not.

\begin{lemma}\label{A-lem:axis}
For every $k\ge1$, $F_k$ increases with the slope $\kappa_k(\lo)=k\,p\,(1-p)^k<\frac1e$. Hence $|F_k(\lo')-F_k(\lo)|<\frac1e|\lo'-\lo|$ for $\lo'\ne\lo$.
\end{lemma}

\begin{proof}
Since $dp/d\lo=p(1-p)$, $F_k'=k\,p(1-p)^{k}$. It is largest at $p=\frac1{k+1}$ and equals $(1+\frac1k)^{-(k+1)}<\frac1e$ there.
\end{proof}

\begin{figure}[!ht]
  \centering
  \includegraphics[width=3.25in]{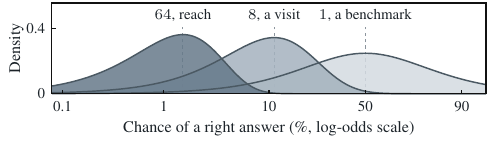}
  \caption{\textbf{Every number of attempts looks at its own place on the log-odds axis.} Density $\kappa_k$ of Pass@$k$ (\cref{A-lem:axis}) for a benchmark, for one visit of RL and for reach.}
  \label{fig:axis}
\end{figure}

\noindent For a set of problems Pass@$k$ is thus the share to the right of $-\log k$ on the log-odds axis, blurred by the width of $\kappa_k$, about one and a half nats. A benchmark reads the axis at $0$, a group of eight attempts at $-\log8$ and reach at $-\log64$ (\cref{fig:axis}). Two students with the same Pass@1 can therefore differ in what a group of RL sees.

\noindent Let $\lo_0$ be the log-odds of a problem when the count of its visits begins, $\lo_v$ its log-odds before the $v$-th visit, and $T$ the first visit with a right attempt. Before $T$ the problem's own groups add nothing to any update, so $\lo_v-\lo_0$ is the sum of the changes that updates on other problems cause.

\begin{theorem}[Forecast with drift]\label{A-thm:drift}
(a) If $|\lo_v-\lo_0|\le d$ at every visit $v\le T$, with $d>0$, then for every number of visits $v$
\[F_{Gv}(\lo_0-d)\le\Prb[T\le v]\le F_{Gv}(\lo_0+d),\qquad\text{hence}\qquad\big|\Prb[T\le v]-F_{Gv}(\lo_0)\big|<\frac de .\]
(b) For the problems $i$ of a set $Q$ let $D_{i,u}$ be the log-odds before visit $u$ minus those at the start, and $T_i$ the first visit with a right attempt. If the mean of $\Prb[T_i\le v]$ lies strictly between 0 and 1, there is exactly one number $s$ with
\[\frac1{|Q|}\sum_{i\in Q}F_{Gv}(\lo_{i,0}+s)=\frac1{|Q|}\sum_{i\in Q}\Prb[T_i\le v],\]
and $s=\sum_{i,u\le v}\E[\omega_{i,u}D_{i,u}]\big/\sum_{i,u\le v}\E[\omega_{i,u}]$ is a mean of the drifts with weights $0\le\omega_{i,u}<\frac1e$ that vanish after the first reward.
\end{theorem}

\begin{proof}
(a) Let $\mathcal F_v$ be the history up to the start of visit $v$ and $p_\pm=\sg(\lo_0\pm d)$. Given $\mathcal F_v$ the attempts are independent with success rate $p_v$, so $\Prb[T>v\mid\mathcal F_v]=\mathbf 1\{T>v-1\}(1-p_v)^G$ lies between $\mathbf 1\{T>v-1\}(1-p_+)^G$ and $\mathbf 1\{T>v-1\}(1-p_-)^G$. Taking expectations and iterating gives $(1-p_+)^{Gv}\le\Prb[T>v]\le(1-p_-)^{Gv}$, which is the first display. The second follows from \cref{A-lem:axis}.

(b) $F_{Gv}$ increases strictly from 0 to 1, so $s$ exists and is unique. Fix a problem, drop its index, and put $p'=\sg(\lo_0+s)$ and $q_u=(1-p')^{G(v-u)}\,\Prb[T>u]$. Then $q_0-q_v=\Prb[T\le v]-F_{Gv}(\lo_0+s)$, and
\[q_{u-1}-q_u=(1-p')^{G(v-u)}\,\E\big[\mathbf 1\{T\ge u\}\big((1-p')^G-(1-p_u)^G\big)\big]=\E\big[\omega_u(D_u-s)\big]\]
with $\omega_u=(1-p')^{G(v-u)}\,\mathbf 1\{T\ge u\}\,\bar\kappa_u$, where $\bar\kappa_u$ is the mean of $\kappa_G$ between $\lo_0+s$ and $\lo_u$. Summing over $u\le v$ and over the problems gives $0=\sum_{i,u\le v}\E[\omega_{i,u}(D_{i,u}-s)]$.
\end{proof}

\noindent Part (a) is \cref{thm:coupling}(b), and its average over a set of problems is \cref{eq:law}. Part (b) reads the gap in the other direction. We call $s$ the \emph{implied drift} of the set. It is a net drift, in which moves up and down offset each other, and \cref{tab:law} reports it for our runs.

\subsection{Proof of Theorem 2}
\label{app:wait}

We follow one problem from visit to visit and write $\lo_{v+1}-\lo_v=J_v+\beta_v$, where $J_v$ is the push of the update on the problem's own group at visit $v$ and $\beta_v$ the change that all other updates cause until the next visit. We write $J_v^+=\max(J_v,0)$. Recovery means reaching a level $p\ge p^\ast$ with $p_0<p^\ast$, and $\tau$ is the number of visits that it takes. The main text uses $p^\ast=\frac12$.

\begin{theorem}[Waiting times]\label{A-thm:wait}
(a) \emph{Fading push.} Suppose that $\E[J_v^+\mid\mathcal F_v]\le Kp_v$ at every visit before recovery and that $\sum_{u\le v}\beta_u\le d$ for every such $v$. If $B=e^{-d}\,\frac{1-p_0}{p_0}-\frac{1-p^\ast}{p^\ast}$ is positive, then
\[\E\,\tau\ge\frac BK\qquad\text{and}\qquad\Prb[\tau\le T]\le\frac{KT}B\quad\text{for every number of visits }T.\]
(b) \emph{Lasting push.} Suppose that $J_v\ge0$, that $J_v\ge\delta>0$ with conditional probability at least $q>0$ at every visit before recovery, and that $\sum_{u\le v}\beta_u\ge-d$ for every such $v$. With $N=\big\lceil(d+\logit p^\ast-\logit p_0)/\delta\big\rceil$, $\E\,\tau\le N/q$ and $\Prb[\tau>T]\le N/(qT)$.
\end{theorem}

\begin{proof}
(a) Let $z_v=\lo_0+d+\sum_{u<v}J_u^+$, so that $\lo_v\le z_v$ up to recovery, and let $Y_v=e^{-z_v}$, which never increases. Since $e^{-x}\ge1-x$, $\E[Y_{v+1}\mid\mathcal F_v]\ge Y_v-Y_v\E[J_v^+\mid\mathcal F_v]\ge Y_v-KY_vp_v$, and $Y_vp_v\le e^{-z_v}\sg(z_v)\le1$. Hence $Y_{v+1}+Kv$ is a submartingale in the number $v$ of visits. After $\tau$ visits $z\ge\lo\ge\logit p^\ast$, so $Y\le\frac{1-p^\ast}{p^\ast}$, and $Y\le Y_1=e^{-d}\frac{1-p_0}{p_0}$ always. Optional stopping at $\tau\wedge T$ gives $Y_1\le\frac{1-p^\ast}{p^\ast}\Prb[\tau\le T]+Y_1\Prb[\tau>T]+K\,\E[\tau\wedge T]$, that is, $B\,\Prb[\tau\le T]\le K\,\E[\tau\wedge T]\le KT$. If $\E\tau<\infty$, $T\to\infty$ gives $B\le K\,\E\tau$.

(b) Before recovery $\lo_v\ge\lo_0-d+\sum_{u<v}J_u$, so $N$ pushes of at least $\delta$ suffice, and the wait for each has mean at most $1/q$. The second bound is Markov's inequality.
\end{proof}

\noindent In words, a fading push lowers the odds $e^{-\lo}$ against a right answer by at most $K$ per visit on average, and a lasting push divides them by at least $e^\delta$. The bound in (a) also holds for the expected dynamics $\dot\lo\le cKp$, because then $\frac d{dt}e^{-\lo}\ge-cK$.

\begin{lemma}[Push of a group and of a replay]\label{A-lem:jump}
Let the gradient of a group be the mean of $A_l\nabla\log\pi_\theta(o_l)$ over its attempts, with $A_l$ the reward standardized by the sample standard deviation, and let $\gamma_M=\sqrt{(G-1)\,M(G-M)/G^3}$.
\begin{enumerate}
\item[(a)] In every parameterization, a mixed group with $M$ right attempts has $\E[\langle\nabla\lo,g\rangle\mid M]=\gamma_M\|\nabla\lo\|^2$.
\item[(b)] Let the answers be drawn from a softmax with one logit each, the rest of an output having separate parameters, and let one answer be right. A step $\eta$ along $g$ raises $\lo$ by at least $\eta\gamma_M\ge\eta(G-1)/G^{3/2}$, and a step along $w\nabla\log\pi_\theta(o)$ for a verified solution $o$ raises it by at least $\eta w(1-p)$.
\end{enumerate}
\end{lemma}

\begin{proof}
With $M$ right attempts the advantages are $a_+>0$ on right and $-a_-<0$ on wrong attempts, with $Ma_+=(G-M)a_-=G\gamma_M$.
(a) We have $\nabla\log\pi_\theta(o)=(1-p)\nabla\lo+\nabla\log\pi_\theta(o\mid C)$ for $o\in C$ and $-p\nabla\lo+\nabla\log\pi_\theta(o\mid W)$ for $o\in W$. Given $M$ the attempts are independent draws from $\pi_\theta(\cdot\mid C)$ and $\pi_\theta(\cdot\mid W)$, under which the last terms have mean zero. The mean is $\frac1G\big(Ma_+(1-p)+(G-M)a_-p\big)\|\nabla\lo\|^2$.
(b) With logits $z_a$ and the right answer $y$, $\lo=z_y-\log\sum_{b\ne y}e^{z_b}$. Because the advantages sum to zero, a step along $g$ raises $z_y$ by $\eta Ma_+/G=\eta\gamma_M$ and raises no other logit. A step along $w\nabla\log\pi_\theta(o)$ raises $z_y$ by $\eta w(1-p)$ and lowers all others.
\end{proof}

\noindent\textbf{From these bounds to \cref{thm:wait}.} (a)~An update that moves a problem only when one of its own attempts is right, and then by at most $J$, has $\E[J_v^+\mid\mathcal F_v]\le J\,\big(1-(1-p_v)^G\big)\le GJp_v$, so \cref{A-thm:wait}(a) applies with $K=GJ$. This covers GRPO and every reweighting of on-policy attempts with bounded steps, and at $p^\ast=\frac12$ the bound is of order $1/p_0$. (b)~A visit with $p<\frac12$ contains a failed attempt with probability at least $1-2^{-G}$, so \cref{A-thm:wait}(b) applies with $q=1-2^{-G}$. With one logit per answer, GRPO that replays a verified solution at weight $w$ after every failed group has $\delta=\eta\min\{(G-1)/G^{3/2},\,w/2\}$ by \cref{A-lem:jump}(b).

\noindent\textbf{\Cref{fig:wait}a and b.} Panel (a) draws the expected push of one visit in units of $\|\nabla\lo\|^2$, the push of one replayed solution at small $p$. It is $\E\gamma_M$ for plain RL, and a replay of weight $w(p)$ after a failed group adds $w(p)(1-p)^{G+1}$. The weight is 1 and $\frac14$ for ZBR and $2p$ for the fading replay, the importance ratio for a problem that the starting model solves in half of its attempts. Panel (b) simulates groups of eight attempts without drift. A mixed group raises the log-odds by $0.6\sqrt{M(G-M)/(G-1)}$, a replay by 0.5, and a solution is at hand at nine of ten failed groups. Each point is the mean of 4,000 runs, with a standard error below 1\% of its value.

\subsection{Weights That Fade and Weights That Last}
\label{app:open}

A replay may weight its solutions in many ways. Any update that is a weighted sum of scores $\nabla\log\pi_\theta(o)$ has an expected gradient $\E g=\sum_o\nu(o)\nabla\log\pi_\theta(o)$, where $\nu(o)$ is the expected weight that output $o$ receives. We write $\nu(C)$ and $\nu(W)$ for the sums over $C$ and $W$.

\begin{assumption}[Separation]\label{A-as:sep}
$|\langle\nabla\lo,\nabla\log\pi_\theta(o\mid C)\rangle|\le\chi\|\nabla\lo\|^2$ for $o\in C$ along the run. With one logit per answer, separate parameters for the rest of an output and one right answer, $\chi=0$.
\end{assumption}

\begin{assumption}[Bounded gradient]\label{A-as:grad}
$\Lambda_0\le\|\nabla\lo\|^2\le\Lambda$ along the run. With one logit per answer, $1\le\|\nabla\lo\|^2\le2$.
\end{assumption}

\noindent\emph{Decisive token.} To follow weights that are set token by token, suppose that the outputs are generated with a separate softmax at every context and that every accepted output emits the token $y$ at one context $h^\ast$. We write $\varepsilon=\pi_\theta(y\mid h^\ast)$, so that $p\le\varepsilon$, and $\lambda=\logit\varepsilon$.

\begin{theorem}[Replays]\label{A-thm:open}
(a) \emph{Weights at most a multiple of the solution's probability.} Suppose that $|\nu(o)|\le K\pi_\theta(o)$ for every $o\in C$, and that $\nu$ is proportional to $\pi_\theta$ on $W$ with $|\nu(W)|\le K$. Under \cref{A-as:sep,A-as:grad} the first-order change of $\lo$ per visit, $\eta\langle\nabla\lo,g\rangle$, has a mean of at most $\eta K(2+\chi)\Lambda\,p$, as \cref{A-thm:wait}(a) asks.
(b) \emph{Weights at most a multiple of the token's probability.} In the decisive-token model let a replay weight the decisive token by at most $K\varepsilon$. Then the push on $\lambda$ has a mean of at most order $\varepsilon$, with GRPO's own groups included, and recovery takes at least order $1/\varepsilon_0$ expected visits.
(c) \emph{Fixed weight.} Replaying verified solutions at weight $w$ has $\langle\nabla\lo,\E g\rangle\ge w\,(1-p-\chi)\|\nabla\lo\|^2$, which stays away from zero as $p\to0$ if $\chi<\frac12$. In the decisive-token model it raises $\lambda$ by at least $\eta w(1-\varepsilon)$.
\end{theorem}

\begin{proof}
For $o\in C$, $\nabla\log\pi_\theta(o)=(1-p)\nabla\lo+\nabla\log\pi_\theta(o\mid C)$, and for $o\in W$ it is $-p\nabla\lo+\nabla\log\pi_\theta(o\mid W)$. Hence
\[\langle\nabla\lo,\E g\rangle=\big((1-p)\nu(C)-p\,\nu(W)\big)\|\nabla\lo\|^2+X_C+X_W,\qquad X_C=\sum_{o\in C}\nu(o)\langle\nabla\lo,\nabla\log\pi_\theta(o\mid C)\rangle,\]
and $X_W$ likewise. (a) $|\nu(C)|\le Kp$, $p\,|\nu(W)|\le Kp$ and $|X_C|\le K\chi p\|\nabla\lo\|^2$. $X_W=0$, because $\sum_{o\in W}\pi_\theta(o\mid W)\nabla\log\pi_\theta(o\mid W)=0$. (c) Here $\nu(C)=w$, $\nu(W)=0$, $X_W=0$ and $X_C\ge-w\chi\|\nabla\lo\|^2$.

(b) A weight $\omega$ on the decisive token adds $\omega(e_y-\pi_\theta(\cdot\mid h^\ast))$ to the logits at $h^\ast$, and $\langle\nabla\lambda,e_y-\pi\rangle=(1-\varepsilon)+\sum_{a\ne y}\pi_a^2/(1-\varepsilon)$ lies between $1-\varepsilon$ and $2(1-\varepsilon)$. With $\omega\le K\varepsilon$ and at most $m$ solutions per visit the replay raises $\lambda$ by at most $2\eta mK\varepsilon$, to first order. A mixed group contains an attempt that emits $y$ at $h^\ast$, which happens with probability at most $G\varepsilon$, and moves $\lambda$ by at most some $J$. The upward push thus has a mean of at most $(2\eta mK+GJ)\varepsilon$, and \cref{A-thm:wait}(a) applies to $\lambda$ in place of $\lo$. A right answer cannot recover before its decisive token, since $p\le\varepsilon$. The last claim of (c) is the lower bound on $\langle\nabla\lambda,e_y-\pi\rangle$ with $\omega=w$.
\end{proof}

\noindent In (a) the wait follows from \cref{A-thm:wait}(a) where no push is negative, as with one logit per answer, and in the expected dynamics otherwise. \Cref{A-tab:rules} places the updates that we compare or cite. Its first two rows add nothing on a failed group and meet the bound $\E[J_v^+\mid\mathcal F_v]\le Kp_v$ of \cref{A-thm:wait}(a) directly, since only a group with a right attempt pushes, which has probability at most $Gp_v$. The next three replay on failed groups at a fading weight and follow from (a) and (b), and the last three from (c) and \cref{A-thm:wait}(b). An importance ratio $\pi_\theta(o)/\pi_0(o)$, capped or not, satisfies (a). The capped ratio and LUFFY weight token by token and satisfy (b), the first with $\min(\varepsilon/\pi_0,1)\le\varepsilon/\pi_0$, the second with $\gamma\varepsilon/(\varepsilon+\gamma)^2\le\varepsilon/\gamma$. LUFFY as run also gives each failed attempt an advantage of $-0.33$, which moves the decisive token at random and leaves the order of its wait at $1/\varepsilon_0$ or above.

\begin{table}[!ht]
\caption{\textbf{Fading and lasting pushes.} What each update adds for a problem whose attempts all fail, its weight as the student's probability $p$ of a right answer or $\varepsilon$ of a decisive token tends to 0, and the order of the expected number of visits until recovery. The last three rows need a verified solution. SuperRL takes it from the training file, which holds none for a wrongly demonstrated problem. $^\dagger$TAR weights a solution by how far the student has fallen below a reference model and by zero where it has not (\cref{eq:tar}), so the reference and the pool have to be the model of before imitation.}
\label{A-tab:rules}
\centering\small
\begin{tabular}{@{}llll@{}}
\toprule
Update & Signal on a failed group & Weight for small $p$ & Expected visits \\
\midrule
GRPO, more attempts per visit & none & zero & at least $1/p_0$ \\
Reweighted attempts \citep{tajwar2026maxrl} & none & zero & at least $1/p_0$ \\
Importance ratio & replayed solutions & a multiple of $p$ & at least $1/p_0$ \\
Capped ratio, per token & replayed solutions & a multiple of $\varepsilon$ at the token & at least $1/\varepsilon_0$ \\
LUFFY \citep{yan2025luffy} & replayed solutions & a multiple of $\varepsilon$ at the token & at least $1/\varepsilon_0$ \\
\addlinespace
ZBR, weight $w$ & replayed solutions & $w$ & at most $\log(1/p_0)$ \\
SuperRL \citep{liu2025superrl} & expert demonstrations & constant & at most $\log(1/p_0)$ \\
TAR$^\dagger$ \citep{li2026tar} & replayed solutions, at every visit & tends to its maximum & at most $\log(1/p_0)$ \\
\bottomrule
\end{tabular}
\end{table}

\begin{figure}[!ht]
  \centering
  \includegraphics[width=\textwidth]{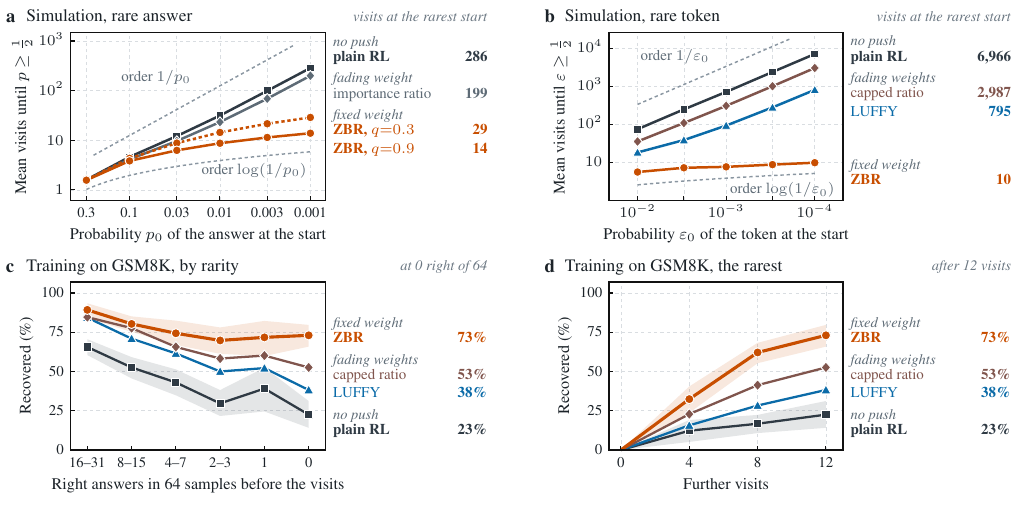}
  \caption{\textbf{With a fading weight the wait grows with the rarity of the answer, and with a fixed weight it stays short, in simulation and in training.} (a, b)~Mean visits until recovery in simulation, with the value at the rarest start beside each curve. Plain RL runs alone or with replays after each failed visit, (a)~one solution, at hand with probability $q$, at the level of the answer, and (b)~four at the level of one decisive token, LUFFY's at its shaped weight alone. Gray dashed lines show each order up to a constant. (c, d)~The same contrast in the GSM8K runs (\cref{tab:recover}). Share of the problems with a stored solution for which at least half of 16 fresh samples are right, (c)~after twelve further visits by the right answers before them, and (d)~by the number of visits for the 293 pairs without a right answer in 64 samples. Bands show 95\% intervals.}
  \label{fig:waits}
\end{figure}

\Cref{fig:waits} sets the waits of several updates side by side, in simulation and in training. At the level of the answer a group has eight attempts and the importance ratio weights a solution by $2p$ on average. At the level of the token a visit has four attempts and four replays, whose weight at the decisive token is the capped ratio, that of LUFFY or fixed. The step is $0.5$ per replay, and every point is the mean of 4,000 runs in (a) and 2,000 in (b), with a standard error of at most 1.2\% of its value.

\subsection{Assumptions and Their Tests}
\label{app:tests}
\Cref{A-tab:tests} lists what the theorems assume and what our runs show. We also checked the statements numerically. \Cref{A-thm:drift}(a) holds in 24{,}000 comparisons with random adaptive drifts, the closest of which reaches 91\% of the bound. \Cref{A-thm:wait}(a) holds in 62 simulated settings, with pushes in both directions and levels $p^\ast$ from $\frac1{64}$ to $0.8$. In a small softmax model with Adam, token-count normalization and a KL term, the two runs of \cref{A-thm:coupling} coincide bit for bit up to the first mixed group in all 50 pairs.

\begin{table}[!ht]
\caption{\textbf{What the theorems assume, and what supports it.}}
\label{A-tab:tests}
\centering\footnotesize
\begin{tabular}{@{}>{\raggedright\arraybackslash}p{0.27\linewidth}>{\raggedright\arraybackslash}p{0.15\linewidth}>{\raggedright\arraybackslash}p{0.50\linewidth}@{}}
\toprule
Assumption & Used in & Evidence \\
\midrule
Batches drawn without regard to rewards & \cref{thm:coupling} & Holds by construction. All runs of a pipeline use one fixed order of problems. \\
\addlinespace
Small net drift before the first reward & \cref{thm:coupling}(b), \cref{eq:law} & The gaps of \cref{tab:law} are those of a common drift of 0.06 to 0.17 nats at 7B, of at most 0.29 in code and of 0.21 to 0.54 for Llama. On GSM8K the drift grows with the visits to 0.90 over eight. \\
\addlinespace
Push of a fading weight at most proportional to $p$ & \cref{thm:wait}(a) & Holds by construction for GRPO and for weights at the level of the solution (\cref{A-thm:open}(a)). The capped ratio and LUFFY fall behind most on the problems without a right answer in 64 samples (\cref{fig:wait}c). \\
\addlinespace
Push of a fixed weight bounded below & \cref{thm:wait}(b) & At least half of 16 fresh samples after RL are right on 73\% of such GSM8K problems under ZBR and on 23\% under plain RL (\cref{tab:recover}). \\
\addlinespace
No visit pushes the log-odds down & \cref{thm:wait}(b) & The push of a mixed group has a non-negative mean in every parameterization and is positive with one logit per answer (\cref{A-lem:jump}). A replay pushes up by at least the bound of \cref{A-thm:open}(c). \\
\addlinespace
Separation, bounded gradient (\cref{A-as:sep,A-as:grad}) & \cref{A-thm:open} & Hold for a softmax over final answers and for the decisive-token model, with the constants given there. \\
\bottomrule
\end{tabular}
\end{table}
\FloatBarrier
\section{Experimental Details}
\label{app:recipes}

\begin{figure}[!ht]
  \centering
  \includegraphics[width=4.10in]{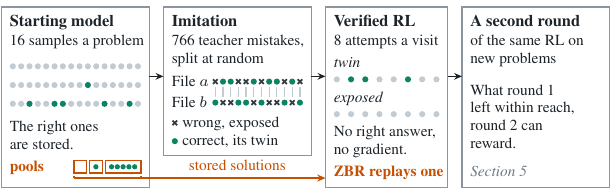}
  \caption{\textbf{The pipeline and where chance enters.} A column of the imitation box is a problem with a wrong teacher solution, which is kept in one file and corrected in the other. Lost problems have a stored solution, but none in 16 attempts after imitation.}
  \label{fig:map}
\end{figure}

\Cref{fig:map} shows the pipeline and \cref{tab:settings} the settings. A seeded shuffle splits the problems that the teacher labels wrongly into two halves. File $a$ carries the teacher's wrong solution on the first half and a correct one on the second, and file $b$ the reverse. Every other problem carries the same correct solution in both files. Where no sample of the teacher is correct, the correct solution is the reference. RL draws its problems and its rewards from the correct answers. All updates of a pipeline use the same data order, the same seeds and the same number of steps.

\begin{table}[!ht]
\caption{\textbf{Settings.} In all pipelines a step draws 64 problems with eight attempts each, the loss has no KL term, attempts during RL and pool samples use temperature 1, and evaluation uses 64 samples at temperature 0.8 and top-$p$ 0.95. The raw base (\cref{app:raw}) follows the first column with LoRA at rate $10^{-4}$.}
\label{tab:settings}
\centering\small
\begin{tabular}{@{}l>{\raggedright\arraybackslash}p{0.195\textwidth}>{\raggedright\arraybackslash}p{0.155\textwidth}>{\raggedright\arraybackslash}p{0.20\textwidth}>{\raggedright\arraybackslash}p{0.18\textwidth}@{}}
\toprule
 & 7B, MATH & Llama 8B, MATH & 1.5B, GSM8K & 1.5B, code \\
\midrule
Student & Qwen2.5-7B-Instruct & Llama-3.1-8B-Instruct & Qwen2.5-1.5B-Instruct & Qwen2.5-1.5B-Instruct \\
Teacher & Qwen2.5-32B-Instruct, majority of 8 & same labels & Qwen2.5-0.5B, majority of 8 & Qwen2.5-0.5B, majority of 8 \\
Training problems & 4,916 & 4,916 & 7,473 & 5,264 \\
\quad labeled wrongly & 766 & 766 & 2,124 & 1,206 \\
Imitation & all weights, 2 epochs, rate $10^{-5}$ & same & all weights, 2 epochs, rate $10^{-5}$ & all weights, 2 epochs, rate $10^{-5}$ \\
RL & all weights, rate $2\times10^{-6}$, 450 steps & same & LoRA, rate $10^{-4}$, 1,800 steps & LoRA, rate $10^{-4}$, 450 steps \\
Longest attempt & 1,024 tokens & 1,024 tokens & 512 tokens & 1,024 tokens \\
Students per update & files $a$ and $b$ & files $a$ and $b$ & files $a$ and $b$, 3 seeds & files $a$ and $b$, two pairs \\
Updates & plain RL in two seeds; PrefixRL, LUFFY, capped ratio, ZBR at two weights & plain RL, ZBR & plain RL, extra attempts, PrefixRL, LUFFY, capped ratio, ZBR & plain RL, LUFFY, ZBR; second pair all updates of \cref{tab:code,tab:more} \\
Without imitation & RL in two seeds, ZBR & none & none & RL and ZBR in four seeds \\
Second round & plain RL on file $a$, six visits & none & none & plain RL and ZBR, eight visits \\
\bottomrule
\end{tabular}
\end{table}

\textbf{Correct solutions.} For 299 of the 766 wrongly demonstrated MATH problems the correct solution is a sample of the teacher, and for the other 467 the reference. The effect of a wrong demonstration does not come from this difference. Where both solutions are the teacher's own, the twin leads the exposed 7B student after plain RL by 15.7 [10.4, 21.1] points within 64 attempts, and on the other problems by 13.7 [8.8, 18.6].

\textbf{Updates as run.} The pool of a problem holds the verified solutions among 16 samples of the starting model, drawn once before RL. All replays of \cref{tab:code} draw on this pool and take the solutions of a problem in turn. The gradient of a group is the mean over its eight attempts, each weighted by its standardized advantage. LUFFY, PrefixRL, the capped ratio and ZBR act on the same event, a failed group.
\begin{itemize}[leftmargin=*,itemsep=1.5pt,topsep=2pt]
\item \emph{ZBR} adds one solution to the failed group at weight $w$. At $w=1$ it counts as much as a whole group of attempts with advantage one.
\item The \emph{capped ratio} adds the solution at $w=1$ and multiplies the gradient of each token by $\min(\pi_\theta/\pi_0,1)$, with $\pi_0$ the starting model.
\item \emph{LUFFY} \citep{yan2025luffy} makes the solution the ninth member of the failed group. This gives it an advantage of 2.67 and each failed attempt one of $-0.33$. The gradient of each token of the solution is multiplied by $\gamma\pi_\theta/(\pi_\theta+\gamma)^2$ with $\gamma=0.1$.
\item \emph{PrefixRL} \citep{setlur2026prefixrl} acts at the next visit after a failed group. Four of the eight attempts then continue a solution from a random point between 40\% and 80\% of its length, and advantages are standardized within each half of the group.
\item The \emph{random trigger} takes at every step as many solutions as the finished ZBR run took at that step and replays them at the same weight, at random problems of the batch that have a stored solution. Of its 1{,}125 replays 4\% meet a failed group.
\item \emph{SELF} \citep{nguyen2026self} leaves out the problems that the greedy answer of the current policy solves, on average all but 11 of the 64 of a step, and adds a penalty $\beta\,\mathrm{KL}(\pi_b\,\|\,\pi_\theta)$ to the policy $\pi_b$ from which RL starts, with $\beta=10^{-4}$. It has no replay.
\item \emph{TAR} \citep{li2026tar} replays up to three stored solutions at every visit. With $\delta_t=\log\pi_0(o_t)-\log\pi_\theta(o_t)$ for the $T$ tokens of a solution $o$ and $\phi(x)=\max(1-e^{-x},0)$ it adds to the loss
\begin{equation}
\label{eq:tar}
\phi\Big(\frac1T\sum_{t}\delta_t\Big)\;\frac{\sum_{t}\phi(\delta_t)\,\big(-\log\pi_\theta(o_t)\big)}{\sum_{t}\phi(\delta_t)},
\end{equation}
averaged over the solutions of a problem and the problems of a step, with no gradient through $\phi$. The gate and the token weights rise as the solution is lost. We run it as published, with the pool of all other updates. Its published bank, drawn from the model from which RL starts, holds a right program for 71\% of the wrongly demonstrated functions, our pool for 81\%.
\end{itemize}
On GSM8K all updates branch from the plain RL runs at step 450. \Cref{app:more} describes four further updates and \cref{app:round2} the second round.

\textbf{Training.} Both stages use AdamW without weight decay and clip the norm of the gradient at one. Imitation runs with batches of 32 and a loss on the solution alone. In RL advantages are the rewards minus their mean, divided by the sample standard deviation plus $10^{-4}$, and the sum over a batch is divided by its number of tokens. The full-weight runs at 7B and 8B draw their attempts from the training model itself. The LoRA runs use rank 16 and $\alpha=32$ on all linear layers and draw their attempts with vLLM \citep{kwon2023vllm}. Truncated importance weights with a cap of 2 correct every token for the difference between the two engines, which is about 0.007 nats on average.

\textbf{Prompts and answers.} Every model uses its own chat template and one prompt, ``Solve the following math problem step by step. At the end, write the final answer on its own line as `The answer is N.' where N is a number.'' The final answer is the number on the last such line, or the last number if there is none, and answers are compared as numbers. In code the prompt holds the problem statement and the declaration of the function and asks for one Python block. Two programs give the same answer if they return the same values, or raise the same exceptions, on all probe calls of the problem. Every program runs in its own process under limits of time and memory.

\textbf{Right answers.} RL accepts an attempt if it ends within the token limit and its final answer equals the key. The forecast of \cref{eq:law} and the set of lost problems use this rule. The evaluation counts the final answer alone. \Cref{tab:ended} repeats the main results on MATH and GSM8K with the rule of RL. ZBR leads plain RL within 64 attempts on every set, and it again returns all lost problems. In code the two rules differ by less than 0.02 points.

\begin{table}[!ht]
\caption{\textbf{Under the stricter rule of RL ZBR leads on every set as well.} Problems solved within 1 and 64 attempts (\%) if an attempt must also end within the token limit, and ZBR minus plain RL within 64 attempts under both rules, in points with 95\% intervals. On the held-out tests the twins are the two students with plain RL themselves.}
\label{tab:ended}
\centering\footnotesize\setlength{\tabcolsep}{4pt}
\begin{tabular}{@{}lccccccccc@{}}
\toprule
 & \multicolumn{2}{c}{Before RL} & \multicolumn{2}{c}{Plain RL} & \multicolumn{2}{c}{ZBR} & Twin & \multicolumn{2}{c}{ZBR minus plain RL within 64} \\
\cmidrule(lr){2-3}\cmidrule(lr){4-5}\cmidrule(lr){6-7}\cmidrule(lr){8-8}\cmidrule(l){9-10}
Problems & 1 & 64 & 1 & 64 & 1 & 64 & 64 & rule of RL & final answer alone \\
\midrule
\multicolumn{10}{@{}l}{\emph{Qwen 7B, training problems}} \\
Reachable & 9.8 & 73.4 & 37.2 & 70.8 & 46.9 & 90.3 & 88.1 & +19.4 [14.4, 24.5] & +21.0 [16.0, 26.0] \\
Lost & 2.3 & 56.3 & 23.8 & 55.6 & 48.9 & 100.0 & 83.4 & +44.4 [36.4, 52.3] & +44.4 [36.4, 52.3] \\
Empty pool & 1.9 & 30.3 & 13.9 & 33.0 & 7.6 & 36.5 & 46.8 & +3.4 [$-$0.4, 7.5] & +4.7 [0.6, 8.8] \\
All wrongly demonstrated & 5.2 & 48.3 & 23.7 & 48.7 & 26.0 & 61.2 & 63.4 & +12.5 [9.4, 15.7] & +13.3 [10.2, 16.4] \\
\addlinespace
\multicolumn{10}{@{}l}{\emph{Qwen 7B, unseen problems}} \\
Rewrites & 10.2 & 44.2 & 15.5 & 39.8 & 15.4 & 47.5 & 45.2 & +7.8 [5.5, 10.2] & +8.8 [6.4, 11.2] \\
Held out & 65.7 & 93.8 & 70.2 & 90.8 & 71.4 & 93.8 & 90.8 & +2.9 [2.3, 3.6] & +3.2 [2.5, 3.8] \\
Rarely solved & 11.1 & 71.8 & 15.5 & 61.4 & 17.1 & 72.3 & 61.4 & +10.9 [8.4, 13.5] & +12.2 [9.6, 14.8] \\
\addlinespace
\multicolumn{10}{@{}l}{\emph{Llama 8B, first file}} \\
Reachable, training & 6.0 & 59.5 & 27.4 & 58.7 & 60.4 & 91.5 & 72.9 & +32.8 [26.7, 38.9] & +33.2 [27.1, 39.3] \\
Held out & 41.2 & 87.2 & 40.4 & 78.0 & 47.2 & 83.1 & 76.2 & +5.1 [3.8, 6.4] & +5.8 [4.4, 7.1] \\
Rarely solved & 9.6 & 70.9 & 9.8 & 54.2 & 14.0 & 63.5 & 48.9 & +9.2 [6.4, 12.1] & +10.5 [7.7, 13.3] \\
\addlinespace
\multicolumn{10}{@{}l}{\emph{Qwen 1.5B, GSM8K}} \\
Reachable, training & 22.5 & 90.6 & 70.2 & 93.1 & 82.6 & 98.4 & 97.5 & +5.3 [3.0, 8.0] & +5.5 [3.0, 8.3] \\
Held out & 56.5 & 95.2 & 76.6 & 94.2 & 78.3 & 96.2 & 94.2 & +2.0 [1.5, 2.6] & +2.0 [1.4, 2.5] \\
Rarely solved & 12.3 & 81.8 & 37.3 & 79.5 & 39.1 & 86.1 & 79.5 & +6.7 [4.8, 8.6] & +6.5 [4.6, 8.4] \\
\bottomrule
\end{tabular}
\end{table}

\textbf{Problem sets.} \Cref{tab:sets} defines the sets. A test problem leaves when at least 30\% of its 8-word strings occur in one training problem, which takes out 291 of 3,255 MATH problems, 2 of 1,319 GSM8K problems and 27 of 500 KodCode problems. Of the problems of Omni-MATH we keep those with an integer key that are neither repeated nor look-alikes. The samples that choose a set are not used again to evaluate the student before RL on it.

\textbf{Rewrites.} In math Llama-3.1-8B-Instruct and DeepSeek-R1-Distill-Llama-8B wrote versions with new numbers, each with a program for its answer. A version stays if the program runs and a second model solves the version independently to the same answer. For the first writer this is DeepSeek-R1-Distill-Llama-8B, and for the second the most common of four answers of OpenMath2-Llama3.1-8B \citep{toshniwal2025openmathinstruct2}. In code Llama-3.1-8B-Instruct changed one detail of what a function computes and wrote a reference program. A version stays if this program runs on all probe calls, returns something else than the original there, and agrees with the most common of four programs of DeepSeek-Coder-6.7B-Instruct \citep{guo2024deepseekcoder}. On GSM8K Qwen2.5-14B-Instruct wrote the versions of \cref{app:gsmnew} with a program and solved them once more without it.

\begin{table}[!ht]
\caption{\textbf{Problem sets.} Sizes count problems. The rarely solved sets count pairs of a problem and a student.}
\label{tab:sets}
\centering\small
\begin{tabular}{@{}l>{\raggedright\arraybackslash}p{0.47\textwidth}>{\raggedright\arraybackslash}p{0.29\textwidth}@{}}
\toprule
Set & Definition & Size \\
\midrule
Wrongly demonstrated & The teacher's majority answer is wrong. One student imitates its solution (\emph{exposed}), the other a correct one (\emph{twin}). & 766 MATH; 1{,}206 code \\
\quad Lost & The pool holds a verified solution, and after imitation the exposed student has none in 16 samples. & 151 at 7B; 249 Llama; 210 and 220 code \\
\quad Without a solution & The pool holds no verified solution. & 466 at 7B; 343 Llama \\
\quad Reachable & The starting model is right in one of 16 further samples. & 319 at 7B; 1{,}005 code \\
Rewrites & Checked versions of 371 of the MATH problems with new numbers and of the reachable functions with one detail changed. & 3{,}035 MATH; 1{,}761 code \\
Held-out tests & MATH, Omni-MATH, GSM8K and KodCode without look-alikes. & 2{,}964; 1{,}988; 1{,}317; 473 \\
\quad Rarely solved & Before RL the student of the other file is right in under one of five attempts. & 1{,}269 at 7B; 2{,}556 Llama; 2{,}006 GSM8K; 175 code \\
Second round & In code rewrites of all wrongly demonstrated functions, and LeetCode problems. & 1{,}944; 1{,}601 \\
 & At 7B rewrites of the problems that file $a$ shows wrongly, and half of Omni-MATH. & 1{,}413; 994 \\
\bottomrule
\end{tabular}
\end{table}

\textbf{Estimates.} From $n$ samples with $x$ right answers we estimate a problem's chance of failing $k$ times by $\binom{n-x}k/\binom nk$, which is unbiased for every $k\le n$ \citep{chen2021evaluating}, and Pass@$k$ is one minus this estimate, averaged over problems. The held-out math tests are drawn in two steps, 16 samples for every problem and 48 more for those without a right one among them. For $k>16$ the second factor of $(1-p)^{16}(1-p)^{k-16}$ is then estimated in the same way from the 48, which keeps the estimate unbiased. Intervals are 95\% percentile bootstrap intervals with 10,000 draws that resample problems, together with all students of a problem and all rewrites of an original. The bars of \cref{fig:attempts}b and the bands of \cref{fig:wait}c are Wilson intervals. Differences are taken before rounding.

\textbf{Compute.} At 7B, 450 steps of RL take about 16 hours on two NVIDIA RTX PRO 6000 GPUs, and for Llama about 24 hours. The 450 steps on code take 2 to 4 hours on one. The 16 samples of the starting model are drawn once, before training, for all runs that use them. On one NVIDIA A100 this took 18 minutes for the 5,264 functions, and 13 more for their tests, and just under two hours for the 4,916 problems at 7B. ZBR replays on average 1.25 solutions per step in code, 1.8 at 7B and 5.3 for Llama, beside the 512 attempts of the step. On one card its 450 steps take 1.22 times the time of plain RL in code and 1.09 times from the raw base.
\FloatBarrier
\section{Wrongly Demonstrated Problems at 7B and 8B}
\label{app:7b}

\subsection{One Problem under Every Update}
\label{app:case}
\Cref{fig:main}a follows one training problem of the 7B runs. In full it reads, \emph{``Let $a^2=\frac{16}{44}$ and $b^2=\frac{(2+\sqrt{5})^2}{11}$, where $a$ is a negative real number and $b$ is a positive real number. If $(a+b)^3$ can be expressed in the simplified form $\frac{x\sqrt{y}}{z}$ where $x$, $y$, and $z$ are positive integers, what is the value of the sum $x+y+z$?''} Both demonstrations of the teacher reach $(a+b)^3=\frac{55\sqrt{55}}{1331}$. The correct one reduces the fraction to $\frac{5\sqrt{55}}{121}$ and ends in $5+55+121=181$. The wrong one stops at the unreduced fraction and ends in $55+55+1331=1441$.

\Cref{tab:case} shows this problem and a second one, in which the equation $\sin^2 x + \sin^2 2x + \sin^2 3x + \sin^2 4x = 2$ has to be brought into the form $\cos ax \cos bx \cos cx = 0$. The two differ in how rare the right answer is when RL starts. On the first the exposed student gives it in none of 64 samples, and only a replay at full weight brings it back. On the second it gives it in 2 of 64, and there the replays of LUFFY and of ZBR at a quarter of its weight suffice as well, as \cref{thm:wait} says. We chose the first problem among the 151 lost ones because it separates the updates. On 53 of them plain RL and LUFFY both end with at most 3 right answers in 64 samples, and on 17 of these ZBR ends with at least 32. Over all 151 the student with ZBR has more right answers than the one with LUFFY on 102 and fewer on 44.

\begin{table}[!ht]
\caption{\textbf{The rarer the answer before RL, the fewer updates bring it back.} Rewarded attempts among the eight of each visit, and right answers among 64 samples after RL. Left, the problem of \cref{fig:main}a. Before RL its exposed student is right in 0 of 64 samples and the starting model in 19 of 64. Right, a second problem, with 2 and 25.}
\label{tab:case}
\centering\footnotesize\setlength{\tabcolsep}{4.5pt}
\begin{tabular}{@{}lcccccccccccccc@{}}
\toprule
 & \multicolumn{6}{c}{Problem of \cref{fig:main}a} & & \multicolumn{7}{c}{Second problem} \\
\cmidrule(lr){2-7}\cmidrule(l){9-15}
 & \multicolumn{5}{c}{Rewarded at visit} & Right & & \multicolumn{6}{c}{Rewarded at visit} & Right \\
Student & 1 & 2 & 3 & 4 & 5 & of 64 & & 1 & 2 & 3 & 4 & 5 & 6 & of 64 \\
\midrule
Plain RL & 0 & 0 & 0 & 0 & 0 & 0 & & 0 & 0 & 0 & 0 & 0 & 0 & 0 \\
Twin, plain RL & 7 & 6 & 7 & 8 & 8 & 62 & & 4 & 3 & 7 & 8 & 8 & 8 & 62 \\
PrefixRL & 0 & 0 & 0 & 0 & 0 & 0 & & 0 & 2 & 1 & 0 & 5 & 7 & 41 \\
LUFFY & 0 & 0 & 0 & 0 & 0 & 0 & & 0 & 0 & 0 & 0 & 3 & 5 & 64 \\
Capped ratio & 0 & 0 & 0 & 0 & 0 & 0 & & 0 & 0 & 0 & 0 & 0 & 0 & 0 \\
ZBR, $w=1/4$ & 0 & 0 & 0 & 0 & 0 & 1 & & 0 & 1 & 0 & 2 & 4 & 7 & 63 \\
\textbf{ZBR} & 0 & 0 & 0 & 3 & 2 & 54 & & 0 & 1 & 0 & 3 & 4 & 7 & 63 \\
\bottomrule
\end{tabular}
\end{table}

\subsection{Twins in Every Setting}
\label{app:seed2}
\Cref{tab:twins} repeats the comparison of \cref{sec:ends} with a second seed, which redraws every training step, and in every other setting. A wrong instead of a right demonstration costs 8 to 16 points of reach on MATH and in code. On GSM8K, where the starting model solves nearly every problem within 64 attempts, it costs 4.4.

\begin{table}[!ht]
\caption{\textbf{The twin ends with more reach in every setting.} Problems solved within 1 and 64 attempts (\%) by the student shown a wrong solution, before and after plain RL, and by its twin after plain RL. Differences in points with 95\% intervals.}
\label{tab:twins}
\centering\footnotesize\setlength{\tabcolsep}{4pt}
\begin{tabular}{@{}lrcccccccc@{}}
\toprule
 & & \multicolumn{2}{c}{Before RL} & \multicolumn{2}{c}{Plain RL} & \multicolumn{2}{c}{Twin, plain RL} & \multicolumn{2}{c@{}}{Twin $-$ plain RL} \\
\cmidrule(lr){3-4}\cmidrule(lr){5-6}\cmidrule(lr){7-8}\cmidrule(l){9-10}
Setting & Problems & 1 & 64 & 1 & 64 & 1 & 64 & 1 & 64 \\
\midrule
7B, MATH & 766 & 5.5 & 50.3 & 23.9 & 49.1 & 36.1 & 63.6 & +12.2\,[9.6, 14.9] & +14.5\,[10.8, 18.0] \\
7B, MATH, second seed & 766 & 5.7 & 53.0 & 25.9 & 52.0 & 36.7 & 63.7 & +10.9\,[8.1, 13.6] & +11.7\,[8.5, 15.0] \\
Llama 8B, MATH & 766 & 4.3 & 46.7 & 24.0 & 45.8 & 36.2 & 61.5 & +12.3\,[9.1, 15.4] & +15.7\,[11.7, 19.5] \\
1.5B, code & 1{,}206 & 25.9 & 79.9 & 66.4 & 75.9 & 82.6 & 89.5 & +16.1\,[13.8, 18.4] & +13.6\,[11.4, 15.8] \\
1.5B, code, second pair & 1{,}206 & 26.0 & 80.7 & 69.1 & 77.7 & 81.7 & 89.5 & +12.6\,[10.3, 15.0] & +11.8\,[9.5, 14.1] \\
Base 1.5B, MATH & 766 & 3.7 & 42.3 & 7.7 & 37.6 & 10.2 & 45.6 & +2.5\,[1.4, 3.7] & +8.0\,[4.7, 11.2] \\
1.5B, GSM8K, reachable & 564 & 22.9 & 90.8 & 70.4 & 93.1 & 78.3 & 97.5 & +7.9\,[2.1, 13.4] & +4.4\,[1.4, 7.7] \\
\addlinespace[3pt]
7B, MATH, rewrites & 3{,}035 & 10.5 & 46.5 & 15.6 & 40.7 & 17.0 & 45.8 & +1.4\,[$-$0.6, 3.4] & +5.1\,[2.3, 7.9] \\
1.5B, code, rewrites & 1{,}761 & 34.6 & 88.2 & 54.9 & 75.9 & 59.6 & 80.8 & +4.6\,[2.2, 7.1] & +4.9\,[2.5, 7.5] \\
1.5B, code, second pair, rewrites & 1{,}761 & 34.5 & 88.7 & 56.3 & 77.5 & 61.0 & 83.6 & +4.8\,[2.4, 7.2] & +6.1\,[3.5, 8.8] \\
\bottomrule
\end{tabular}
\end{table}

\subsection{Updates at 7B}
\label{app:updates7}
\Cref{tab:one} compares the updates of \cref{sec:updates} on the 7B students. All replays share one pool and one trigger. A benchmark sees little of the difference, since the six updates span at most 1.8 points at one attempt on every unseen set and up to 12.2 within 64. Each training file teaches the mistakes on its own half of the problems, so the two files are independent repetitions of every comparison, and \cref{tab:files} shows the same leads in both.

\begin{table}[!ht]
\caption{\textbf{At 7B only fixed weights return over 90\% of the lost problems, and only full weight ends within a point of its start or above it on every unseen set.} Above, problems solved within 1 and 64 attempts (\%). Kept is the gradient norm of a replayed solution at the first step of RL, in percent of that under ZBR. Below, differences within 64 attempts in points with 95\% intervals. Rare part: held-out MATH problems that the student of the other file solves in under one of five attempts before RL. Omni-MATH: file $a$.}
\label{tab:one}
\centering\footnotesize\setlength{\tabcolsep}{0pt}
\begin{tabular*}{\textwidth}{@{\extracolsep{\fill}}lrcccccccccccc@{}}
\toprule
 & & \multicolumn{2}{c}{Lost (151)} & \multicolumn{2}{c}{All (766)} & \multicolumn{2}{c}{Rewrites} & \multicolumn{2}{c}{MATH test} & \multicolumn{2}{c}{\quad rare part} & \multicolumn{2}{c}{Omni-MATH} \\
\cmidrule(l){3-4}\cmidrule(l){5-6}\cmidrule(l){7-8}\cmidrule(l){9-10}\cmidrule(l){11-12}\cmidrule(l){13-14}
Update & Kept & 1 & 64 & 1 & 64 & 1 & 64 & 1 & 64 & 1 & 64 & 1 & 64 \\
\midrule
Before RL & -- & 2.5 & 57.6 & 5.5 & 50.3 & 10.5 & 46.5 & 66.0 & 94.2 & 11.4 & 73.7 & 24.4 & 57.5 \\
Twin, plain RL & 0 & 48.1 & 83.4 & 36.1 & 63.6 & 17.0 & 45.8 & \multicolumn{6}{c}{no demonstration, so no twin} \\
\midrule
Plain RL & 0 & 23.9 & 55.6 & 23.9 & 49.1 & 15.6 & 40.7 & 70.2 & 91.0 & 15.6 & 61.9 & 26.9 & 50.0 \\
PrefixRL & 0 & 20.9 & 56.3 & 23.1 & 48.8 & 15.1 & 39.9 & 70.3 & 91.7 & 16.2 & 64.4 & 27.2 & 51.8 \\
LUFFY & 6 & 30.5 & 74.2 & 26.0 & 55.0 & 16.9 & 44.4 & 71.4 & 92.7 & 17.2 & 67.8 & 27.8 & 54.0 \\
Capped ratio & 48 & 35.6 & 82.8 & 25.4 & 56.3 & 15.3 & 44.6 & 70.2 & 92.4 & 17.0 & 67.1 & 26.8 & 53.4 \\
ZBR, $w=1/4$ & 25 & 40.9 & 94.0 & 27.0 & 60.2 & 15.9 & 47.1 & 71.7 & 94.1 & 17.3 & 73.5 & 27.7 & 54.5 \\
\textbf{ZBR} & 100 & 49.2 & 100.0 & 26.4 & 62.4 & 15.7 & 49.5 & 71.6 & 94.2 & 17.4 & 74.1 & 28.2 & 56.6 \\
\bottomrule
\end{tabular*}

\vspace{5pt}
\begin{tabular*}{\textwidth}{@{\extracolsep{\fill}}lcccccc@{}}
\toprule
Within 64, minus plain RL & Lost & All (766) & Rewrites & MATH test & Rare part & Omni \\
\midrule
PrefixRL & +0.7\,[$-$7.9, 9.3] & $-$0.3\,[$-$3.1, 2.6] & $-$0.8\,[$-$2.6, 1.1] & +0.7\,[0.1, 1.3] & +2.5\,[0.0, 5.0] & +1.8\,[0.4, 3.2] \\
LUFFY & +18.5\,[10.6, 27.2] & +5.9\,[2.9, 8.9] & +3.7\,[1.6, 5.9] & +1.7\,[1.0, 2.3] & +6.0\,[3.5, 8.5] & +4.0\,[2.6, 5.5] \\
Capped ratio & +27.2\,[19.2, 35.8] & +7.2\,[4.0, 10.3] & +3.9\,[1.3, 6.6] & +1.4\,[0.7, 2.0] & +5.3\,[2.7, 7.9] & +3.4\,[2.0, 4.9] \\
ZBR, $w=1/4$ & +38.4\,[30.5, 46.4] & +11.1\,[8.0, 14.2] & +6.4\,[4.3, 8.7] & +3.1\,[2.5, 3.7] & +11.7\,[9.1, 14.3] & +4.5\,[3.1, 5.9] \\
\textbf{ZBR} & +44.4\,[36.4, 52.3] & +13.3\,[10.2, 16.4] & +8.8\,[6.4, 11.2] & +3.2\,[2.5, 3.8] & +12.2\,[9.6, 14.8] & +6.6\,[5.1, 8.0] \\
\bottomrule
\end{tabular*}
\end{table}

\begin{table}[!ht]
\caption{\textbf{In each training file alone ZBR leads plain RL and every fading weight on every set.} Problems solved within 64 attempts at 7B (\%), and ZBR minus plain RL in points with 95\% intervals.}
\label{tab:files}
\centering\footnotesize\setlength{\tabcolsep}{4pt}
\begin{tabular}{@{}lcrcccccccc@{}}
\toprule
 & File & Size & Before RL & Plain RL & PrefixRL & LUFFY & Capped & ZBR, $w=1/4$ & ZBR & ZBR $-$ plain RL \\
\midrule
Lost & $a$ & 77 & 51.9 & 58.4 & 61.0 & 70.1 & 81.8 & 94.8 & 100.0 & +41.6 [31.2, 51.9] \\
 & $b$ & 74 & 63.5 & 52.7 & 51.4 & 78.4 & 83.8 & 93.2 & 100.0 & +47.3 [35.1, 58.1] \\
Reachable & $a$ & 153 & 73.9 & 72.5 & 75.8 & 80.4 & 83.0 & 88.9 & 90.8 & +18.3 [11.8, 24.8] \\
 & $b$ & 166 & 76.5 & 69.9 & 70.5 & 81.9 & 82.5 & 88.0 & 93.4 & +23.5 [16.3, 30.7] \\
Held-out MATH & $a$ & 2{,}964 & 94.6 & 91.3 & 91.9 & 92.4 & 92.4 & 94.1 & 94.1 & +2.8 [2.0, 3.6] \\
 & $b$ & 2{,}964 & 93.9 & 90.7 & 91.6 & 92.9 & 92.3 & 94.2 & 94.3 & +3.5 [2.7, 4.4] \\
\quad rarely solved & $a$ & 632 & 75.0 & 63.6 & 64.9 & 67.6 & 67.4 & 73.4 & 73.4 & +9.8 [6.5, 13.1] \\
 & $b$ & 637 & 72.4 & 60.1 & 63.9 & 68.1 & 66.9 & 73.6 & 74.7 & +14.6 [11.0, 18.2] \\
\bottomrule
\end{tabular}
\end{table}

\textbf{Weight that a replay keeps.} At the first step of RL every update has the same student, the same batch and the same failed groups, and it replays the same solutions. The gradient that these solutions contribute is 48\% of ZBR's under the per-token cap $\min(\pi_\theta/\pi_0,1)$, 6\% under LUFFY and 25\% for ZBR at a quarter of its weight. Over the whole runs, too, a replay under the capped ratio carries 2.2 times the gradient norm of a replay at a quarter of ZBR's weight, and it returns fewer of the lost problems. What decides is whether the weight stays, not how large it is at the start.

\begin{figure}[!ht]
  \centering
  \includegraphics[width=3.25in]{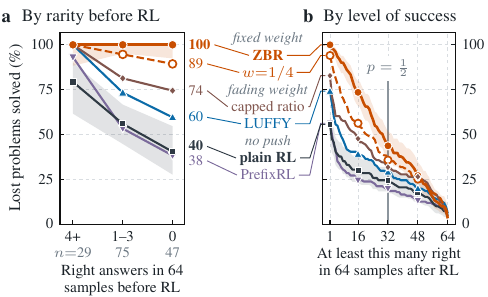}
  \caption{\textbf{Fixed weights return more lost problems than weights that fade, at every level of success up to 49 of 64.} Share of the 151 lost 7B problems (a)~solved within 64 attempts after RL, by right answers at temperature 1 before RL, and (b)~solved in at least so many of 64 samples. The gray line is $p=1/2$, recovery in \cref{thm:wait}. Bands: 95\% intervals of plain RL and ZBR.}
  \label{fig:recover}
\end{figure}

\Cref{fig:recover} moves the level at which a problem counts as returned. At the level of \cref{thm:wait}, a right answer in half of all attempts, the contrast is sharpest where the answer was rarest. Of the 47 lost problems without a right answer in 64 samples before RL the fading weights return hardly more than plain RL, 13\% under LUFFY and 15\% under the capped ratio against 13\%. ZBR returns 30\% at a quarter of its weight and 45\% at full weight.

\subsection{Problems with and without a Stored Solution}
\label{app:empty}
\begin{figure}[!ht]
  \centering
  \includegraphics[width=0.95\textwidth]{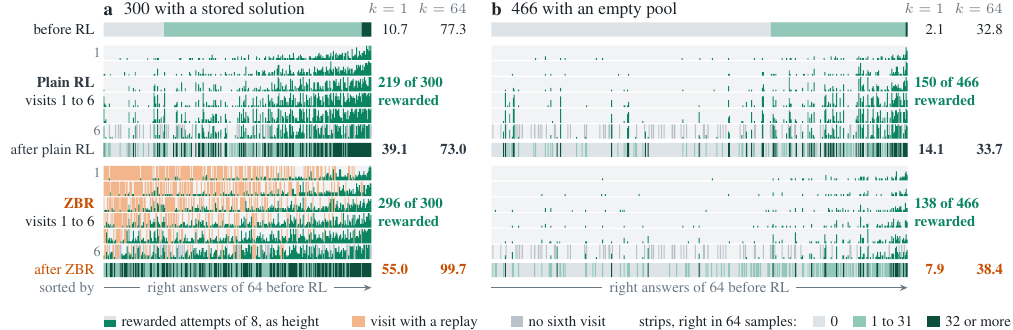}
  \caption{\textbf{With a stored solution ZBR brings 296 of 300 problems a reward, against 219 under plain RL.} Columns are the 766 wrongly demonstrated problems at 7B, 123 of them with five visits. Strips show 64 samples, with Pass@$k$ (\%) beside them.}
  \label{fig:attemptsall}
\end{figure}

The pool holds a verified solution for 300 of the 766 wrongly demonstrated problems. \Cref{fig:attemptsall} shows every attempt of RL on both groups, \cref{tab:subsets} the levels of all updates, and \cref{tab:replays} what a replay does for the next visit. Under plain RL all attempts fail on 69.3\% of the visits to the 766 problems and all succeed on 3.7\%, so 73\% of the visits carry no gradient. Where a solution is stored, a visit without a right answer is followed by a reward at the next visit in 51.6\% of the cases under ZBR and in 20.7\% under plain RL. ZBR replays 605 solutions at 243 of the 300 problems, two per problem on average, and needs fewer of them at every further visit.

Where no solution is stored, ZBR has nothing to replay. There plain RL answers more problems at one attempt and ZBR solves more within 64. The updates thus trade first attempts between the two groups, and ZBR gains reach on both. For Llama it leads on the 343 problems without a stored solution at both ends (\cref{tab:llama}). A deeper pool leaves fewer problems without a solution, and on GSM8K it returns still more (\cref{tab:gsm}).

\begin{table}[!ht]
\caption{\textbf{ZBR gains reach on problems with and without a stored solution.} Wrongly demonstrated problems solved at 7B within 1 and 64 attempts (\%), and differences to plain RL in points with 95\% intervals. Reachable: the starting model is right in at least one of 16 further samples.}
\label{tab:subsets}
\centering\footnotesize\setlength{\tabcolsep}{0pt}
\begin{tabular*}{\textwidth}{@{\extracolsep{\fill}}lcccccc@{}}
\toprule
 & \multicolumn{2}{c}{Reachable (319)} & \multicolumn{2}{c}{With a stored solution (300)} & \multicolumn{2}{c}{Without one (466)} \\
\cmidrule(lr){2-3}\cmidrule(lr){4-5}\cmidrule(l){6-7}
Update & 1 & 64 & 1 & 64 & 1 & 64 \\
\midrule
Before RL & 10.3 & 75.2 & 10.7 & 77.3 & 2.1 & 32.8 \\
Twin, plain RL & 56.3 & 88.1 & 58.3 & 89.3 & 21.8 & 47.0 \\
\midrule
Plain RL & 37.5 & 71.2 & 39.1 & 73.0 & 14.1 & 33.7 \\
PrefixRL & 38.7 & 73.0 & 38.5 & 74.0 & 13.2 & 32.6 \\
LUFFY & 43.7 & 81.2 & 46.0 & 84.3 & 13.2 & 36.1 \\
Capped ratio & 45.0 & 82.8 & 47.8 & 89.0 & 10.9 & 35.2 \\
ZBR, $w=1/4$ & 46.3 & 88.4 & 51.0 & 96.0 & 11.5 & 37.1 \\
\textbf{ZBR} & 47.4 & 92.2 & 55.0 & 99.7 & 7.9 & 38.4 \\
\midrule
\emph{Minus plain RL} \\
Twin, plain RL & +18.8\,[14.4, 23.3] & +16.9\,[11.9, 22.3] & +19.2\,[14.6, 23.7] & +16.3\,[11.0, 21.7] & +7.8\,[4.7, 10.9] & +13.3\,[8.4, 18.2] \\
PrefixRL & +1.2\,[$-$1.9, 4.2] & +1.9\,[$-$2.5, 6.6] & $-$0.6\,[$-$3.9, 2.8] & +1.0\,[$-$4.0, 6.0] & $-$0.8\,[$-$2.6, 1.0] & $-$1.1\,[$-$4.5, 2.4] \\
LUFFY & +6.3\,[3.1, 9.5] & +10.0\,[5.3, 14.7] & +6.9\,[3.2, 10.5] & +11.3\,[6.3, 16.3] & $-$0.9\,[$-$2.7, 1.0] & +2.4\,[$-$1.7, 6.4] \\
Capped ratio & +7.6\,[3.9, 11.4] & +11.6\,[6.9, 16.6] & +8.7\,[4.8, 12.6] & +16.0\,[11.0, 21.0] & $-$3.1\,[$-$5.4, $-$0.9] & +1.5\,[$-$2.4, 5.4] \\
ZBR, $w=1/4$ & +8.8\,[5.4, 12.2] & +17.2\,[12.5, 21.9] & +11.9\,[8.2, 15.7] & +23.0\,[18.0, 28.0] & $-$2.6\,[$-$4.6, $-$0.5] & +3.4\,[$-$0.4, 7.3] \\
\textbf{ZBR} & +9.9\,[6.0, 13.8] & +21.0\,[16.0, 26.0] & +15.9\,[11.8, 20.1] & +26.7\,[21.7, 31.7] & $-$6.1\,[$-$8.1, $-$4.2] & +4.7\,[0.6, 8.8] \\
\bottomrule
\end{tabular*}
\end{table}

\begin{table}[!ht]
\caption{\textbf{A replay makes a reward at the next visit two and a half times as likely.} Share of the visits to a problem whose eight attempts all fail (\%), by visit, and share of these visits after which the next visit brings a reward (\%). Wrongly demonstrated 7B problems.}
\label{tab:replays}
\centering\footnotesize\setlength{\tabcolsep}{5pt}
\begin{tabular}{@{}lccccccc@{}}
\toprule
 & \multicolumn{6}{c}{All attempts fail at visit} & Reward at \\
 \cmidrule(lr){2-7}
Update & 1 & 2 & 3 & 4 & 5 & 6 & the next visit \\
\midrule
\multicolumn{8}{@{}l}{\textit{300 problems with a stored solution}} \\
Plain RL & 57.3 & 51.3 & 52.0 & 44.0 & 45.0 & 41.4 & 20.7 \\
\textbf{ZBR} & 59.0 & 48.0 & 38.0 & 28.0 & 16.0 & 15.1 & 51.6 \\
\addlinespace[2pt]
\multicolumn{8}{@{}l}{\textit{466 problems without one}} \\
Plain RL & 88.0 & 86.5 & 83.3 & 80.3 & 80.5 & 75.5 & 7.3 \\
\textbf{ZBR} & 90.3 & 91.0 & 87.8 & 86.5 & 84.8 & 82.7 & 6.7 \\
\bottomrule
\end{tabular}
\end{table}

\subsection{Problems That RL Never Rewards}
\label{app:lock}
\Cref{sec:zero} separates the wrongly demonstrated problems by whether plain RL ever rewards them. \Cref{tab:lock} follows both groups. Without a reward the most common wrong answer gains and reach falls by more than half, and with a reward the reverse happens. ZBR keeps the reach of the first group and adds to it. Which problems bring a reward differs between runs, and a problem that drifts down in a run is also rewarded less often in it. Split by the rewards of the second seed instead, the students of the first change by $-$4.1 points [$-$8.7, 0.5] under plain RL on the 391 problems without a reward and by +1.9 [$-$2.9, 6.7] on the others. The most common wrong answer gains 9.0 points [6.3, 11.5] on the first and loses 6.8 [3.6, 10.2] on the others, and ZBR leads plain RL by 12.3 [7.4, 17.1] and 14.4 [10.1, 18.7]. The held-out MATH test shows the same concentration. Of its pairs of a problem and a student 265 are solved within 64 attempts before RL and no longer after plain RL. On these the most common wrong answer goes from 36.8\% of the samples before RL to 63.8\% under plain RL and to 47.5\% under ZBR, which still solves 73.2\% of them.

\begin{table}[!ht]
\caption{\textbf{Without a reward the most common wrong answer spreads and reach falls.} Wrongly demonstrated problems at 7B, by whether plain RL rewards an attempt at them in 450 steps. Shares in percent, changes in points with 95\% intervals.}
\label{tab:lock}
\centering\footnotesize\setlength{\tabcolsep}{3.2pt}
\begin{tabular}{@{}lrccccccc@{}}
\toprule
 & & \multicolumn{3}{c}{Most common wrong answer, share of samples} & \multicolumn{4}{c@{}}{Solved within 64 attempts} \\
\cmidrule(lr){3-5}\cmidrule(l){6-9}
Plain RL & Problems & Before & After & Change & Before & Plain RL & Change & ZBR \\
\midrule
never rewards the problem & 397 & 40.5 & 53.2 & +12.7\,[10.4, 15.0] & 23.4 & 10.3 & $-$13.1\,[$-$17.6, $-$8.6] & 35.5 \\
rewards it at least once & 369 & 39.7 & 28.5 & $-$11.1\,[$-$14.5, $-$7.8] & 79.1 & 90.8 & $+$11.7\,[7.0, 16.0] & 91.3 \\
\bottomrule
\end{tabular}
\end{table}

\subsection{Llama-3.1-8B}
\label{app:llama}
Llama imitates both training files, and both students run RL with the recipe of the 7B runs and without any change. Imitation costs Llama more right answers than it costs Qwen. Of the wrongly demonstrated problems with a solution in Llama's own pool its students lose 249 of 423, compared with 151 of 300 for Qwen. ZBR returns 246 of these 249, and it leads plain RL at both ends of the curve on every set of \cref{tab:llama}.

\begin{table}[!ht]
\caption{\textbf{For Llama ZBR leads plain RL at both ends of the curve on every set.} Problems solved within 1 and 64 attempts (\%), and ZBR minus plain RL in points with 95\% intervals. Empty pool: no stored solution. $^\dagger$Within 48 attempts, because the other 16 samples chose the lost problems.}
\label{tab:llama}
\centering\footnotesize\setlength{\tabcolsep}{4.5pt}
\begin{tabular}{@{}lrcccccccc@{}}
\toprule
 & & \multicolumn{2}{c}{Before RL} & \multicolumn{2}{c}{Plain RL} & \multicolumn{2}{c}{ZBR} & \multicolumn{2}{c@{}}{ZBR $-$ plain RL} \\
\cmidrule(lr){3-4}\cmidrule(lr){5-6}\cmidrule(lr){7-8}\cmidrule(l){9-10}
 & Size & 1 & 64 & 1 & 64 & 1 & 64 & 1 & 64 \\
\midrule
All wrongly demonstrated & 766 & 4.3 & 46.7 & 24.0 & 45.8 & 42.7 & 74.0 & +18.7\,[15.9, 21.5] & +28.2\,[24.4, 32.0] \\
\quad first file & 383 & 4.5 & 46.5 & 20.9 & 47.8 & 45.8 & 74.9 & +25.0\,[21.3, 28.8] & +27.2\,[21.9, 32.4] \\
\quad second file & 383 & 4.1 & 47.0 & 27.1 & 43.9 & 39.5 & 73.1 & +12.5\,[8.3, 16.6] & +29.2\,[24.0, 34.7] \\
Lost & 249 & 1.7 & 39.0$^\dagger$ & 24.2 & 45.0 & 61.0 & 98.8 & +36.8\,[31.6, 42.2] & +53.8\,[47.8, 60.2] \\
\quad first file & 125 & 1.5 & 36.8$^\dagger$ & 19.8 & 45.6 & 65.1 & 99.2 & +45.4\,[38.5, 52.2] & +53.6\,[44.8, 62.4] \\
\quad second file & 124 & 1.9 & 41.1$^\dagger$ & 28.7 & 44.4 & 56.9 & 98.4 & +28.2\,[20.0, 36.2] & +54.0\,[45.2, 62.9] \\
Reachable & 500 & 6.2 & 62.4 & 30.0 & 55.6 & 55.4 & 90.4 & +25.4\,[21.7, 29.1] & +34.8\,[30.2, 39.4] \\
Empty pool & 343 & 1.1 & 25.4 & 14.1 & 31.2 & 17.1 & 43.1 & +3.0\,[$-$0.5, 6.5] & +12.0\,[6.7, 17.5] \\
\addlinespace[2pt]
Held-out MATH & 2{,}964 & 41.4 & 88.4 & 43.3 & 77.4 & 47.7 & 85.2 & +4.5\,[3.8, 5.1] & +7.8\,[6.8, 8.8] \\
\quad first file & 2{,}964 & 41.5 & 88.2 & 40.4 & 78.4 & 47.3 & 84.1 & +6.8\,[5.9, 7.8] & +5.8\,[4.4, 7.1] \\
\quad second file & 2{,}964 & 41.2 & 88.6 & 46.1 & 76.4 & 48.2 & 86.2 & +2.1\,[1.2, 3.0] & +9.9\,[8.5, 11.2] \\
\quad rarely solved, both files & 2{,}556 & 9.9 & 73.5 & 11.3 & 52.4 & 14.2 & 67.4 & +2.8\,[2.0, 3.7] & +15.0\,[13.0, 17.1] \\
\bottomrule
\end{tabular}
\end{table}

\subsection{Training Files without the Mistakes}
\label{app:filter}
A verifier could also be applied before imitation. We removed the 383 wrong demonstrations from file $a$, distilled a 7B student on the rest and trained it with the same RL. \Cref{tab:filter} compares the students on the 383 problems. Filtering removes the copied mistake but does not supply a right answer. The filtered student ends 10.8 points below the twin at one attempt, and its greedy answer is right 13.1 points [8.1, 18.3] less often. The students without a right demonstration lie within three points of each other at one attempt, and within 16 ZBR, which needs no filter, solves the most of them.

\begin{table}[!ht]
\caption{\textbf{Filtering does not replace a right demonstration.} The 383 wrongly demonstrated problems of file $a$ after RL at 7B, right in the greedy answer, on average over 16 samples, and at least once in 16 samples (\%).}
\label{tab:filter}
\centering\footnotesize
\begin{tabular}{@{}lccc@{}}
\toprule
Student & Greedy & One sample & Within 16 \\
\midrule
Plain RL & 24.8 & 25.2 & 43.3 \\
Plain RL, file without the mistakes & 28.7 & 27.8 & 47.5 \\
RL without imitation & 27.9 & 26.5 & 50.1 \\
\textbf{ZBR} & 27.2 & 24.8 & 51.2 \\
Twin, plain RL & 41.8 & 38.7 & 58.5 \\
\bottomrule
\end{tabular}
\end{table}
\FloatBarrier
\section{Reach across All Sets}
\label{app:unseen}

\subsection{Intervals of Tables 1 and 2}
\label{app:intervals}
\Cref{tab:intervals} gives the differences behind the two main tables with their intervals.

\begin{table}[!ht]
\caption{\textbf{The differences behind \cref{tab:ends,tab:code}.} Points within 1 and 64 attempts with 95\% intervals over problems. (a)~ZBR and plain RL in every setting. The last two columns compare the student with ZBR with its twin under plain RL on training problems and with the starting model on unseen ones. (b)~ZBR minus every other update on the second pair of code students. $^\dagger$Within 48 attempts.}
\label{tab:intervals}
\centering\fontsize{7.5}{9.2}\selectfont\setlength{\tabcolsep}{1.5pt}
\begin{tabular}{@{}lcccccc@{}}
\toprule
\textbf{(a)}~\cref{tab:ends} & \multicolumn{2}{c}{Plain RL $-$ before RL} & \multicolumn{2}{c}{ZBR $-$ plain RL} & \multicolumn{2}{c@{}}{ZBR $-$ reference} \\
\cmidrule(lr){2-3}\cmidrule(lr){4-5}\cmidrule(l){6-7}
Setting & 1 & 64 & 1 & 64 & 1 & 64 \\
\midrule
\multicolumn{7}{@{}l}{\emph{Wrongly demonstrated training problems}; reference: the twin under plain RL} \\
7B, MATH & +18.4\,[16.3, 20.7] & $-$1.2\,[$-$4.4, 2.1] & +2.5\,[0.3, 4.6] & +13.3\,[10.2, 16.4] & $-$9.7\,[$-$12.3, $-$7.2] & $-$1.2\,[$-$4.6, 2.2] \\
Llama 8B, MATH & +19.7\,[17.3, 22.1] & $-$0.9\,[$-$4.6, 2.9] & +18.7\,[15.9, 21.5] & +28.2\,[24.4, 32.0] & +6.4\,[3.4, 9.4] & +12.5\,[8.9, 16.2] \\
1.5B, code & +40.5\,[38.4, 42.6] & $-$4.0\,[$-$6.2, $-$1.7] & +8.2\,[6.2, 10.1] & +14.4\,[12.3, 16.6] & $-$8.0\,[$-$9.9, $-$6.0] & +0.8\,[$-$0.9, 2.7] \\
Base 1.5B, MATH & +4.0\,[3.0, 5.0] & $-$4.7\,[$-$7.8, $-$1.6] & $-$0.6\,[$-$1.4, 0.2] & +10.4\,[7.3, 13.6] & $-$3.1\,[$-$4.2, $-$2.1] & +2.5\,[$-$0.8, 5.7] \\
1.5B, GSM8K, reachable & +47.5\,[44.0, 51.1] & +2.3\,[$-$0.9, 5.8] & +12.4\,[7.2, 16.9] & +5.5\,[3.0, 8.3] & +4.5\,[1.6, 7.2] & +1.1\,[$-$1.2, 3.9] \\
\addlinespace[3pt]
\multicolumn{7}{@{}l}{\emph{Lost after imitation}; reference: the twin under plain RL} \\
7B, MATH & +21.5\,[16.2, 27.0] & $-$2.0\,[$-$11.3, 7.3] & +25.3\,[19.2, 31.3] & +44.4\,[36.4, 52.3] & +1.2\,[$-$5.5, 8.0] & +16.6\,[10.6, 22.5] \\
Llama 8B, MATH & +22.5\,[18.0, 27.2] & +4.0\,[$-$3.7, 11.7]$^\dagger$ & +36.8\,[31.6, 42.2] & +53.8\,[47.8, 60.2] & +17.5\,[12.1, 23.1] & +29.3\,[23.3, 35.3] \\
\addlinespace[3pt]
\multicolumn{7}{@{}l}{\emph{Unseen, rewrites}; reference: the starting model} \\
7B, MATH & +5.1\,[3.6, 6.8] & $-$5.8\,[$-$8.1, $-$3.6] & 0.0\,[$-$1.3, 1.4] & +8.8\,[6.4, 11.2] & +3.7\,[2.5, 5.0] & $-$0.5\,[$-$2.7, 1.8] \\
1.5B, code & +20.3\,[17.9, 22.7] & $-$12.4\,[$-$14.7, $-$10.2] & +0.3\,[$-$1.8, 2.4] & +11.4\,[8.9, 14.0] & +9.6\,[7.7, 11.5] & $-$8.9\,[$-$10.8, $-$7.1] \\
\addlinespace[3pt]
\multicolumn{7}{@{}l}{\emph{Unseen, held-out tests}; reference: the starting model} \\
7B, MATH & +4.2\,[3.7, 4.8] & $-$3.2\,[$-$3.9, $-$2.6] & +1.4\,[0.9, 1.9] & +3.2\,[2.5, 3.8] & $-$1.3\,[$-$1.9, $-$0.7] & $-$0.9\,[$-$1.5, $-$0.2] \\
7B, Omni-MATH & +2.5\,[1.9, 3.2] & $-$7.5\,[$-$9.2, $-$6.0] & +1.3\,[0.7, 2.0] & +6.6\,[5.1, 8.0] & +0.3\,[$-$0.4, 0.9] & $-$3.7\,[$-$5.2, $-$2.2] \\
Llama 8B, MATH & +1.9\,[1.2, 2.6] & $-$11.0\,[$-$12.1, $-$10.0] & +4.5\,[3.8, 5.1] & +7.8\,[6.8, 8.8] & $-$3.9\,[$-$4.6, $-$3.1] & $-$6.5\,[$-$7.5, $-$5.5] \\
1.5B, GSM8K & +20.0\,[19.0, 21.1] & $-$1.2\,[$-$1.8, $-$0.6] & +1.7\,[1.1, 2.3] & +2.0\,[1.4, 2.5] & +8.3\,[7.4, 9.3] & $-$1.8\,[$-$2.5, $-$1.1] \\
1.5B, code & +14.7\,[12.7, 16.7] & $-$4.3\,[$-$6.2, $-$2.5] & +0.1\,[$-$1.3, 1.6] & +3.5\,[1.9, 5.3] & +12.9\,[10.7, 15.1] & $-$1.6\,[$-$3.4, 0.1] \\
Base 1.5B, MATH & +3.9\,[3.3, 4.4] & $-$2.6\,[$-$3.3, $-$1.8] & $-$0.5\,[$-$1.0, 0.0] & +2.7\,[1.9, 3.5] & +6.8\,[6.2, 7.4] & $-$0.5\,[$-$1.3, 0.3] \\
\midrule[\heavyrulewidth]
\textbf{(b)}~\cref{tab:code}, ZBR minus & \multicolumn{2}{c}{Lost (220)} & \multicolumn{2}{c}{Rewrites (1{,}761)} & \multicolumn{2}{c}{Test (473)} \\
\cmidrule(lr){2-3}\cmidrule(lr){4-5}\cmidrule(l){6-7}
\emph{Update} & 1 & 64 & 1 & 64 & 1 & 64 \\
\midrule
Plain RL & +28.7\,[22.4, 34.8] & +40.5\,[34.1, 47.3] & $-$0.3\,[$-$2.6, 2.0] & +11.1\,[8.7, 13.6] & +0.1\,[$-$1.6, 1.8] & +4.7\,[2.9, 6.6] \\
PrefixRL & +35.4\,[29.0, 41.6] & +46.8\,[40.0, 53.6] & +3.1\,[1.1, 5.2] & +12.7\,[10.4, 15.1] & +1.9\,[0.2, 3.6] & +6.0\,[4.1, 8.0] \\
SELF & +33.4\,[28.6, 38.3] & +15.0\,[10.0, 20.0] & +4.2\,[2.3, 6.2] & $-$3.4\,[$-$5.1, $-$1.8] & +5.5\,[4.1, 7.0] & $-$1.8\,[$-$3.3, $-$0.4] \\
LUFFY & +20.2\,[14.3, 26.1] & +28.2\,[22.3, 34.5] & $-$0.4\,[$-$2.3, 1.5] & +7.6\,[5.6, 9.6] & +0.4\,[$-$1.2, 1.9] & +4.4\,[2.6, 6.3] \\
Capped ratio & +15.1\,[9.4, 20.9] & +22.7\,[17.3, 28.2] & +0.5\,[$-$1.3, 2.3] & +5.4\,[3.5, 7.3] & +1.8\,[0.4, 3.1] & +2.6\,[1.2, 4.1] \\
Random trigger & +24.3\,[19.0, 29.5] & +26.4\,[20.5, 32.3] & $-$0.5\,[$-$2.2, 1.3] & +2.6\,[0.9, 4.4] & +0.7\,[$-$0.6, 1.9] & +1.3\,[0.0, 2.5] \\
TAR & +27.5\,[23.3, 31.6] & +1.4\,[$-$0.9, 3.6] & +3.8\,[2.5, 5.2] & $-$6.2\,[$-$7.7, $-$4.7] & +3.4\,[2.3, 4.6] & $-$3.0\,[$-$4.4, $-$1.7] \\
ZBR, $w=1/4$ & 0.0\,[$-$4.4, 4.4] & +6.8\,[3.6, 10.5] & +0.1\,[$-$1.8, 2.0] & +5.9\,[3.9, 8.0] & $-$0.3\,[$-$1.6, 0.9] & +1.5\,[0.1, 2.9] \\
\bottomrule
\end{tabular}
\end{table}

\Cref{tab:intervals} also places the end of the pipeline beside its start. On held-out MATH imitation lowers accuracy before RL begins, for Llama from 51.6\% to 41.4\% at one attempt and for the 7B student from 72.9\% to 66.0\%, and RL makes up part of it. On the rewrites, in code and on GSM8K the students end above their starting models at one attempt. In reach the students end below their starting models on the unseen sets, and ZBR takes away at least half of the distance that plain RL leaves.

\subsection{Share of the Lost Reach That an Update Recovers}
\label{app:shares}
\begin{figure}[!ht]
  \centering
  \includegraphics[width=4.11in]{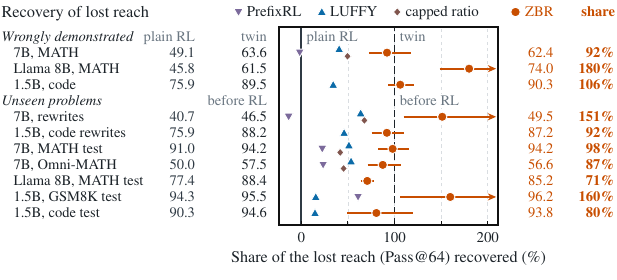}
  \caption{\textbf{ZBR recovers most of the lost reach in every setting.} Share of the gap in Pass@64 (columns, \%) from plain RL to the twin or to the student before RL that an update closes, from unrounded values, with 95\% intervals for ZBR. Code: first pair, on which PrefixRL and the capped ratio have no 64 samples. The updates that ran on the second pair only are in \cref{tab:code}.}
  \label{fig:shares}
\end{figure}

\Cref{fig:shares} puts all settings on one scale. The loss of a set is the gap in Pass@64 between plain RL and its reference, the twin on wrongly demonstrated problems and the same student before RL on unseen ones. ZBR closes 71\% to 180\% of it, more than PrefixRL, LUFFY and the capped ratio on every set.

\subsection{Attempts after RL in Attempts before It}
\label{app:readings}
How much are 64 attempts worth once RL is over? \Cref{tab:equiv} counts them in attempts of the same student before RL. On held-out MATH 64 attempts after plain RL solve as many problems as 21 did before it, and after ZBR as many as 62. RL makes each attempt better and makes the attempts more alike.

\begin{table}[!ht]
\caption{\textbf{After plain RL 64 attempts are worth 12 to 36 of those before it, and after ZBR 43 or more.} The number $k$ for which Pass@$k$ of the same students before RL equals Pass@64 after it, from the unbiased curves, with 95\% intervals over problems. Code: second pair of students.}
\label{tab:equiv}
\centering\footnotesize\setlength{\tabcolsep}{4pt}
\begin{tabular}{@{}lcccccc@{}}
\toprule
Unseen problems & Plain RL & PrefixRL & LUFFY & Capped ratio & ZBR, $w=1/4$ & ZBR \\
\midrule
7B, rewrites & 36 [30, 45] & 34 [27, 41] & 52 [42, $>$64] & 53 [41, $>$64] & $>$64 & $>$64 \\
7B, held-out MATH & 21 [17, 26] & 27 [22, 32] & 36 [30, 44] & 33 [27, 39] & 61 [49, $>$64] & 62 [51, $>$64] \\
\quad rarely solved & 26 [21, 31] & 31 [25, 37] & 40 [33, 49] & 38 [31, 46] & 63 [51, $>$64] & $>$64 \\
7B, Omni-MATH & 24 [20, 29] & 31 [25, 36] & 41 [34, 50] & 38 [31, 45] & 43 [36, 52] & 57 [48, $>$64] \\
1.5B code, rewrites & 16 [12, 21] & 14 [11, 17] & 23 [18, 30] & 29 [23, 38] & 27 [21, 36] & 63 [46, $>$64] \\
1.5B, held-out code & 12 [8, 20] & 9 [7, 13] & 13 [9, 20] & 20 [14, 31] & 27 [18, 45] & 43 [27, $>$64] \\
\quad rarely solved & 20 [12, 32] & 12 [8, 19] & 19 [12, 33] & 24 [16, 39] & 34 [22, 55] & 48 [28, $>$64] \\
\bottomrule
\end{tabular}
\end{table}

\begin{figure}[!ht]
  \centering
  \includegraphics[width=\textwidth]{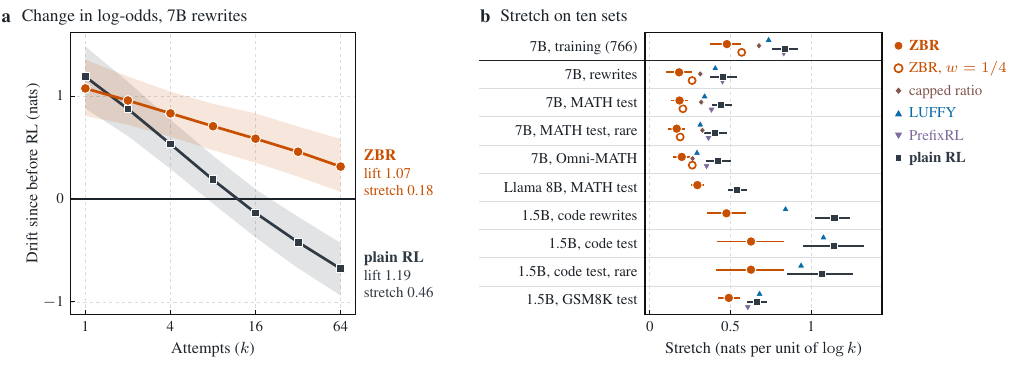}
  \caption{\textbf{On all ten sets RL moves frequent answers further up than rare ones, and ZBR keeps them closest together.} (a)~Drift of the 7B rewrites since before RL, with 95\% bands. (b)~Stretch on one training and nine unseen sets, with 95\% intervals for plain RL and ZBR. Code: first pair of students. Rare: rarely solved.}
  \label{fig:readings}
\end{figure}

\Cref{fig:readings} reads the same change on the log-odds axis. The drift at $k$ is the common shift of all log-odds that turns Pass@$k$ before RL into Pass@$k$ after it. We fit the distribution of log-odds of each student by maximum likelihood to its right answers in 64 samples per problem. The \emph{lift} is the drift at $k=1$, which a benchmark sees, and the \emph{stretch} is minus the slope of a least-squares line through the drifts at $k=1,2,4,\dots,64$ on $\log k$. If RL moved all answers alike the stretch would be zero. On all ten sets it is positive under every update, so RL moves frequent answers further up than rare ones, and ZBR has the smallest stretch of all updates in the figure.

\subsection{Rarely Solved Problems of Five Tests}
\label{app:rare}
\begin{figure}[!ht]
  \centering
  \includegraphics[width=\textwidth]{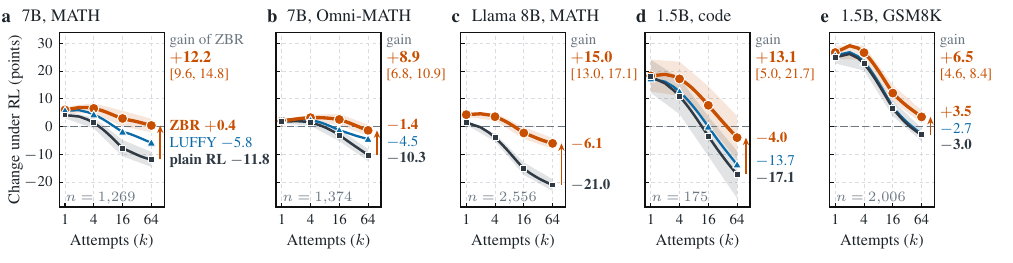}
  \caption{\textbf{On the rarely solved problems of all five held-out tests plain RL loses 3 to 21 points of reach, and ZBR ends 6.5 to 15 above it.} Change in Pass@$k$ on the problems that the other file's student solves in under one of five attempts before RL ($n$ pairs of a problem and a student), measured at every $k$, with 95\% bands and the values at 64. Gain: ZBR minus plain RL. (b)~File $a$. LUFFY: Qwen only, no band.}
  \label{fig:unseen}
\end{figure}

We call a held-out problem \emph{rarely solved} if before RL the student of the other file solves it in under one of five attempts, so that the student in question has no part in the choice. At 7B this fifth of the held-out MATH test holds 82\% of the gap between plain RL and ZBR at $k=64$ and 28\% of it at $k=1$. \Cref{fig:unseen} follows these problems on five tests.

\begin{figure}[!ht]
  \centering
  \includegraphics[width=3.25in]{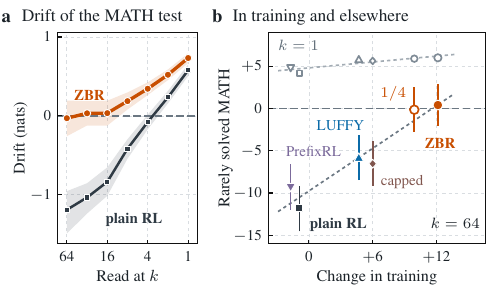}
  \caption{\textbf{Plain RL lets the rare answers of a test sink, and an update that returns reach in training keeps it elsewhere.} 7B. (a)~Drift on held-out MATH, read at $k=64$ to 1. (b)~Change in Pass@$k$ on rarely solved MATH, at $k=1$ (gray) and 64, against the change in reach on the wrongly demonstrated problems, in points, with least-squares fits. 95\% intervals.}
  \label{fig:drift}
\end{figure}

\Cref{fig:drift} shows why a benchmark misses this and what decides how much an update keeps. At one attempt plain RL and ZBR have nearly the same drift. At 64 ZBR leaves the test where it was, and plain RL has pushed it back by more than a nat. Over the six updates at 7B the change in reach on rarely solved problems follows the change in reach on the training problems. What an update returns in training is what it keeps elsewhere.

\subsection{Sampling Temperature}
\label{app:temp}
RL sharpens a student's distribution, so a hotter sampler might bring its reach back. \Cref{tab:temp} samples every student of file $a$ at three temperatures with top-$p$ 0.95 on 1,000 MATH test problems. Plain RL stays below its own start at every temperature, and ZBR stays at its start. What plain RL loses is not a setting of the sampler.

\begin{table}[!ht]
\caption{\textbf{A hotter sampler does not return the reach that plain RL loses.} Problems solved within 64 attempts at 7B (\%) and differences in points with 95\% intervals.}
\label{tab:temp}
\centering\footnotesize
\begin{tabular}{@{}lccccc@{}}
\toprule
Temperature & Before RL & Plain RL & ZBR & Plain RL $-$ before RL & ZBR $-$ before RL \\
\midrule
0.8 & 95.1 & 92.3 & 94.7 & $-$2.8\,[$-$4.1, $-$1.5] & $-$0.4\,[$-$1.6, 0.8] \\
1.0 & 95.4 & 93.5 & 95.3 & $-$1.9\,[$-$3.3, $-$0.6] & $-$0.1\,[$-$1.4, 1.2] \\
1.2 & 95.4 & 93.2 & 95.8 & $-$2.2\,[$-$3.3, $-$1.1] & +0.4\,[$-$0.7, 1.6] \\
\bottomrule
\end{tabular}
\end{table}
\FloatBarrier
\section{Mechanism Controls on Code}
\label{app:code}

Code runs are cheap enough to vary one part of the pipeline at a time. We vary the update, the problems at which replays land, the number of wrong copies and the length of training.

\subsection{Two Pairs of Students}
\label{app:code2}
We trained two pairs of students with new random draws of imitation, pool and RL. The first pair gives the rows of \cref{tab:ends} and the second all updates of \cref{tab:code,tab:more}. The lost functions are chosen anew by the samples of the new students. \Cref{tab:codetwo} compares the pairs. After imitation every student of the second pair ends within 2.8 points of the first on the lost functions, the rewrites and the held-out test and within 4.4 on the rarely solved functions.

\begin{table}[!ht]
\caption{\textbf{A second pair of code students repeats the first.} Functions solved within 64 attempts (\%). Rare: held-out functions that the student of the other file solves in under one of five attempts before RL. $^\dagger$Within 48 attempts, because the other 16 samples chose the lost functions.}
\label{tab:codetwo}
\centering\footnotesize\setlength{\tabcolsep}{4.5pt}
\begin{tabular}{@{}lcccccccccc@{}}
\toprule
  & \multicolumn{2}{c}{Reachable} & \multicolumn{2}{c}{Lost} & \multicolumn{2}{c}{Rewrites} & \multicolumn{2}{c}{Held out} & \multicolumn{2}{c}{Rare} \\
\cmidrule(lr){2-3}\cmidrule(lr){4-5}\cmidrule(lr){6-7}\cmidrule(lr){8-9}\cmidrule(l){10-11}
  Pair of students & 1 & 2 & 1 & 2 & 1 & 2 & 1 & 2 & 1 & 2 \\
\midrule
Before RL & 87.4 & 88.2 & 49.0\rlap{$^\dagger$} & 50.5\rlap{$^\dagger$} & 88.2 & 88.7 & 94.6 & 94.8 & 72.6 & 72.7 \\
Plain RL & 83.6 & 85.4 & 54.8 & 57.3 & 75.9 & 77.5 & 90.3 & 89.0 & 55.4 & 55.1 \\
Twin, plain RL & 94.5 & 93.8 & 85.2 & 86.8 & 80.8 & 83.6 & 90.3 & 89.0 & 55.4 & 55.1 \\
LUFFY & 88.9 & 89.4 & 68.6 & 69.5 & 81.5 & 81.0 & 90.9 & 89.2 & 58.9 & 54.5 \\
\textbf{ZBR} & 97.4 & 97.7 & 97.6 & 97.7 & 87.2 & 88.6 & 93.8 & 93.7 & 68.6 & 68.8 \\
\bottomrule
\end{tabular}
\end{table}

\subsection{Where a Replay Lands}
\label{app:random}
ZBR replays a solution only where all eight attempts fail. To separate this trigger from the replay itself, a further run on each student takes at every step as many solutions from the same pool as the finished ZBR run took at that step and replays them at the same weight, but at random problems of the batch that have a stored solution. Both versions thus add the same number of solution tokens to training, and the random replays carry 80\% of the gradient norm of ZBR's. Only 4\% of them reach a problem whose eight attempts all failed. With the trigger ZBR solves 24.3 points more of the lost functions at one attempt and 26.4 points more within 64 (\cref{tab:intervals}b). A lost answer returns because the solution goes to the problem that needs it, and not because the student sees more solutions.

\subsection{Updates That Hold the Student near Its Start}
\label{app:tar}
Two recent updates keep reach in another way. SELF \citep{nguyen2026self} trains only on problems that the greedy answer of the current policy misses and adds a small divergence penalty to the policy from which RL starts. Targeted Adaptive Replay (TAR) \citep{li2026tar} replays up to three stored solutions at every visit, weighted by how far the student has fallen below the starting model (\cref{eq:tar}). We run both as published on both students of the second pair and give TAR the pool that all updates share. \Cref{tab:codemore} extends \cref{tab:code} to the reachable and the rarely solved functions and to the change on the log-odds axis.

\begin{table}[!ht]
\caption{\textbf{SELF and TAR keep reach by changing the student less, and ZBR keeps it while the student learns.} Second pair of code students. Functions solved within 1 and 64 attempts (\%), and lift and stretch since before RL in nats (\cref{app:readings}).}
\label{tab:codemore}
\centering\footnotesize\setlength{\tabcolsep}{4.2pt}
\begin{tabular}{@{}lcccccccccc@{}}
\toprule
 & \multicolumn{2}{c}{Reachable (1{,}005)} & \multicolumn{2}{c}{Rare (176)} & \multicolumn{2}{c}{Lift and stretch,} & \multicolumn{2}{c}{Lift and stretch,} & \multicolumn{2}{c@{}}{Lift and stretch,} \\
 & \multicolumn{2}{c}{} & \multicolumn{2}{c}{} & \multicolumn{2}{c}{reachable} & \multicolumn{2}{c}{rewrites} & \multicolumn{2}{c@{}}{held out} \\
\cmidrule(lr){2-3}\cmidrule(lr){4-5}\cmidrule(lr){6-7}\cmidrule(lr){8-9}\cmidrule(l){10-11}
Update & 1 & 64 & 1 & 64 & Lift & Stretch & Lift & Stretch & Lift & Stretch \\
\midrule
Plain RL & 77.2 & 85.4 & 34.0 & 55.1 & 5.36 & 1.45 & 2.23 & 1.06 & 2.60 & 1.34 \\
PrefixRL & 73.8 & 83.8 & 28.8 & 46.6 & 4.93 & 1.44 & 1.90 & 1.06 & 2.38 & 1.28 \\
SELF & 65.3 & 94.9 & 25.8 & 76.7 & 2.51 & 0.14 & 1.33 & 0.12 & 1.11 & 0.15 \\
LUFFY & 81.3 & 89.4 & 31.4 & 54.5 & 5.79 & 1.28 & 2.14 & 0.90 & 2.60 & 1.21 \\
Capped ratio & 79.6 & 89.9 & 30.7 & 58.0 & 5.46 & 1.17 & 2.01 & 0.73 & 2.18 & 0.94 \\
Random trigger & 76.8 & 90.6 & 28.6 & 61.9 & 4.50 & 0.90 & 1.99 & 0.61 & 2.22 & 0.81 \\
TAR & 68.5 & 98.3 & 25.6 & 81.8 & 2.76 & 0.01 & 1.33 & $-$0.01 & 1.42 & 0.13 \\
ZBR, $w=1/4$ & 84.9 & 95.6 & 33.3 & 63.6 & 5.78 & 0.84 & 2.05 & 0.80 & 2.65 & 0.91 \\
\textbf{ZBR} & 84.4 & 97.7 & 30.9 & 68.8 & 5.06 & 0.46 & 1.86 & 0.44 & 2.37 & 0.67 \\
\bottomrule
\end{tabular}
\end{table}

On unseen functions both keep more reach than ZBR, and both pay for it with 3 to 5 points at the first attempt, where ZBR matches plain RL. Their lift is about half that of plain RL. TAR replays 169 solutions per step, ZBR 1.25, and its 450 steps take 2.3 times as long on the same card. With its published bank, drawn from the student after imitation, TAR solves 70.0\% of the lost functions within 64 attempts instead of 96.4\% with the pool of the starting model.

\subsection{Four Further Updates}
\label{app:more}
Would a penalty or a replay of the run's own attempts do the same? \Cref{tab:more} adds four updates at their published weights, run on the students of \cref{tab:code}. They ran the first round only, so the second round of \cref{app:round2} compares the nine updates of \cref{tab:code}.

\textbf{KL penalty.} GRPO was published with a penalty on the KL divergence to the policy from which RL starts, at weight 0.04 \citep{shao2024deepseekmath}. We also run it at 0.2. Here that policy is the checkpoint after imitation, which has already lost the answers, and the penalty ties the student to it. It keeps about as much reach on unseen functions as ZBR, ends 1.8 to 11.5 points below ZBR at the first attempt on them, and leaves 32\% and 36\% of the lost functions unsolved.

\textbf{Own attempts.} A replay of the run's own right attempts \citep{shen2026forgetting} holds what the run has found. It leads at one attempt on the reachable training functions, by 2.6 points over ZBR. A function that never gets a first right attempt gives it nothing to replay, and 28\% of the lost functions stay unsolved.

\textbf{DPH-RL} \citep{li2025divergence} takes well-solved problems out of RL and holds them with a forward KL on their stored solutions. Only 5 of the 220 lost functions are among them, and 31\% stay unsolved.

\begin{table}[!ht]
\caption{\textbf{A KL penalty, a replay of own attempts and DPH-RL leave over a quarter of the lost functions unsolved, and ZBR leaves 2\%.} The penalty ties the student to the checkpoint that imitation has already damaged, and a replay of own attempts needs a first right one. Second pair of code students. Functions solved within 1 and 64 attempts (\%), and ZBR minus each update in points with 95\% intervals, on the sets of \cref{tab:code}. Reachable: as in \cref{tab:codemore}.}
\label{tab:more}
\centering\fontsize{7.7}{9.3}\selectfont\setlength{\tabcolsep}{2.8pt}
\begin{tabular*}{0.92\textwidth}{@{\extracolsep{\fill}}lcccccccc@{}}
\toprule
 & \multicolumn{2}{c}{Lost (220)} & \multicolumn{2}{c}{Reachable (1{,}005)} & \multicolumn{2}{c}{Rewrites (1{,}761)} & \multicolumn{2}{c}{Test (473)} \\
\cmidrule(lr){2-3}\cmidrule(lr){4-5}\cmidrule(lr){6-7}\cmidrule(l){8-9}
Update & 1 & 64 & 1 & 64 & 1 & 64 & 1 & 64 \\
\midrule
Plain RL & 43.7 & 57.3 & 77.2 & 85.4 & 56.3 & 77.5 & 81.4 & 89.0 \\
KL penalty, $\beta=0.04$ & 31.4 & 68.2 & 70.0 & 91.0 & 52.5 & 87.3 & 79.7 & 94.3 \\
KL penalty, $\beta=0.2$ & 12.6 & 64.1 & 53.3 & 91.2 & 44.5 & 89.4 & 76.3 & 95.5 \\
Replay of own attempts & 64.5 & 72.3 & 86.9 & 91.3 & 55.6 & 83.0 & 81.3 & 92.1 \\
DPH-RL & 56.2 & 68.6 & 81.8 & 89.5 & 56.4 & 81.4 & 81.3 & 91.0 \\
\textbf{ZBR} & 72.4 & 97.7 & 84.4 & 97.7 & 55.9 & 88.6 & 81.5 & 93.7 \\
\bottomrule
\end{tabular*}

\vspace{5pt}
\begin{tabular*}{0.92\textwidth}{@{\extracolsep{\fill}}lcccccc@{}}
\toprule
ZBR minus & \multicolumn{2}{c}{Lost} & \multicolumn{2}{c}{Rewrites} & \multicolumn{2}{c}{Test} \\
\midrule
KL penalty, $\beta=0.04$ & +41.0\,[35.6, 46.4] & +29.5\,[23.6, 35.9] & +3.5\,[1.9, 5.2] & +1.4\,[$-$0.4, 3.1] & +1.8\,[0.6, 2.9] & $-$0.6\,[$-$1.9, 0.6] \\
KL penalty, $\beta=0.2$ & +59.8\,[55.5, 64.0] & +33.6\,[27.3, 40.0] & +11.5\,[9.9, 13.1] & $-$0.7\,[$-$2.6, 1.2] & +5.2\,[3.9, 6.5] & $-$1.8\,[$-$3.3, $-$0.4] \\
Replay of own attempts & +7.9\,[1.8, 13.9] & +25.5\,[20.0, 31.4] & +0.3\,[$-$1.5, 2.2] & +5.6\,[3.8, 7.6] & +0.2\,[$-$1.1, 1.4] & +1.6\,[0.0, 3.2] \\
DPH-RL & +16.2\,[10.1, 22.4] & +29.1\,[23.2, 35.0] & $-$0.4\,[$-$2.3, 1.5] & +7.3\,[5.2, 9.4] & +0.1\,[$-$1.2, 1.5] & +2.6\,[1.2, 4.2] \\
\bottomrule
\end{tabular*}
\end{table}
\subsection{Exposure to a Wrong Demonstration}
\label{app:dose}
The twins compare one wrong demonstration with a right one. To see how the damage grows, two further students imitate files in which each of the 1,206 wrong programs of the teacher appears 0, 1, 2, 4 or 8 times. A lottery assigns the number of copies to every function, a second lottery assigns it anew for the second student, and the rest of the file is the same. A function with 0 copies is left out of the file, and before imitation the five groups are alike. Both students then receive the RL of the other experiments.

\begin{table}[!ht]
\caption{\textbf{Every doubling of the wrong copies costs reach, before RL and after it, and least after ZBR.} Functions solved within 1 and 64 attempts (\%), two students, by the copies of the wrong program in the file. The last column is the slope along $\log_2(1+\text{copies})$ in points, with 95\% intervals over functions.}
\label{tab:dose}
\centering\footnotesize\setlength{\tabcolsep}{6pt}
\begin{tabular}{@{}lcccccc@{}}
\toprule
 & \multicolumn{5}{c}{Copies of the wrong program} & Points per \\
\cmidrule(lr){2-6}
Student & 0 & 1 & 2 & 4 & 8 & doubling \\
\midrule
Functions & 478 & 489 & 476 & 482 & 487 & \\
\addlinespace[3pt]
\multicolumn{7}{@{}l}{\emph{Within 1 attempt}} \\
Before RL & 27.9 & 16.5 & 12.2 & 6.9 & 3.0 & $-$7.8\,[$-$8.6, $-$6.9] \\
Plain RL & 68.9 & 61.8 & 59.4 & 56.1 & 51.2 & $-$5.4\,[$-$7.0, $-$3.8] \\
Capped ratio & 73.9 & 67.7 & 66.1 & 64.0 & 58.3 & $-$4.6\,[$-$6.1, $-$3.2] \\
ZBR, $w=1/4$ & 76.6 & 71.0 & 72.7 & 69.2 & 68.6 & $-$2.4\,[$-$3.7, $-$1.1] \\
\textbf{ZBR} & 72.3 & 67.8 & 68.9 & 65.2 & 64.7 & $-$2.4\,[$-$3.6, $-$1.1] \\
\addlinespace[3pt]
\multicolumn{7}{@{}l}{\emph{Within 64 attempts}} \\
Before RL & 81.4 & 70.6 & 61.6 & 44.6 & 23.4 & $-$18.5\,[$-$20.0, $-$16.9] \\
Plain RL & 78.9 & 70.1 & 67.0 & 66.2 & 59.5 & $-$5.6\,[$-$7.2, $-$4.0] \\
Capped ratio & 84.1 & 78.1 & 77.3 & 73.4 & 68.6 & $-$4.7\,[$-$6.1, $-$3.2] \\
ZBR, $w=1/4$ & 89.7 & 86.1 & 85.3 & 83.2 & 81.3 & $-$2.6\,[$-$3.8, $-$1.4] \\
\textbf{ZBR} & 91.6 & 89.2 & 88.0 & 87.1 & 86.4 & $-$1.6\,[$-$2.7, $-$0.5] \\
\bottomrule
\end{tabular}
\end{table}

Plain RL brings back part of the reach, most where the damage was largest, and a function that was shown eight wrong copies still ends 19 points below one that was shown none. The lead of ZBR over plain RL grows with exposure, from 12.8 [9.6, 16.1] points without a wrong copy to 26.9 [22.8, 31.2] with eight.

\subsection{Visit Efficiency over Longer Training}
\label{app:long}
\Cref{eq:law} says what more visits buy. Each visit reads the curve eight attempts further, so problems return in the order of the probability of their answers. \Cref{tab:long} trains the students of the second pair on to 1,800 steps, four times as long. Plain RL wins back 7.0 points of reach on the functions that it trains on and still ends 5.6 below what ZBR has after 450 steps. The difference sits where the answer was rare. Of the 233 functions without a right answer in 64 samples before RL plain RL solves 31\% within 64 attempts after 450 steps and 52\% after 1,800, and ZBR solves 63\% after 450. Where at least 16 of the 64 samples were right, on 486 functions, all of them solve nearly every one. What a fading push returns late a lasting push returns early.

\begin{table}[!ht]
\caption{\textbf{ZBR has more reach after 450 steps than plain RL after four times as many, on functions of all three kinds.} Second pair of code students. Functions solved within 1 and 64 attempts (\%), and differences in points with 95\% intervals.}
\label{tab:long}
\centering\fontsize{7.6}{9.3}\selectfont\setlength{\tabcolsep}{2.2pt}
\begin{tabular}{@{}lcccccc@{}}
\toprule
 & \multicolumn{2}{c}{Trained on (1{,}206)} & \multicolumn{2}{c}{Their rewrites (1{,}944)} & \multicolumn{2}{c}{Held out (473)} \\
\cmidrule(lr){2-3}\cmidrule(lr){4-5}\cmidrule(l){6-7}
Student & 1 & 64 & 1 & 64 & 1 & 64 \\
\midrule
Before RL & 26.0 & 80.7 & 34.5 & 88.5 & 66.6 & 94.8 \\
Plain RL, 450 steps & 69.1 & 77.7 & 55.6 & 77.4 & 81.4 & 89.0 \\
Plain RL, 1{,}800 steps & 81.3 & 84.7 & 57.8 & 74.8 & 82.7 & 89.7 \\
\textbf{ZBR}, 450 steps & 74.7 & 90.4 & 54.8 & 88.1 & 81.5 & 93.7 \\
\textbf{ZBR}, 1{,}800 steps & 89.3 & 92.2 & 57.4 & 78.7 & 82.8 & 90.9 \\
\midrule
ZBR, 450 $-$ plain, 1{,}800 & $-$6.5\,[$-$8.5, $-$4.6] & +5.6\,[3.8, 7.5] & $-$3.0\,[$-$5.2, $-$0.9] & +13.2\,[10.8, 15.6] & $-$1.2\,[$-$3.0, 0.6] & +3.9\,[2.2, 5.7] \\
ZBR $-$ plain, 1{,}800 & +8.0\,[6.2, 9.8] & +7.5\,[5.7, 9.3] & $-$0.5\,[$-$2.7, 1.7] & +3.8\,[1.5, 6.1] & +0.1\,[$-$1.6, 1.7] & +1.2\,[$-$0.5, 3.0] \\
Plain RL, 1{,}800 $-$ 450 & +12.2\,[10.3, 14.2] & +7.0\,[5.2, 8.9] & +2.2\,[0.2, 4.2] & $-$2.5\,[$-$4.7, $-$0.3] & +1.3\,[$-$0.2, 2.9] & +0.7\,[$-$1.1, 2.5] \\
ZBR, 1{,}800 $-$ 450 & +14.5\,[13.0, 16.2] & +1.8\,[0.8, 2.9] & +2.5\,[1.0, 4.1] & $-$9.4\,[$-$11.4, $-$7.5] & +1.3\,[0.0, 2.6] & $-$2.7\,[$-$4.4, $-$1.2] \\
\bottomrule
\end{tabular}
\end{table}

Longer training pays at the first attempt, for ZBR as for plain RL, and on rewrites it costs reach under both. ZBR acts only where a whole group fails, and few groups still do. It replays 0.30 solutions per step between steps 451 and 675 and 0.07 in the last 225, so late in the run it trains like plain RL, and its lead narrows to 3.8 points on the rewrites and 1.2 on the held-out functions. Of the four runs ZBR after 450 steps has the most reach on unseen functions.
\FloatBarrier
\section{RL without Imitation}
\label{app:alone}

Here RL starts from the starting model itself, as plain RL and with ZBR and the same pool. No imitation takes place, so the answers that become rare are those that RL itself makes rare. In code we run both updates with four seeds (\cref{tab:seeds}). RL raises the first attempt by 11.7 points on the rewrites and by 11.5 on the held-out functions and lowers the reach by 15.2 and 5.8. Within 64 attempts ZBR leads in every seed on every set, and its four runs end closer together at one attempt.

\begin{table}[!ht]
\caption{\textbf{In code ZBR ends with more reach than RL in every seed on every set.} RL from the starting model, 1.5B. Functions solved within 1 and 64 attempts (\%), and the mean difference in points with 95\% intervals over functions.}
\label{tab:seeds}
\centering\footnotesize\setlength{\tabcolsep}{5pt}
\begin{tabular}{@{}lcccccc@{}}
\toprule
 & \multicolumn{2}{c}{Training functions (1{,}206)} & \multicolumn{2}{c}{Rewrites (1{,}761)} & \multicolumn{2}{c}{Held out (473)} \\
\cmidrule(lr){2-3}\cmidrule(lr){4-5}\cmidrule(l){6-7}
 & 1 & 64 & 1 & 64 & 1 & 64 \\
\midrule
Starting model & 42.0 & 91.3 & 45.7 & 95.8 & 68.4 & 96.4 \\
\addlinespace[2pt]
RL, seed 1 & 73.1 & 81.4 & 59.6 & 79.3 & 82.0 & 89.9 \\
RL, seed 2 & 66.8 & 85.0 & 55.6 & 87.4 & 78.1 & 91.3 \\
RL, seed 3 & 74.9 & 82.6 & 59.4 & 79.8 & 81.6 & 90.1 \\
RL, seed 4 & 67.7 & 80.9 & 54.9 & 75.8 & 77.9 & 91.3 \\
RL with ZBR, seed 1 & 73.0 & 92.3 & 58.9 & 93.6 & 82.2 & 94.1 \\
RL with ZBR, seed 2 & 75.8 & 92.1 & 60.7 & 92.0 & 82.3 & 94.7 \\
RL with ZBR, seed 3 & 77.0 & 91.6 & 59.5 & 91.0 & 82.6 & 93.4 \\
RL with ZBR, seed 4 & 76.1 & 92.3 & 60.3 & 91.6 & 81.4 & 93.4 \\
\midrule
Mean of ZBR $-$ RL & +4.8\,[3.8, 5.9] & +9.6\,[8.4, 10.9] & +2.4\,[1.3, 3.6] & +11.5\,[10.1, 13.0] & +2.2\,[1.1, 3.3] & +3.3\,[2.0, 4.6] \\
\bottomrule
\end{tabular}
\end{table}

At 7B one run of each update starts from Qwen2.5-7B-Instruct with the training problems, the pool and the settings of \cref{sec:setup} (\cref{tab:alone}). RL loses reach on all four sets. RL with ZBR stays within two points of the starting model on each of them and ends above RL at both ends of the curve.

\begin{table}[!ht]
\caption{\textbf{At 7B RL loses 2.5 to 10.0 points of reach from its own starting model, and ZBR stays within two of it.} Problems solved within $k$ attempts (\%), and differences in points with 95\% intervals over the original problems. Reachable: the wrongly labeled training problems that the starting model solves in at least one of its 16 samples.}
\label{tab:alone}
\centering\footnotesize\setlength{\tabcolsep}{4pt}
\begin{tabular}{@{}lccccccc@{}}
\toprule
Problems & $k$ & Start & RL & RL with ZBR & RL $-$ start & ZBR $-$ start & ZBR $-$ RL \\
\midrule
Training, reachable (319) & 1 & 20.5 & 44.6 & 54.3 & +24.1\,[20.4, 27.8] & +33.8\,[30.7, 36.9] & +9.6\,[5.7, 13.5] \\
 & 64 & 93.4 & 83.4 & 94.0 & $-$10.0\,[$-$14.4, $-$5.6] & +0.6\,[$-$2.2, 3.4] & +10.7\,[6.6, 14.7] \\
\addlinespace[2pt]
Rewrites (3{,}035) & 1 & 12.0 & 16.6 & 17.0 & +4.6\,[3.0, 6.2] & +5.0\,[3.6, 6.5] & +0.4\,[$-$0.8, 1.7] \\
 & 64 & 50.0 & 43.5 & 51.1 & $-$6.5\,[$-$9.0, $-$4.1] & +1.2\,[$-$0.8, 3.1] & +7.7\,[5.5, 9.9] \\
\addlinespace[2pt]
Held-out MATH (2{,}964) & 1 & 72.9 & 73.5 & 74.2 & +0.6\,[$-$0.2, 1.4] & +1.3\,[0.7, 1.9] & +0.7\,[$-$0.1, 1.5] \\
 & 64 & 95.0 & 92.5 & 94.7 & $-$2.5\,[$-$3.4, $-$1.7] & $-$0.3\,[$-$1.0, 0.3] & +2.2\,[1.4, 3.0] \\
\addlinespace[2pt]
Omni-MATH (1{,}988) & 1 & 28.0 & 28.7 & 29.8 & +0.7\,[0.0, 1.5] & +1.8\,[1.2, 2.4] & +1.0\,[0.3, 1.8] \\
 & 64 & 60.3 & 53.3 & 58.4 & $-$6.9\,[$-$8.6, $-$5.3] & $-$1.9\,[$-$3.4, $-$0.5] & +5.0\,[3.4, 6.6] \\
\bottomrule
\end{tabular}
\end{table}
\FloatBarrier
\section{A Second Round of RL}
\label{app:round2}

\subsection{Twelve First Rounds in Code}
\label{app:round2code}
\textbf{Design.} The second round continues the students of the second pair from their weights after the first round, with the recipe, the seed and the data order of that round. File $a$ holds 1,707 problems and file $b$ 1,838, all of them new to the students. Of these 1,944 are rewrites of functions that the student of the file had been shown wrongly, and 1,601 are LeetCode problems of easy and medium difficulty \citep{xia2025leetcodedataset}, split between the files at random. A LeetCode problem enters if its reference solution returns the expected output on at least six short test calls and if it shares fewer than 30\% of its 8-word strings with every function of the first round, its rewrites and the held-out functions. Every problem receives eight visits, which takes 214 steps on file $a$ and 230 on file $b$. The LeetCode problems of one file are those of neither round for the student of the other.

\begin{table}[!ht]
\caption{\textbf{ZBR leads every other update after the same imitation once the second round is over.} Problems solved within so many attempts and problems with a rewarded attempt at the first visit and in the whole round (\%), 1.5B, code. Differences in points with 95\% intervals over problems. $^\ddagger$At the settings of the attempts during RL (temperature 1), the forecast of the first visit.}
\label{tab:round2}
\centering\footnotesize\setlength{\tabcolsep}{2.4pt}
\begin{tabular}{@{}lcccccccc@{}}
\toprule
 & \multicolumn{3}{c}{Before} & \multicolumn{2}{c}{Rewarded} & \multicolumn{3}{c@{}}{After} \\
\cmidrule(lr){2-4}\cmidrule(lr){5-6}\cmidrule(l){7-9}
First round & 1 & 8$^\ddagger$ & 64 & first visit & round & 1 & 64 & 1, minus plain RL \\
\midrule
No RL & 28.8 & 56.1 & 76.8 & 62.7 & 82.5 & 72.1 & 79.0 & $-$0.8\,[$-$2.1, 0.6] \\
Plain RL & 45.8 & 61.4 & 66.5 & 62.3 & 78.2 & 72.9 & 77.6 & reference \\
PrefixRL & 43.6 & 59.3 & 64.8 & 60.8 & 76.8 & 71.9 & 75.9 & $-$1.0\,[$-$2.5, 0.5] \\
LUFFY & 45.6 & 62.8 & 68.9 & 63.4 & 78.5 & 73.6 & 77.1 & +0.7\,[$-$0.6, 2.0] \\
Capped ratio & 45.0 & 62.7 & 69.5 & 65.2 & 78.7 & 73.4 & 77.6 & +0.5\,[$-$0.7, 1.8] \\
SELF & 41.6 & 67.7 & 79.7 & 68.9 & 82.9 & 74.8 & 80.9 & +1.9\,[0.7, 3.2] \\
ZBR, random trigger & 45.1 & 66.0 & 74.3 & 68.9 & 82.3 & 74.1 & 78.8 & +1.2\,[$-$0.1, 2.6] \\
ZBR, $w=1/4$ & 45.9 & 64.5 & 71.7 & 66.3 & 80.6 & 74.9 & 78.8 & +2.0\,[0.6, 3.4] \\
TAR & 42.5 & 68.7 & 84.0 & 71.4 & 84.7 & 75.2 & 81.4 & +2.4\,[1.1, 3.6] \\
\textbf{ZBR} & 45.8 & 67.9 & 77.3 & 69.6 & 83.1 & 76.9 & 81.1 & +4.0\,[2.7, 5.3] \\
\addlinespace[3pt]
RL without imitation & 50.1 & 65.8 & 70.4 & 68.4 & 82.8 & 76.9 & 82.1 & +4.1\,[2.7, 5.4] \\
ZBR without imitation & 50.0 & 74.6 & 85.4 & 74.7 & 87.1 & 78.7 & 84.2 & +5.8\,[4.5, 7.2] \\
\addlinespace[3pt]
\multicolumn{9}{@{}l}{\emph{Second round with ZBR instead of plain RL}} \\
Plain RL & 45.8 & 61.4 & 66.5 & 63.3 & 87.4 & 73.6 & 86.7 & +0.7\,[$-$0.4, 2.0] \\
\textbf{ZBR} & 45.8 & 67.9 & 77.3 & 67.7 & 87.5 & 76.5 & 87.3 & +3.6\,[2.4, 4.9] \\
\bottomrule
\end{tabular}
\end{table}

\begin{figure}[!ht]
\centering
\includegraphics[width=2.70in]{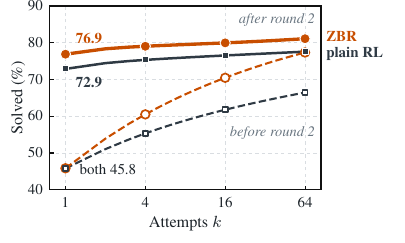}
\caption{\textbf{Two students with the same first attempt before the second round and 4.0 points apart after it.} Pass@$k$ on the 3,545 new problems before (dashed) and after the round, by the update of the first round.}
\label{fig:round2curves}
\end{figure}

\textbf{Results.} ZBR leads the students of the eight other updates of \cref{tab:code} by 1.7 to 5.0 points at the first attempt after the round, each time with an interval above zero (\cref{tab:round2}). TAR enters with more reach and a lower first attempt and ends 1.7 [0.6, 2.7] points behind. With ZBR in both rounds the student leads plain RL in both by 3.6 [2.4, 4.9] points at one attempt and 9.7 [8.4, 11.1] within 64. \Cref{fig:round2curves} shows the two students that enter with the same first attempt. After the round the student with ZBR is ahead at every $k$.

\textbf{Two runs of everything.} The students of the two training files differ in their demonstrations, in every step of imitation and of both rounds of RL, and in the new problems of the second round. Each file is thus a repetition of the other, and \cref{tab:r2files} shows them apart. In each file the student with ZBR ends ahead at both ends of the curve, and Pass@8 before the round tells accuracy after it far better than accuracy does.

\begin{table}[!ht]
\caption{\textbf{Each of the two runs shows the lead of ZBR and the reading of Pass@8.} The second round in code by training file. Differences in points with 95\% intervals over problems. Correlation over the twelve first rounds of Pass@1 and of Pass@8 (settings of RL) before the round with the first attempt after it, and the pairs of students in which each picks the one that ends ahead.}
\label{tab:r2files}
\centering\footnotesize\setlength{\tabcolsep}{3.5pt}
\begin{tabular}{@{}lr@{\hspace{10pt}}cccc@{\hspace{12pt}}cc@{\hspace{12pt}}cc@{}}
\toprule
 & & \multicolumn{4}{c}{ZBR $-$ plain RL} & \multicolumn{2}{c}{Correlation} & \multicolumn{2}{c@{}}{Better of two} \\
 & & \multicolumn{2}{c}{before the round} & \multicolumn{2}{c}{after the round} & Pass@1 & Pass@8 & Pass@1 & Pass@8 \\
\cmidrule(lr){3-4}\cmidrule(lr){5-6}
Runs & Problems & 1 & 64 & 1 & 64 & & & \multicolumn{2}{c@{}}{of 66 pairs} \\
\midrule
Both files & 3{,}545 & +0.0\,[$-$1.3, 1.3] & +10.9\,[9.3, 12.5] & +4.0\,[2.7, 5.3] & +3.5\,[2.3, 4.8] & 0.60 & 0.90 & 48 & 58 \\
File $a$ & 1{,}707 & $-$0.8\,[$-$2.8, 1.2] & +8.6\,[6.3, 11.1] & +2.5\,[0.8, 4.3] & +2.0\,[0.3, 3.8] & 0.61 & 0.92 & 45 & 61 \\
File $b$ & 1{,}838 & +0.8\,[$-$0.9, 2.6] & +13.0\,[11.0, 15.1] & +5.4\,[3.6, 7.3] & +5.0\,[3.2, 6.8] & 0.57 & 0.84 & 48 & 55 \\
\bottomrule
\end{tabular}
\end{table}

\textbf{A new benchmark.} The first round trains on functions of KodCode only, and its replays come from them too. No student meets a LeetCode problem before the second round. \Cref{tab:round2lc} sets the two families apart. On LeetCode the student with ZBR enters 11.1 [9.0, 13.2] points ahead of plain RL in reach, receives a reward on 5.8 [4.1, 7.6] points more of the problems and leaves 4.3 [2.6, 6.1] points ahead at the first attempt. On LeetCode problems of neither round it ends 2.4 [0.9, 3.9] points ahead, and on the held-out functions of KodCode the two tie at the first attempt.

\begin{table}[!ht]
\caption{\textbf{Reach kept on KodCode becomes rewards on LeetCode.} The two families of the second round, and problems in neither round, 1.5B. Problems solved within 1 and 64 attempts before and after the round, and problems with a rewarded attempt at the first visit and in the whole round (\%). Differences in points with 95\% intervals over problems.}
\label{tab:round2lc}
\centering\fontsize{7.7}{9.4}\selectfont\setlength{\tabcolsep}{2.0pt}
\begin{tabular}{@{}l*{15}{c}@{}}
\toprule
 & \multicolumn{7}{c}{LeetCode of the round (1{,}601)} & \multicolumn{4}{c}{Rewrites of the round (1{,}944)} & \multicolumn{4}{c@{}}{In neither round, after} \\
\cmidrule(lr){2-8}\cmidrule(lr){9-12}\cmidrule(l){13-16}
 & \multicolumn{2}{c}{Before} & \multicolumn{2}{c}{Rewarded} & \multicolumn{3}{c}{After} & \multicolumn{2}{c}{Before} & Rew. & After & \multicolumn{2}{c}{LeetCode} & \multicolumn{2}{c@{}}{Held out} \\
First round & 1 & 64 & visit 1 & round & 1 & 64 & 1, minus plain RL & 1 & 64 & round & 1 & 1 & 64 & 1 & 64 \\
\midrule
No RL & 21.7 & 62.6 & 47.9 & 70.2 & 57.2 & 65.8 & +0.6\,[$-$1.2, 2.3] & 34.5 & 88.5 & 92.7 & 84.4 & 36.6 & 57.4 & 75.3 & 86.1 \\
Plain RL & 33.9 & 53.2 & 46.5 & 63.9 & 56.7 & 62.5 & reference & 55.6 & 77.4 & 89.9 & 86.2 & 36.9 & 54.7 & 81.7 & 88.7 \\
PrefixRL & 32.6 & 52.0 & 46.3 & 64.3 & 57.2 & 62.8 & +0.6\,[$-$1.2, 2.3] & 52.7 & 75.4 & 87.1 & 84.0 & 36.4 & 54.8 & 81.4 & 88.5 \\
LUFFY & 33.7 & 54.9 & 48.3 & 64.3 & 57.0 & 61.9 & +0.3\,[$-$1.4, 2.1] & 55.4 & 80.5 & 90.3 & 87.2 & 37.6 & 53.1 & 81.8 & 89.4 \\
Capped ratio & 33.0 & 54.5 & 49.8 & 64.7 & 57.5 & 63.4 & +0.9\,[$-$0.9, 2.7] & 54.8 & 81.9 & 90.2 & 86.5 & 37.9 & 58.5 & 81.2 & 89.4 \\
SELF & 30.2 & 64.9 & 51.5 & 69.5 & 58.6 & 66.5 & +1.9\,[0.2, 3.7] & 51.1 & 91.9 & 94.0 & 88.2 & 38.7 & 58.3 & 80.0 & 89.8 \\
ZBR, random trigger & 32.5 & 60.4 & 53.4 & 69.5 & 58.3 & 64.3 & +1.7\,[$-$0.2, 3.5] & 55.5 & 85.8 & 92.8 & 87.1 & 38.7 & 56.8 & 81.4 & 90.2 \\
ZBR, $w=1/4$ & 34.7 & 58.7 & 51.9 & 65.6 & 58.5 & 63.3 & +1.8\,[0.0, 3.6] & 55.0 & 82.4 & 93.0 & 88.4 & 38.8 & 56.7 & 81.7 & 89.5 \\
TAR & 31.8 & 71.1 & 55.5 & 72.2 & 59.5 & 67.6 & +2.9\,[1.1, 4.6] & 51.4 & 94.5 & 95.0 & 88.2 & 39.0 & 59.9 & 81.2 & 89.7 \\
\textbf{ZBR} & 34.9 & 64.3 & 53.8 & 69.7 & 61.0 & 66.8 & +4.3\,[2.6, 6.1] & 54.8 & 88.1 & 94.1 & 90.0 & 39.3 & 57.9 & 82.0 & 90.4 \\
\addlinespace[3pt]
RL without imitation & 39.6 & 60.8 & 56.8 & 72.6 & 63.7 & 71.2 & +7.1\,[5.1, 9.0] & 58.8 & 78.3 & 91.1 & 87.8 & 43.0 & 62.8 & 82.5 & 90.1 \\
ZBR without imitation & 40.5 & 75.6 & 61.8 & 76.5 & 65.0 & 72.1 & +8.3\,[6.5, 10.2] & 57.8 & 93.4 & 95.8 & 90.0 & 43.6 & 62.2 & 80.6 & 88.7 \\
\addlinespace[3pt]
\multicolumn{16}{@{}l}{\emph{Second round with ZBR instead of plain RL}} \\
Plain RL & 33.9 & 53.2 & 45.8 & 75.6 & 59.2 & 74.4 & +2.6\,[0.8, 4.3] & 55.6 & 77.4 & 97.2 & 85.5 & 38.3 & 66.9 & 81.5 & 92.8 \\
\textbf{ZBR} & 34.9 & 64.3 & 51.0 & 74.9 & 62.2 & 74.8 & +5.5\,[3.8, 7.3] & 54.8 & 88.1 & 97.8 & 88.3 & 39.6 & 67.3 & 80.6 & 92.7 \\
\bottomrule
\end{tabular}
\end{table}

\subsection{Readings before the Round}
\label{app:readings2}
Which reading before the round tells accuracy after it? \Cref{tab:readings} compares five. Pass@8 at the settings of the attempts during RL is the forecast of \cref{eq:law} for the first visit, and nothing in it is fitted to the round. Over all $k$ its correlation with accuracy after the round is highest at $k=8$, and in 95\% of the resamples of the problems the highest value lies between $k=6$ and $k=12$. If one first round is left out it lies between 7 and 10, and at 4 without the student that skipped the first round. Among the nine students with the same imitation it lies at four, with a correlation of 0.95 against 0.89 at eight. The reading is cheap. From eight samples per problem instead of 64 it picks the better of two students in 57.5 of 66 pairs on average, and where reach has been measured, the same samples give Pass@8 at no further cost. The mean of accuracy and reach, which needs no choice of $k$, stands in for it, with a correlation of 0.99 with Pass@8.

\begin{table}[!ht]
\caption{\textbf{What a group of attempts solves before the round tells accuracy after it far better than accuracy does.} Correlation of five readings with the first attempt after the second round, on its 3,545 problems, with 95\% intervals over problems, and the pairs of students in which each reading picks the one that ends ahead. Settings: temperature 0.8 and top-$p$ 0.95 in the evaluation, temperature 1 in RL.}
\label{tab:readings}
\centering\footnotesize\setlength{\tabcolsep}{5pt}
\begin{tabular}{@{}llcccc@{}}
\toprule
 & & \multicolumn{2}{c}{All twelve first rounds} & \multicolumn{2}{c@{}}{The nine updates after one imitation} \\
\cmidrule(lr){3-4}\cmidrule(l){5-6}
Reading before the round & Settings & Correlation & Better of two & Correlation & Better of two \\
\midrule
Accuracy, Pass@1 & evaluation & 0.60\,[0.47, 0.70] & 48 of 66 & 0.00\,[$-$0.26, 0.28] & 20 of 36 \\
Reach, Pass@64 & evaluation & 0.62\,[0.50, 0.70] & 50 of 66 & 0.79\,[0.63, 0.87] & 31 of 36 \\
Pass@8, from the samples of reach & evaluation & 0.85\,[0.76, 0.89] & 57 of 66 & 0.81\,[0.65, 0.88] & 31 of 36 \\
Mean of accuracy and reach & evaluation & 0.91\,[0.83, 0.94] & 59 of 66 & 0.88\,[0.74, 0.93] & 33 of 36 \\
\textbf{Pass@8 as a group of RL sees it} & RL & 0.90\,[0.82, 0.93] & 58 of 66 & 0.89\,[0.75, 0.94] & 33 of 36 \\
\bottomrule
\end{tabular}
\end{table}

\subsection{Rewards of the Round and Their Forecast}
\label{app:round2law}
\begin{figure}[!ht]
\centering
\includegraphics[width=3.40in]{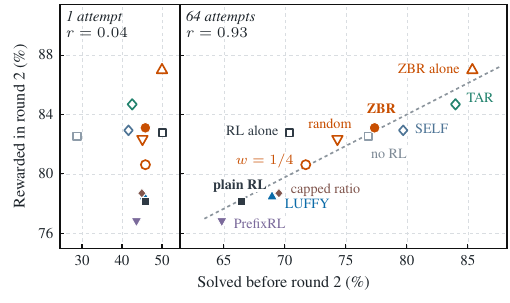}
\caption{\textbf{A second round rewards what was within reach before it.} Share of 3,545 new problems that a second round of plain RL rewards, against the share solved before it within 1 and 64 attempts, after twelve first rounds, two of them without imitation (alone).}
\label{fig:round2rewards}
\end{figure}

\Cref{tab:law2} compares the rewards of the round with Pass@$8v$ before it, as \cref{eq:law} does for the first round. At the first visit the logs lie 0.1 to 6.6 points above the forecast. Later visits reward somewhat more than forecast for eleven of the twelve students, since updates on some new problems lift others, and the order of the students stays. The share of new problems that the round rewards follows the reach at its start, with a correlation of 0.93, and not the first attempt (\cref{fig:round2rewards}).

\begin{table}[!ht]
\caption{\textbf{The law of the first round orders the rewards of the second.} Share of the 3,545 new problems with a rewarded attempt within $v$ visits (\%), from the log of plain RL, and Pass@$8v$ from 64 samples per problem that each student draws before the round at the settings of the attempts during RL.}
\label{tab:law2}
\centering\footnotesize\setlength{\tabcolsep}{4pt}
\begin{tabular}{@{}lcccccccc@{}}
\toprule
 & \multicolumn{4}{c}{Rewarded within $v$ visits} & \multicolumn{4}{c@{}}{Pass@$8v$ before the round} \\
\cmidrule(lr){2-5}\cmidrule(l){6-9}
First round & $v=1$ & $v=2$ & $v=4$ & $v=8$ & $v=1$ & $v=2$ & $v=4$ & $v=8$ \\
\midrule
No RL & 62.7 & 73.5 & 79.1 & 82.5 & 56.1 & 64.4 & 71.2 & 76.5 \\
Plain RL & 62.3 & 68.2 & 73.6 & 78.2 & 61.4 & 65.2 & 68.6 & 71.8 \\
PrefixRL & 60.8 & 68.1 & 72.7 & 76.8 & 59.3 & 63.0 & 66.2 & 69.1 \\
LUFFY & 63.4 & 69.7 & 74.5 & 78.5 & 62.8 & 66.8 & 70.3 & 73.3 \\
Capped ratio & 65.2 & 71.7 & 75.7 & 78.7 & 62.7 & 66.9 & 70.4 & 73.3 \\
SELF & 68.9 & 75.4 & 80.1 & 82.9 & 67.7 & 73.7 & 78.4 & 82.1 \\
ZBR, random trigger & 68.9 & 74.7 & 79.7 & 82.3 & 66.0 & 71.1 & 75.3 & 78.7 \\
ZBR, $w=1/4$ & 66.3 & 73.7 & 77.8 & 80.6 & 64.5 & 69.1 & 73.0 & 76.6 \\
TAR & 71.4 & 78.0 & 82.1 & 84.7 & 68.7 & 75.3 & 80.3 & 84.1 \\
\textbf{ZBR} & 69.6 & 76.2 & 80.5 & 83.1 & 67.9 & 73.1 & 77.3 & 80.9 \\
RL without imitation & 68.4 & 75.4 & 79.4 & 82.8 & 65.8 & 69.7 & 73.0 & 76.1 \\
ZBR without imitation & 74.7 & 81.2 & 84.5 & 87.1 & 74.6 & 80.1 & 84.2 & 87.3 \\
\bottomrule
\end{tabular}
\end{table}

\subsection{A Second Round at 7B}
\label{app:round7}
\textbf{Design.} The two 7B students of file $a$, one after a first round of plain RL and one after ZBR, receive the same plain RL on 2{,}407 problems that are new to them, 1{,}413 rewrites of the problems that the file had shown wrongly and a random half of the Omni-MATH problems. Every problem gets six visits in 226 steps, with the recipe, the seed and the order of problems alike. The other half of Omni-MATH and the held-out MATH test belong to neither round.

\textbf{One law at both scales.} \Cref{tab:rounds} sets this round beside the one in code. At both scales the two students enter with the same first attempt. What sets them apart is one group of attempts, by 6.5 points in code and by 3.1 at 7B. The first visit rewards what this group forecasts, with leads of 7.2 and 4.0 points. \Cref{tab:round7law} follows the rewards at 7B over all six visits.

\textbf{After the round.} In code a lead of 6.5 points within one group becomes 4.0 points of accuracy. At 7B the lead is half as wide, and the line of \cref{fig:continual}b says what to expect from it. Over the twelve first rounds in code, accuracy after the round rises by 0.38 points for every point of Pass@8 before it, which turns 3.1 points into 1.2. The ZBR student ends 1.2 [$-$0.9, 3.5] points ahead at the first attempt on the problems of the round, on the line within the precision of one file, and 2.9 [0.3, 5.6] within 64 (\cref{tab:round7}). On the 3{,}958 problems of neither round, held-out MATH and the other half of Omni-MATH, it was ahead before and stays ahead, by 2.3 [1.7, 3.0] points at the first attempt and by 2.1 [1.3, 3.0] within 64. On the 1{,}622 rewrites of the other file's problems, sampled only after the round, it leads by 1.7 [0.1, 3.3] and 2.2 [$-$1.1, 5.6] points.

\textbf{ZBR in every round.} The second round is plain RL for both students, so it spends part of the reach that ZBR had kept, most of it on the wrongly demonstrated problems of the first round, where the lead within 64 attempts falls from 12.5 points to 0.8. ZBR in the second round as well keeps more of it. In code, where we ran it in both rounds, the lead over plain RL in both is 9.7 points within 64 attempts after the second, against 3.5 where only the first round had ZBR (\cref{tab:round2}).

\begin{table}[!ht]
\caption{\textbf{At both scales the students enter with the same first attempt, and the first visit rewards what one group of attempts solves before the round.} The same second round of plain RL after a first round of plain RL or with ZBR, in code and at 7B. Problems solved within so many attempts and problems with a rewarded attempt (\%). Differences in points with 95\% intervals. $^\ddagger$At the settings of the attempts during RL (temperature 1), the forecast of the first visit.}
\label{tab:rounds}
\centering\fontsize{7.7}{9.3}\selectfont\setlength{\tabcolsep}{2.4pt}
\begin{tabular*}{\textwidth}{@{\extracolsep{\fill}}lccccccc@{}}
\toprule
 & \multicolumn{3}{c}{Solved before the round} & \multicolumn{2}{c}{Rewarded in the round} & \multicolumn{2}{c@{}}{Solved after the round} \\
\cmidrule(lr){2-4}\cmidrule(lr){5-6}\cmidrule(l){7-8}
First round & 1 & 8$^\ddagger$ & 64 & first visit & all visits & 1 & 64 \\
\midrule
\multicolumn{8}{@{}l}{\textit{1.5B, code, 3{,}545 new problems, eight visits}} \\
Plain RL & 45.8 & 61.4 & 66.5 & 62.3 & 78.2 & 72.9 & 77.6 \\
\textbf{ZBR} & 45.8 & 67.9 & 77.3 & 69.6 & 83.1 & 76.9 & 81.1 \\
ZBR $-$ plain RL & 0.0\,[$-$1.3, 1.3] & +6.5\,[5.2, 7.9] & +10.9\,[9.3, 12.5] & +7.2\,[5.7, 8.8] & +4.9\,[3.7, 6.3] & +4.0\,[2.7, 5.3] & +3.5\,[2.3, 4.8] \\
\addlinespace[3pt]
\multicolumn{8}{@{}l}{\textit{7B, math, 2{,}407 new problems, six visits}} \\
Plain RL & 19.8 & 32.2 & 44.5 & 33.4 & 48.4 & 35.5 & 48.9 \\
\textbf{ZBR} & 20.1 & 35.3 & 51.7 & 37.4 & 50.8 & 36.6 & 51.7 \\
ZBR $-$ plain RL & +0.3\,[$-$1.0, 1.4] & +3.1\,[1.5, 4.8] & +7.2\,[5.1, 9.4] & +4.0\,[2.0, 6.2] & +2.4\,[0.1, 4.9] & +1.2\,[$-$0.9, 3.5] & +2.9\,[0.3, 5.6] \\
\bottomrule
\end{tabular*}
\end{table}

\begin{table}[!ht]
\caption{\textbf{After a second round at 7B the student with ZBR has more reach on the problems of the round and leads at both ends of the curve on problems of neither round.} The second round at 7B on the problems that it trains on, on problems of neither round and on the wrongly demonstrated problems of the first round. Problems solved within 1 and 64 attempts (\%), and differences in points with 95\% intervals over the original problems.}
\label{tab:round7}
\centering\fontsize{7.7}{9.3}\selectfont\setlength{\tabcolsep}{2.6pt}
\begin{tabular}{@{}lr@{\hspace{9pt}}cccc@{\hspace{9pt}}cccc@{\hspace{9pt}}cc@{}}
\toprule
 & & \multicolumn{4}{c}{Before the round} & \multicolumn{4}{c}{After the round} & \multicolumn{2}{c@{}}{ZBR $-$ plain RL, after} \\
\cmidrule(lr){3-6}\cmidrule(lr){7-10}\cmidrule(l){11-12}
 & & \multicolumn{2}{c}{Plain RL} & \multicolumn{2}{c}{ZBR} & \multicolumn{2}{c}{Plain RL} & \multicolumn{2}{c}{ZBR} & & \\
Problems & Size & 1 & 64 & 1 & 64 & 1 & 64 & 1 & 64 & 1 & 64 \\
\midrule
Problems of the round & 2{,}407 & 19.8 & 44.5 & 20.1 & 51.7 & 35.5 & 48.9 & 36.6 & 51.7 & +1.2\,[$-$0.9, 3.5] & +2.9\,[0.3, 5.6] \\
\quad rewrites & 1{,}413 & 14.8 & 40.4 & 14.4 & 48.0 & 33.7 & 45.9 & 34.7 & 49.0 & +0.9\,[$-$2.4, 4.5] & +3.0\,[$-$1.0, 7.4] \\
\quad Omni-MATH & 994 & 26.9 & 50.4 & 28.2 & 57.0 & 37.9 & 53.0 & 39.4 & 55.6 & +1.6\,[0.0, 3.1] & +2.6\,[0.5, 4.8] \\
\addlinespace[2pt]
Omni-MATH, not in the round & 994 & 26.9 & 49.6 & 28.2 & 56.1 & 25.8 & 48.4 & 27.5 & 51.5 & +1.7\,[0.7, 2.8] & +3.1\,[1.0, 5.2] \\
Held-out MATH & 2{,}964 & 69.7 & 91.3 & 71.8 & 94.1 & 68.1 & 90.3 & 70.6 & 92.1 & +2.5\,[1.8, 3.3] & +1.8\,[0.9, 2.7] \\
Wrongly demonstrated in round 1 & 383 & 24.9 & 49.3 & 25.1 & 61.9 & 25.1 & 52.5 & 26.3 & 53.3 & +1.2\,[$-$1.8, 4.4] & +0.8\,[$-$3.9, 5.5] \\
\bottomrule
\end{tabular}
\end{table}

\begin{table}[!ht]
\caption{\textbf{At 7B the second round rewards more problems for the student with ZBR within every number of visits.} Problems with a rewarded attempt within $v$ visits of the second round at 7B, Pass@$8v$ from 64 samples per problem that each student draws before the round at the settings of RL, and right attempts at every visit (\%), 2{,}407 problems. Differences in points with 95\% intervals.}
\label{tab:round7law}
\centering\footnotesize\setlength{\tabcolsep}{3pt}
\begin{tabular}{@{}lcccccc@{}}
\toprule
First round & $v=1$ & $v=2$ & $v=3$ & $v=4$ & $v=5$ & $v=6$ \\
\midrule
\multicolumn{7}{@{}l}{\textit{Rewarded within $v$ visits}} \\
Plain RL & 33.4 & 38.5 & 42.1 & 44.9 & 46.6 & 48.4 \\
\textbf{ZBR} & 37.4 & 43.1 & 46.2 & 48.1 & 49.6 & 50.8 \\
ZBR $-$ plain RL & +4.0\,[2.0, 6.2] & +4.7\,[2.3, 7.2] & +4.2\,[1.8, 6.6] & +3.2\,[0.9, 5.8] & +3.0\,[0.7, 5.5] & +2.4\,[0.1, 4.9] \\
\addlinespace[2pt]
\multicolumn{7}{@{}l}{\textit{Pass@$8v$ before the round, sampled as in RL}} \\
Plain RL & 32.2 & 36.2 & 38.5 & 40.2 & 41.5 & 42.5 \\
\textbf{ZBR} & 35.3 & 40.9 & 44.0 & 46.2 & 47.9 & 49.2 \\
ZBR $-$ plain RL & +3.1\,[1.5, 4.8] & +4.7\,[2.9, 6.6] & +5.5\,[3.6, 7.6] & +6.0\,[4.0, 8.1] & +6.3\,[4.3, 8.5] & +6.6\,[4.5, 8.9] \\
\addlinespace[2pt]
\multicolumn{7}{@{}l}{\textit{Right attempts at visit $v$}} \\
Plain RL & 20.4 & 23.8 & 26.4 & 28.9 & 31.3 & 33.0 \\
\textbf{ZBR} & 20.7 & 26.0 & 29.5 & 31.1 & 33.1 & 34.5 \\
ZBR $-$ plain RL & +0.2\,[$-$1.0, 1.4] & +2.2\,[0.5, 4.0] & +3.2\,[1.2, 5.4] & +2.3\,[0.2, 4.5] & +1.8\,[$-$0.3, 4.2] & +1.5\,[$-$0.6, 3.7] \\
\bottomrule
\end{tabular}
\end{table}
\FloatBarrier
\section{Forecast of Rewards by Visit}
\label{app:law}

\subsection{Both Sides of the Law at Every Visit}
\label{app:lawvisit}
\Cref{eq:law} compares two shares of a set of problems. The left side is the share whose first $v$ visits contain a rewarded attempt, which we read from the training logs. For the right side we draw 64 samples per problem from the student as those visits begin, at the settings of the attempts during RL (temperature 1, no nucleus truncation, the same token limit), and score them with the reward of the trainer. If $x$ of the 64 samples are right, $1-\binom{64-x}{8v}/\binom{64}{8v}$ is an unbiased estimate of the Pass@$8v$ of the problem. Nothing is fitted to the runs. At 7B, for Llama and in code the visits are those of the whole RL stage, and on GSM8K they are the visits after step 450. \Cref{tab:law} gives both sides at every visit, and \cref{fig:attempts}b draws them. The samples of the evaluation, drawn at temperature 0.8, forecast nearly as well. At 7B they stay within 4.0 points of the rewards at every visit. The number of right samples also ranks the single problems that RL goes on to reward, with an AUC of 0.82 at 7B and 0.96 on GSM8K.

\begin{table}[!ht]
\caption{\textbf{Pass@{\boldmath$k$} before RL forecasts how many problems RL rewards by each visit.} Share of the wrongly demonstrated problems with at least one rewarded attempt in their first $v$ visits, from the training logs, and Pass@$8v$ of the student before RL, from 64 samples per problem (\%). Differences in points with 95\% intervals. In brackets the number of problems, at the sixth visit of those visited so often. The implied drift is the common shift of the log-odds, in nats, that accounts for the difference (\cref{A-thm:drift}(b)).}
\label{tab:law}
\centering\fontsize{7.8}{9.2}\selectfont\setlength{\tabcolsep}{3.4pt}
\begin{tabular}[t]{@{}lcccc@{}}
\toprule
Visits & Rewarded & Pass@$8v$ & Difference & Implied drift \\
\midrule
\multicolumn{5}{@{}l}{\textit{7B, MATH} (766)} \\
1 & 24.0 & 22.7 & +1.3\,[$-$1.0, 3.6] & +0.11\,[$-$0.08, 0.29] \\
2 & 33.9 & 31.8 & +2.2\,[$-$0.3, 4.6] & +0.16\,[$-$0.02, 0.34] \\
3 & 39.8 & 37.5 & +2.3\,[$-$0.3, 5.0] & +0.16\,[$-$0.04, 0.36] \\
4 & 44.1 & 41.7 & +2.4\,[$-$0.4, 5.3] & +0.17\,[$-$0.02, 0.38] \\
5 & 45.8 & 45.0 & +0.8\,[$-$2.2, 3.8] & +0.06\,[$-$0.13, 0.26] \\
6 (643) & 49.6 & 47.9 & +1.7\,[$-$1.7, 5.3] & +0.12\,[$-$0.11, 0.38] \\
\addlinespace[2pt]
\multicolumn{5}{@{}l}{\textit{7B, second seed} (766)} \\
1 & 24.8 & 22.8 & +2.0\,[$-$0.3, 4.4] & +0.16\,[$-$0.01, 0.35] \\
2 & 33.9 & 32.5 & +1.5\,[$-$1.1, 4.1] & +0.10\,[$-$0.07, 0.27] \\
3 & 40.2 & 38.6 & +1.6\,[$-$1.1, 4.4] & +0.11\,[$-$0.06, 0.29] \\
4 & 45.2 & 43.0 & +2.2\,[$-$0.5, 5.1] & +0.15\,[$-$0.02, 0.33] \\
5 & 47.4 & 46.3 & +1.1\,[$-$1.9, 4.0] & +0.08\,[$-$0.10, 0.31] \\
6 (651) & 49.8 & 49.0 & +0.8\,[$-$2.5, 4.1] & +0.06\,[$-$0.14, 0.32] \\
\addlinespace[2pt]
\multicolumn{5}{@{}l}{\textit{Llama 8B, MATH} (766)} \\
1 & 23.8 & 18.9 & +4.8\,[2.4, 7.3] & +0.40\,[0.20, 0.61] \\
2 & 35.6 & 27.9 & +7.7\,[4.9, 10.6] & +0.54\,[0.35, 0.76] \\
3 & 39.6 & 33.8 & +5.7\,[2.7, 8.8] & +0.39\,[0.21, 0.59] \\
4 & 43.7 & 38.1 & +5.6\,[2.5, 8.7] & +0.38\,[0.17, 0.61] \\
5 & 46.0 & 41.5 & +4.4\,[1.2, 7.7] & +0.30\,[0.06, 0.52] \\
6 (643) & 48.1 & 45.0 & +3.1\,[$-$0.5, 6.6] & +0.21\,[$-$0.02, 0.54] \\
\addlinespace[2pt]
\multicolumn{5}{@{}l}{\textit{1.5B, code} (1{,}206)} \\
1 & 62.2 & 60.7 & +1.5\,[$-$0.6, 3.5] & +0.10\,[$-$0.02, 0.23] \\
2 & 71.0 & 70.8 & +0.2\,[$-$1.7, 2.2] & +0.02\,[$-$0.15, 0.17] \\
3 & 74.6 & 75.6 & $-$0.9\,[$-$2.9, 0.9] & $-$0.09\,[$-$0.26, 0.09] \\
4 & 78.1 & 78.6 & $-$0.5\,[$-$2.4, 1.3] & $-$0.05\,[$-$0.22, 0.12] \\
5 & 79.5 & 80.8 & $-$1.3\,[$-$3.2, 0.6] & $-$0.14\,[$-$0.30, 0.05] \\
6 (590) & 82.2 & 82.2 & 0.0\,[$-$2.8, 2.8] & 0.00\,[$-$0.28, 0.34] \\
\bottomrule
\end{tabular}\hfill
\begin{tabular}[t]{@{}lcccc@{}}
\toprule
Visits & Rewarded & Pass@$8v$ & Difference & Implied drift \\
\midrule
\multicolumn{5}{@{}l}{\textit{1.5B, code, second pair} (1{,}206)} \\
1 & 62.2 & 60.6 & +1.6\,[$-$0.3, 3.6] & +0.11\,[$-$0.02, 0.24] \\
2 & 71.6 & 70.8 & +0.8\,[$-$1.0, 2.6] & +0.06\,[$-$0.07, 0.22] \\
3 & 76.7 & 75.6 & +1.1\,[$-$0.8, 2.9] & +0.10\,[$-$0.06, 0.29] \\
4 & 79.8 & 78.6 & +1.1\,[$-$0.7, 2.9] & +0.12\,[$-$0.04, 0.34] \\
5 & 81.8 & 80.7 & +1.0\,[$-$0.8, 2.9] & +0.12\,[$-$0.08, 0.35] \\
6 (590) & 84.9 & 82.8 & +2.1\,[$-$0.3, 4.6] & +0.29\,[$-$0.02, 0.89] \\
\addlinespace[2pt]
\multicolumn{5}{@{}l}{\textit{1.5B, GSM8K, after step 450} (6{,}372)} \\
1 & 80.8 & 81.7 & $-$0.9\,[$-$1.6, $-$0.2] & $-$0.13\,[$-$0.21, $-$0.03] \\
2 & 87.0 & 86.1 & +0.9\,[0.3, 1.5] & +0.18\,[0.06, 0.32] \\
4 & 91.0 & 89.3 & +1.7\,[1.2, 2.3] & +0.50\,[0.33, 0.69] \\
6 & 92.8 & 90.7 & +2.1\,[1.6, 2.7] & +0.74\,[0.52, 1.04] \\
8 & 94.0 & 91.6 & +2.4\,[1.9, 2.9] & +0.90\,[0.66, 3.35] \\
\addlinespace[2pt]
\multicolumn{5}{@{}l}{\textit{\quad rewarded by step 450} (5{,}749)} \\
1 & 87.7 & 89.0 & $-$1.2\,[$-$2.0, $-$0.5] & $-$0.18\,[$-$0.28, $-$0.08] \\
2 & 93.5 & 93.1 & +0.4\,[$-$0.2, 1.0] & +0.09\,[$-$0.04, 0.22] \\
4 & 96.9 & 95.6 & +1.2\,[0.8, 1.7] & +0.51\,[0.27, 0.79] \\
6 & 98.1 & 96.7 & +1.4\,[0.9, 1.8] & +0.78\,[0.48, 2.57] \\
8 & 98.7 & 97.3 & +1.4\,[1.0, 1.8] & +1.01\,[0.58, 5.04] \\
\addlinespace[2pt]
\multicolumn{5}{@{}l}{\textit{\quad not rewarded by step 450} (623)} \\
1 & 17.0 & 14.7 & +2.4\,[$-$0.3, 5.1] & +0.26\,[$-$0.06, 0.52] \\
2 & 27.3 & 21.7 & +5.5\,[2.5, 8.7] & +0.47\,[0.20, 0.74] \\
4 & 36.4 & 30.3 & +6.1\,[2.7, 9.6] & +0.47\,[0.20, 0.75] \\
6 & 44.6 & 35.6 & +9.0\,[5.3, 12.7] & +0.71\,[0.40, 1.26] \\
8 & 50.6 & 39.3 & +11.2\,[7.4, 15.1] & +0.86\,[0.54, 2.71] \\
\bottomrule
\end{tabular}
\end{table}

One drift accounts for a narrow gap on one set and a wide gap on another. The 5{,}749 pairs of a problem and a student that RL had rewarded by step 450 on GSM8K are mostly far up the axis, and their gap stays small. The 623 pairs without a reward until then lie at and below $-\log64$, where Pass@64 responds 7 times as strongly to a shift of the log-odds. The two sets share no pair, and yet their implied drifts lie close together from the third visit on, as \cref{A-thm:drift}(b) says.

\subsection{Drift over the Course of Training}
\label{app:clock}
\Cref{tab:clock} shows when the drift of Llama arises. We take every visit to a wrongly demonstrated problem that RL has not rewarded so far and compare the share rewarded at that visit with Pass@8 before RL on the same problems. During the first two visits RL rewards more than the student before RL would have earned, while the mean reward over all training problems rises steeply. Once it levels off, the extra rewards end. For Qwen the reward starts higher and rises less, and the drift is smaller. The updates on other problems thus lift a problem without a reward while RL improves the student at large. If the clock is started again after two visits, the same 64 samples forecast the next three visits of the problems without a reward to within 1.8 points for Llama and the next four to within 1.3 at 7B.

\begin{table}[!ht]
\caption{\textbf{Rewards exceed the forecast only while the student improves at large.} At each visit to a wrongly demonstrated problem that RL has not rewarded so far, the share rewarded at that visit and Pass@8 of the student before RL on the same problems (\%), and the difference in points with 95\% intervals. The last column of each model is the mean reward over all training problems in these steps (\%). Both training files, MATH.}
\label{tab:clock}
\centering\footnotesize\setlength{\tabcolsep}{4pt}
\begin{tabular}{@{}lcccc@{\hspace{14pt}}cccc@{}}
\toprule
 & \multicolumn{4}{c}{Llama 8B} & \multicolumn{4}{c}{Qwen 7B} \\
\cmidrule(r{14pt}){2-5}\cmidrule{6-9}
Steps & Rewarded & Pass@8 & Difference & Mean reward & Rewarded & Pass@8 & Difference & Mean reward \\
\midrule
1--15 & 16.1 & 17.2 & $-$1.1 [$-$5.4, 3.4] & 49.9 & 24.8 & 21.9 & +3.0 [$-$2.6, 8.7] & 68.8 \\
16--77 & 25.8 & 19.3 & +6.5 [3.6, 9.5] & 55.1 & 23.7 & 22.9 & +0.8 [$-$1.6, 3.2] & 71.5 \\
78--154 & 15.4 & 10.3 & +5.1 [2.4, 7.8] & 62.7 & 13.0 & 11.0 & +2.0 [$-$0.5, 4.5] & 75.6 \\
155--230 & 6.2 & 7.6 & $-$1.4 [$-$3.7, 0.9] & 64.9 & 8.7 & 8.3 & +0.4 [$-$1.9, 2.9] & 78.3 \\
231--340 & 5.6 & 6.6 & $-$1.1 [$-$2.8, 0.8] & 66.0 & 6.1 & 6.6 & $-$0.5 [$-$2.4, 1.5] & 80.7 \\
341--450 & 3.5 & 5.8 & $-$2.3 [$-$3.9, $-$0.6] & 64.5 & 4.5 & 6.0 & $-$1.6 [$-$3.4, 0.4] & 82.7 \\
\bottomrule
\end{tabular}
\end{table}
\FloatBarrier
\section{Controls with Six Students on GSM8K}
\label{app:gsm}

The GSM8K runs follow six students, three seeds of two files, to step 1,800. Every method branches from plain RL at step 450, so all methods of a student share their first 450 steps. We call a pair of a problem and a student \emph{closed} if none of its attempts was rewarded in these steps. There are 623 closed pairs among the 6,372 wrongly demonstrated ones. This design adds two controls that the other settings lack. One spends more attempts, the other imitates the same solutions without waiting for failed groups.

\subsection{All Updates and Two Controls}
\Cref{tab:gsm} compares the methods at step 1,800. On the closed problems plain RL answers fewer problems at one attempt than the starting model does, and ZBR more than doubles its rate. The methods whose weight falls with the student's probability lie between the two, in the order in which their weights fade.

\textbf{More attempts.} The first control draws eight extra attempts at every failed visit. It recovers less than a third of ZBR's gain, since more attempts at a rare answer are still almost all wrong.

\textbf{The same solutions before RL.} The second control gives the student all of ZBR's imitation at once. At step 450 it imitates as many pooled solutions as its own ZBR run replays between steps 451 and 1,800, at weight 1 and the learning rate of RL, and plain RL then continues. It gains 51\% [33, 72] of what ZBR gains at one attempt on the closed problems. ZBR is thus more than additional training on correct solutions. What it adds is a push that returns whenever a group fails.

\textbf{A deeper pool.} ZBR-256 draws 240 further samples of the starting model for the problems whose first 16 samples hold no solution. It raises the share of closed problems solved within 16 attempts from 61.8\% to 75.6\%.

\begin{table}[!ht]
\caption{\textbf{Neither more attempts nor the same solutions before RL replace a replay at failed groups.} All updates on GSM8K at step 1,800, 1.5B, six students per row. Problems solved by the greedy answer and within 1 and 16 attempts (\%), with half-widths of 95\% intervals as subscripts. Base-solved: problems that the starting model answers correctly in all 16 samples. $^\dagger$One seed.}
\label{tab:gsm}
\centering\footnotesize\setlength{\tabcolsep}{4pt}
\begin{tabular}{@{}lccccccc@{}}
\toprule
 & \multicolumn{3}{c}{Wrongly demonstrated (6{,}372)} & \multicolumn{2}{c}{Closed (623)} & Base-solved & Test \\
\cmidrule(lr){2-4}\cmidrule(lr){5-6}\cmidrule(lr){7-7}\cmidrule(l){8-8}
Update & greedy & 1 & 16 & 1 & 16 & 1 & greedy \\
\midrule
Starting model & $57.5_{\pm2.1}$ & $53.4_{\pm1.3}$ & $93.5_{\pm1.0}$ & $18.5_{\pm2.8}$ & $57.1_{\pm5.8}$ & 100 & $74.9_{\pm2.4}$ \\
Twin, plain RL & $75.2_{\pm2.3}$ & $74.9_{\pm2.0}$ & $92.5_{\pm1.1}$ & $37.4_{\pm4.0}$ & $57.3_{\pm4.4}$ & $96.1_{\pm1.9}$ & $77.0_{\pm1.5}$ \\
\midrule
Plain RL & $66.9_{\pm2.4}$ & $66.5_{\pm2.3}$ & $87.2_{\pm1.6}$ & $15.2_{\pm2.9}$ & $34.5_{\pm4.9}$ & $89.1_{\pm3.4}$ & $77.0_{\pm1.5}$ \\
Plain RL, extra attempts$^\dagger$ & $71.7_{\pm4.4}$ & $70.6_{\pm3.9}$ & $89.6_{\pm1.5}$ & $21.9_{\pm5.3}$ & $40.2_{\pm7.9}$ & $91.3_{\pm4.9}$ & $76.3_{\pm1.7}$ \\
PrefixRL & $67.2_{\pm2.4}$ & $67.0_{\pm2.7}$ & $88.3_{\pm1.2}$ & $13.4_{\pm2.5}$ & $33.4_{\pm4.4}$ & $91.1_{\pm4.3}$ & $77.5_{\pm1.0}$ \\
LUFFY & $75.9_{\pm2.4}$ & $75.0_{\pm2.3}$ & $91.5_{\pm1.4}$ & $22.2_{\pm3.9}$ & $44.5_{\pm6.2}$ & $93.9_{\pm2.5}$ & $77.8_{\pm1.2}$ \\
Capped ratio & $79.0_{\pm1.2}$ & $78.0_{\pm1.2}$ & $92.6_{\pm0.7}$ & $28.7_{\pm4.3}$ & $47.4_{\pm5.5}$ & $95.2_{\pm1.9}$ & $78.0_{\pm1.0}$ \\
Solutions before RL & $72.7_{\pm1.7}$ & $71.6_{\pm1.5}$ & $91.0_{\pm1.0}$ & $27.7_{\pm5.7}$ & $48.5_{\pm5.2}$ & $95.6_{\pm1.7}$ & $78.0_{\pm1.2}$ \\
\textbf{ZBR} & ${82.1}_{\pm1.8}$ & ${80.3}_{\pm1.7}$ & $95.2_{\pm0.6}$ & $39.5_{\pm3.2}$ & $61.8_{\pm4.2}$ & ${98.7}_{\pm0.9}$ & $78.5_{\pm1.1}$ \\
ZBR-256 & $81.6_{\pm1.3}$ & $79.3_{\pm1.3}$ & ${96.8}_{\pm0.4}$ & ${44.2}_{\pm3.5}$ & ${75.6}_{\pm3.7}$ & ${98.7}_{\pm0.7}$ & ${78.8}_{\pm1.0}$ \\
\bottomrule
\end{tabular}
\end{table}

\subsection{Waiting Times in Training}
\label{app:gsmwait}
\Cref{tab:recover} tests the waiting times of \cref{thm:wait} in these runs. We take the wrongly demonstrated problems whose pool holds a solution, sort them by the number of right answers in 64 samples at step 450 (temperature 1, reward of RL), and draw 16 fresh samples per problem from each student after RL at the settings of the evaluation. A problem counts as recovered if at least half of them are right, the level $p=\frac12$ of the theorem. Between steps 451 and 1,800 RL visits a problem 11.6 times on average. From the group with the most right answers to the group with none the share of recovered problems falls by 43 points under plain RL, 46 under LUFFY and 32 under the capped ratio, and by 16 under ZBR.

\begin{table}[!ht]
\caption{\textbf{Under a fading weight the rarest answers recover last, and under ZBR they nearly keep pace.} Share of pairs of a problem and a student (\%) for which at least half of 16 fresh samples are right, with 95\% intervals over students and pairs, 1.5B, GSM8K.}
\label{tab:recover}
\centering\footnotesize\setlength{\tabcolsep}{4pt}
\begin{tabular}{@{}lccccccc@{}}
\toprule
 & & & & \multicolumn{2}{c}{Fading weight} & \multicolumn{2}{c@{}}{Fixed weight} \\
\cmidrule(lr){5-6}\cmidrule(l){7-8}
Right of 64 & Pairs & Plain RL & PrefixRL & LUFFY & Capped ratio & Solutions before RL & \textbf{ZBR} \\
\midrule
\multicolumn{8}{@{}l}{\textit{After twelve further visits (step 1{,}800), by right answers at step 450}} \\
0 & 293 & 23\,[14, 31] & 22\,[13, 30] & 38\,[32, 44] & 53\,[43, 61] & 54\,[47, 61] & 73\,[66, 80] \\
1 & 138 & 39\,[25, 52] & 38\,[28, 47] & 52\,[40, 63] & 60\,[49, 72] & 59\,[48, 68] & 72\,[60, 82] \\
2--3 & 182 & 30\,[22, 38] & 31\,[22, 40] & 50\,[42, 58] & 58\,[49, 67] & 48\,[40, 57] & 70\,[61, 78] \\
4--7 & 265 & 43\,[35, 51] & 46\,[39, 53] & 62\,[54, 68] & 66\,[57, 74] & 51\,[40, 61] & 74\,[67, 82] \\
8--15 & 447 & 53\,[46, 59] & 52\,[43, 61] & 71\,[63, 79] & 78\,[71, 83] & 62\,[56, 68] & 80\,[75, 85] \\
16--31 & 846 & 66\,[60, 71] & 68\,[60, 76] & 84\,[80, 87] & 85\,[82, 87] & 75\,[71, 79] & 89\,[84, 93] \\
\addlinespace[2pt]
\multicolumn{8}{@{}l}{\textit{Problems without a right answer in 64 samples, by further visits}} \\
Four visits & 293 & 12\,[5, 19] & 10\,[5, 15] & 16\,[8, 23] & 23\,[17, 30] & 38\,[24, 50] & 32\,[24, 40] \\
Eight visits & 293 & 17\,[11, 22] & 17\,[8, 25] & 28\,[19, 36] & 41\,[32, 50] & 47\,[39, 55] & 62\,[55, 68] \\
Twelve visits & 293 & 23\,[14, 31] & 22\,[13, 30] & 38\,[32, 44] & 53\,[43, 61] & 54\,[47, 61] & 73\,[66, 80] \\
\bottomrule
\end{tabular}
\end{table}

\subsection{Versions with New Numbers}
\label{app:gsmnew}
For 264 of the closed pairs we have checked versions of the problem that keep the story and the steps and change the numbers. No model trained on them. ZBR's lead over plain RL carries over to these versions, by about three quarters at the first attempt and nine tenths within 16 (\cref{tab:newver}).

\begin{table}[!ht]
\caption{\textbf{What ZBR returns on a problem it also returns on versions of it with new numbers.} 264 closed pairs, 1.5B, step 1,800, problems solved within 1 and 16 attempts (\%) and differences in points, with 95\% intervals over students and pairs.}
\label{tab:newver}
\centering\footnotesize
\begin{tabular}{@{}lcccc@{}}
\toprule
 & \multicolumn{2}{c}{Closed problems} & \multicolumn{2}{c@{}}{Their new versions} \\
\cmidrule(lr){2-3}\cmidrule(l){4-5}
Student & 1 & 16 & 1 & 16 \\
\midrule
Starting model & 26.1\,[22.2, 30.0] & 66.3\,[61.2, 71.5] & 41.6\,[36.7, 47.1] & 82.6\,[78.3, 87.4] \\
Step 450, before the branch & 3.0\,[1.5, 4.6] & 17.1\,[12.5, 21.9] & 26.4\,[21.6, 31.7] & 45.8\,[40.2, 51.8] \\
Twin, plain RL & 48.1\,[41.9, 54.4] & 65.5\,[59.6, 71.1] & 58.9\,[51.0, 66.5] & 81.4\,[75.4, 87.3] \\
\midrule
Plain RL & 18.2\,[13.6, 23.2] & 35.5\,[28.9, 42.4] & 35.9\,[30.0, 42.7] & 54.4\,[47.4, 61.6] \\
PrefixRL & 17.5\,[12.9, 23.1] & 36.7\,[30.6, 43.1] & 36.5\,[30.4, 43.0] & 56.1\,[49.1, 63.4] \\
LUFFY & 30.0\,[24.0, 36.0] & 49.2\,[40.5, 56.8] & 44.3\,[39.0, 50.0] & 67.0\,[61.3, 72.6] \\
\textbf{ZBR} & 46.1\,[40.7, 51.3] & 66.6\,[60.2, 72.6] & 56.3\,[50.7, 62.5] & 82.7\,[77.2, 88.4] \\
ZBR-256 & 53.3\,[48.3, 58.7] & 80.4\,[75.4, 85.3] & 57.5\,[52.4, 62.9] & 87.7\,[83.1, 92.6] \\
\midrule
ZBR $-$ plain RL & +27.8\,[21.7, 33.6] & +31.1\,[23.6, 38.4] & +20.4\,[15.3, 25.6] & +28.3\,[22.7, 34.5] \\
ZBR $-$ LUFFY & +16.1\,[11.3, 21.2] & +17.4\,[10.5, 25.3] & +12.0\,[8.0, 16.3] & +15.7\,[9.7, 22.8] \\
Plain RL $-$ twin & $-$29.9\,[$-$36.4, $-$23.3] & $-$30.0\,[$-$37.3, $-$22.7] & $-$22.9\,[$-$29.3, $-$16.8] & $-$26.9\,[$-$34.0, $-$19.9] \\
ZBR $-$ twin & $-$2.0\,[$-$7.9, 3.5] & +1.1\,[$-$5.2, 7.2] & $-$2.5\,[$-$8.0, 2.8] & +1.3\,[$-$3.3, 6.0] \\
\bottomrule
\end{tabular}
\end{table}
\FloatBarrier
\section{The Pipeline from a Raw Base Model}
\label{app:raw}

The starting models of the other experiments are instruction-tuned. Here the whole pipeline starts from Qwen2.5-1.5B as released after pretraining. The two students imitate the two MATH files of the 7B experiment, with all weights for two epochs at rate $10^{-5}$, and then receive 450 steps of RL on LoRA weights at rate $10^{-4}$. The raw base has never seen a chat format. On held-out MATH it solves 12.0\% at one attempt in that format and 45.9\% with four worked examples in the prompt, so we use the prompt with examples wherever the raw base answers itself, for its evaluation, for its pool and for RL without imitation. None of the four examples is one of the wrongly demonstrated problems. The pool holds a verified solution for 74\% of the training problems and for 21\% of the wrongly demonstrated ones.

\begin{table}[!ht]
\caption{\textbf{Imitation and plain RL end below the reach of the raw base from which they started, and ZBR ends at it.} Problems solved within $k$ attempts and by the most common of 16 answers (\%), students of both files, and differences in points with 95\% intervals over problems.}
\label{tab:raw}
\centering\footnotesize\setlength{\tabcolsep}{2.6pt}
\begin{tabular}{@{}lccccc@{}}
\toprule
 & \multicolumn{3}{c}{Held-out MATH (2{,}964)} & \multicolumn{2}{c@{}}{Wrongly demonstrated (766)} \\
\cmidrule(lr){2-4}\cmidrule(l){5-6}
Student & 1 & 64 & Majority & 1 & 64 \\
\midrule
Raw base, four examples & 45.9 & 90.9 & 61.9 & 4.0 & 42.6 \\
Before RL & 49.3 & 90.3 & 61.8 & 3.7 & 42.3 \\
Plain RL & 53.2 & 87.7 & 60.2 & 7.7 & 37.6 \\
\textbf{ZBR} & 52.7 & 90.4 & 63.0 & 7.1 & 48.0 \\
RL without imitation & 57.3 & 89.0 & 65.4 & 9.5 & 42.2 \\
Twin, plain RL & \multicolumn{3}{c}{the two students with plain RL} & 10.2 & 45.6 \\
\midrule
Before RL $-$ raw base & +3.4\,[2.9, 3.9] & $-$0.6\,[$-$1.5, 0.2] & $-$0.1\,[$-$1.1, 1.0] & $-$0.3\,[$-$0.7, 0.1] & $-$0.3\,[$-$3.3, 2.7] \\
Plain RL $-$ raw base & +7.3\,[6.6, 7.9] & $-$3.2\,[$-$4.1, $-$2.4] & $-$1.7\,[$-$2.9, $-$0.5] & +3.7\,[2.7, 4.8] & $-$5.0\,[$-$8.2, $-$1.7] \\
ZBR $-$ raw base & +6.8\,[6.2, 7.4] & $-$0.5\,[$-$1.3, 0.3] & +1.2\,[0.1, 2.2] & +3.1\,[2.3, 3.9] & +5.5\,[2.5, 8.6] \\
RL without imitation $-$ raw base & +11.4\,[10.6, 12.1] & $-$2.0\,[$-$2.9, $-$1.0] & +3.5\,[2.3, 4.8] & +5.5\,[4.4, 6.6] & $-$0.4\,[$-$3.5, 2.7] \\
ZBR $-$ plain RL & $-$0.5\,[$-$1.0, 0.0] & +2.7\,[1.9, 3.5] & +2.9\,[1.9, 3.8] & $-$0.6\,[$-$1.4, 0.2] & +10.4\,[7.3, 13.6] \\
ZBR $-$ RL without imitation & $-$4.6\,[$-$5.2, $-$3.9] & +1.4\,[0.5, 2.3] & $-$2.3\,[$-$3.5, $-$1.2] & $-$2.4\,[$-$3.4, $-$1.4] & +5.9\,[2.6, 9.3] \\
\bottomrule
\end{tabular}
\end{table}

\begin{figure}[!ht]
\centering
\includegraphics[width=2.30in]{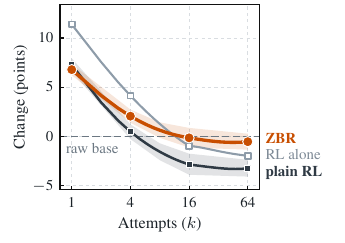}
\caption{\textbf{Plain RL gives up reach that the raw base had, and ZBR keeps it.} Change in Pass@$k$ on held-out MATH since the raw base Qwen2.5-1.5B, both files. RL alone starts without imitation. 95\% bands.}
\label{fig:raw}
\end{figure}

\FloatBarrier
The student after imitation and plain RL has a better first attempt than the raw base on held-out MATH and less reach (\cref{tab:raw,fig:raw}). With ZBR it has the first attempt of plain RL and the reach of the raw base, and the majority of 16 answers is right more often than after plain RL. On the wrongly demonstrated problems it ends above the raw base and above the twin with plain RL. RL without imitation raises the first attempt most on this model and loses reach as well.
\section{Released Distilled Models}
\label{app:released}

Our account also covers released models. The models distilled from DeepSeek-R1 imitated reasoning traces that had first been checked against answer keys \citep[App.~B.3.3]{guo2025deepseekr1}. Without wrong demonstrations, few right answers should have become rare, and the samples of these models agree. We drew 16 samples on each of 1,000 MATH training problems. Where the distilled model mostly finishes within 4,096 tokens, the Qwen2.5-Math models from which they started solve 492 problems (1.5B) and 608 problems (7B) at least twice, and the distilled models miss 2 and 2 of them. When every problem is counted and unfinished outputs are taken as wrong, they miss 43 of 730 and 45 of 807.

\end{document}